\documentclass[11pt]{article}
\usepackage[preprint]{acl}
\usepackage{times}
\usepackage{latexsym}
\usepackage[T1]{fontenc}
\usepackage{microtype}
\usepackage{amsmath,amssymb}
\usepackage{graphicx,booktabs,multirow,tabularx,array}
\usepackage{tikz}
\usetikzlibrary{arrows.meta,calc}

\newcommand{\closemark}{\texttt{</think>}}
\newcommand{\CorrectRateMath}{1.60}
\newcommand{\CorrectRateGPQA}{1.04}
\newcommand{\CorrectRateAIME}{0.81}

\title{When Fewer Experts Generate More Tokens:\\
Routing Gain and Stopping in Reasoning MoEs}
\author{Yongqin Zeng \quad Sicheng Pan \quad Jiale Wang \quad Hai-tao Zheng \quad Peng Liu}
\hypersetup{
  pdftitle={When Fewer Experts Generate More Tokens: Routing Gain and Stopping in Reasoning MoEs},
  pdfauthor={Yongqin Zeng, Sicheng Pan, Jiale Wang, Hai-tao Zheng, Peng Liu}
}
\begin{document}
\maketitle

\begin{abstract}
Reducing the number of active experts in a reasoning mixture-of-experts model can make decoding faster but answering slower.
On Qwen3-30B-A3B, switching from eight experts to four increases fixed-length throughput by 6\% at batch size 32 with 512-token prompts. Yet the model generates 15\% more tokens per MATH-500 problem and takes longer to finish the batch.
Across 3,168 sampled GPQA responses, the fraction that have ended their thinking segment by token 8,192 falls from 56.4\% to 41.0\%.
At two experts, renormalizing the surviving weights also suppresses the closing delimiter at positions where the full model emitted it. Restoring either the magnitude or the direction of the expert output partially reverses this effect.
When continuing unfinished GPQA traces, restoring direction alone yields a completion rate close to that of full routing but 26.3 percentage points lower accuracy.
Keeping the original weights at four experts yields speedups of 1.26 to 1.32 on MATH-500, GPQA and multilingual reading comprehension, though the data do not establish that accuracy is preserved.
In two MATH-500 replay experiments, shorter outputs account for 55--66\% of the log speedup. Evaluating expert reduction therefore requires measuring both the workload a model generates and the correct answers it delivers.
\end{abstract}

\section{Introduction}
\label{sec:intro}
A reasoning model \citep{openai_o1,deepseekr1,team2025kimi} can decode faster and still keep the user waiting longer. On a single B200, Qwen3-30B-A3B with four active experts decodes 6,547 tokens/s, compared with 6,179 for the native eight-expert model ($B=32$, 512-token prompts). On MATH-500 the same change raises batch time from 1,264.5 to 1,299.5 seconds. The four-expert model generates 5,998 tokens per problem instead of 5,212. A benchmark that fixes the number of output tokens hides this extra work.

In a mixture-of-experts (MoE) layer, a router selects experts and weights their outputs \citep{shazeer2017outrageously,dai2024deepseekmoe}. In a Pre-LN transformer the weighted sum enters the residual stream directly \citep{xiong2020layer,liu2020understanding}. Reducing the number of active experts \citep{lu2024not} can rotate this update. Renormalizing the surviving weights also increases its magnitude relative to leaving those weights unchanged. We call this scalar change in the expert contribution \emph{routing gain}.

Existing methods correct the gain using retained routing mass, gate norms or calibrated output statistics \citep{ebing2026watch,chen2026twobudget,kim2026distribution,zhu2026rscale}. A reasoning model adds a distinct question: does the model still signal the transition from thinking to answering? A correct solution inside an unfinished trace may never reach the user. Conversely, a model that ends its reasoning promptly can still deliver the wrong answer.

\begin{figure*}[t]
\centering
% Editable vector artwork, drawn at the final two-column ACL text width.
% Panel (a) is exact for two orthogonal unit experts with equal gates 1/2.
\begingroup
\definecolor{osInk}{HTML}{20303A}
\definecolor{osMuted}{HTML}{475964}
\definecolor{osRule}{HTML}{B9C4C8}
\definecolor{osFull}{HTML}{286887}
\definecolor{osRenorm}{HTML}{A34A22}
\definecolor{osCorr}{HTML}{087467}
\definecolor{osTint}{HTML}{F2F6F8}
\begin{tikzpicture}[
  x=1cm,y=1cm,
  every node/.style={inner sep=0pt,outer sep=0pt,text=osInk,
    font=\sffamily\fontsize{8.8}{10.6}\selectfont},
  heading/.style={anchor=west,font=\sffamily\bfseries\fontsize{9.8}{11.4}\selectfont},
  subhead/.style={anchor=west,font=\sffamily\bfseries\fontsize{8.8}{10.4}\selectfont},
  detail/.style={text=osMuted,font=\sffamily\fontsize{8.1}{9.6}\selectfont},
  box/.style={rounded corners=1.4pt,draw=osMuted,line width=.6pt,
    inner xsep=4pt,inner ysep=3pt,minimum width=2.26cm,minimum height=.54cm,align=center},
  flow/.style={draw=osInk,line width=.85pt,-{Stealth[length=1.8mm,width=1.3mm]}},
  vector/.style={line width=1.35pt,-{Stealth[length=2.4mm,width=1.8mm]}}
]
  \path[use as bounding box] (0,0) rectangle (15.82,5.32);
  \draw[osRule,line width=.48pt] (4.96,1.98) -- (4.96,5.20);

  % (a) Two orthogonal experts: direction rotation + renormalization gain overshoot
  \node[heading] at (.06,5.12) {(a) Direction vs.\ gain};
  \node[detail,anchor=west] at (.06,4.72) {Two orthogonal experts ($p_1{=}p_2$)};

  \coordinate (origin) at (.50,2.46);
  \coordinate (kept)   at (2.26,2.46);
  \coordinate (full)   at (2.26,4.22);
  \coordinate (renorm) at (4.02,2.46);
  \draw[vector,draw=osFull] (origin) -- (full);
  \draw[flow,draw=osMuted,densely dashed,shorten <=1.0pt,shorten >=2.5pt] (full) -- (kept);
  \draw[vector,draw=osInk] (origin) -- (kept);
  \draw[vector,draw=osRenorm] (kept) -- (renorm);
  \fill[osInk] (origin) circle (1.1pt);
  \fill[osInk] (kept) circle (1.5pt);
  \node[anchor=east,text=osFull] at (1.60,3.96) {Full $y_{k_0}$};
  \node[detail,align=left,anchor=west] at (2.42,3.44) {drop one\\expert};
  \node[detail,text=osRenorm] at (3.18,2.74) {renormalize};
  \node[detail] at (.48,2.14) {$0$};
  \node at (2.22,2.14) {Keep-Orig};
  \node[text=osRenorm] at (4.00,2.14) {Renorm};

  % (b) Where gain rules act — neutral, directly matching Eq. (2) notation!
  \node[heading] at (5.20,5.12) {(b) Router weight rules ($w_i$ on kept top-$k$)};
  \node[box,minimum width=1.92cm] (gates) at (6.36,4.20) {Router logits};
  \node[box,minimum width=1.92cm] (experts) at (6.36,3.02) {Run top-$k$ experts};
  \node[rounded corners=1.6pt,draw=osFull,fill=osTint,line width=.8pt,
        inner xsep=4.5pt,inner ysep=3.8pt,anchor=west,align=left] (rules) at (9.16,3.62)
      {{\fontsize{8.0}{9.8}\selectfont\textbf{Renorm:}\; $w_i = p_i / m_k$ \;{\color{osRenorm}(overshoot)}}\\[2pt]
       {\fontsize{8.0}{9.8}\selectfont\textbf{Corrected:}\; $w_i = (p_i / m_{k_0})\,\rho^{-\lambda}$}\\[1.5pt]
       {\fontsize{7.5}{9.1}\selectfont\color{osMuted}Keep-Orig: $\lambda{=}0$\;\; L2: $\lambda{=}1$\;\; Auto: $\lambda{=}1{-}r$}};
  \draw[flow] (gates.south) -- (experts.north);
  \node[detail,anchor=west] at (6.46,3.62) {top-$k$ IDs};
  \draw[flow] (gates.east) -- ++(0.65,0) |- ($(rules.west)+(0,0.34)$);
  \node[detail,anchor=south west] at (7.74,4.28) {top-$k_0$ logits};
  \draw[flow] (experts.east) -- ++(0.65,0) |- ($(rules.west)+(0,-0.34)$);
  \node[detail,anchor=north west] at (7.86,2.94) {outputs $E_i$};
  \draw[flow] (rules.east) -- (15.84,3.62);
  \node[detail,anchor=south] at (15.32,3.78) {$\sum w_i E_i$};
  \node[detail,anchor=west] at (5.20,2.22) {All rules execute the same $k$ experts; only $w_i$ changes (Pre-LN).};

  % (c) Causal evaluation pipeline
  \draw[osRule,line width=.55pt] (.06,1.84) -- (15.74,1.84);
  \node[heading] at (.06,1.50) {(c) Four-stage causal and workload evaluation};

  \node[subhead] at (.06,1.04) {1. Gain-only $\beta$ sweep};
  \node[detail,align=left,anchor=north west] at (.06,.78)
      {Scale full $k_0$ sum;\\isolate gain effect.};

  \draw[osRule,line width=.45pt] (3.78,.16) -- (3.78,1.16);
  \node[subhead] at (4.00,1.04) {2. Fixed-prefix probes};
  \node[detail,align=left,anchor=north west] at (4.00,.78)
      {Swap norm \& direction;\\localize across layers.};

  \draw[osRule,line width=.45pt] (7.86,.16) -- (7.86,1.16);
  \node[subhead] at (8.08,1.04) {3. Pruned-prefix recovery};
  \node[detail,align=left,anchor=north west] at (8.08,.78)
      {Continue open traces;\\separate finish vs.\ box.};

  \draw[osRule,line width=.45pt] (11.98,.16) -- (11.98,1.16);
  \node[subhead] at (12.20,1.04) {4. Natural workload};
  \node[detail,align=left,anchor=north west] at (12.20,.78)
      {Replay length schedules;\\measure KV \& timing.};
\end{tikzpicture}
\endgroup
\caption{\textbf{Analytical overview.} (a) Dropping one of two orthogonal equal-weight experts rotates the update; keeping original weights shrinks its norm, whereas renormalization overshoots full-branch gain. (b) In Pre-LN MoEs, at a fixed layer input, the rules select the same top-$k$ experts and differ only in $w_i$, using retained gate mass $r$ and gate norm fraction $\rho$ (Eq.~\ref{eq:fractions}). (c) We test local delimiter prediction, continue unfinished traces, replay output lengths and measure cache occupancy. Gemma-4's post-normalization site is evaluated separately (Section~\ref{sec:cross}).}
\label{fig:overview}
\end{figure*}
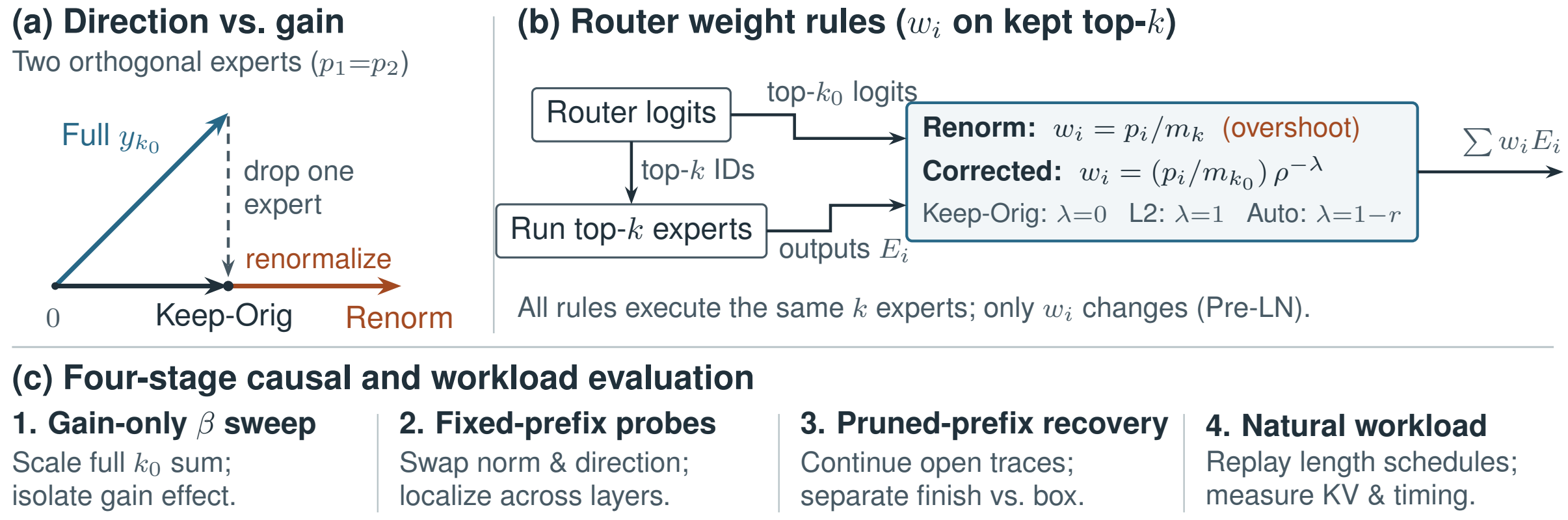

Figure~\ref{fig:overview} outlines the interventions and workload measurements.

We distinguish three questions. \textbf{When does the model stop?} We scale the full expert branch, then exchange the norm and direction of routed outputs at fixed token prefixes. The last 12 layers show the strongest local sensitivity. Continuing unfinished traces reveals a gap between recovering completion and recovering accuracy.

\textbf{Which corrections help?} We compare two existing rules, \textbf{Keep-Orig} \citep{ebing2026watch,chen2026twobudget} and \textbf{L2 Restore} \citep{zhu2026rscale}, with a tokenwise interpolation, \textbf{Auto}. We find no consistent advantage for the adaptive exponent. The ranking of Keep-Orig and full routing on AIME changes with the output cap, although the paired differences are uncertain.

\textbf{Where does the speedup come from?} We replay each router under both models' output lengths. In two configurations the change in length accounts for more than half the log speedup. We also measure cache occupancy and examine how the results vary across tasks and model architectures.

\section{Models, comparisons and measurements}
\label{sec:setup}
\paragraph{Models and tasks.}
Qwen3-30B-A3B-Thinking-2507 activates $k_0=8$ of 128 experts in each of 48 layers \citep{qwen3}. We execute the top $k$ without changing the stored weights. We use greedy decoding on MATH-500 \citep{hendrycks2021math,lightman2024lets}, three seeds on GPQA-Diamond ($n=198$; \citealp{gpqa}), and eight draws per AIME~2025 problem ($n=30$; \citealp{aime25}). The latter two use temperature $T=0.6$ and top-$p=0.95$ unless specified. GPQA gain sweeps are greedy; prefix probes and continuations use traces sampled at $T=1$, top-$p=1$.
Section~\ref{sec:cross} adds English instruction following (IFEval; \citealp{zhou2023ifeval}), multilingual reading comprehension (Belebele; \citealp{bandarkar2024belebele}), Gemma-4-26B-A4B-it \citep{gemma4}, and GPT-OSS-20B \citep{openai2025gptoss}.

\paragraph{Answer delivery, graders and output caps.}
We distinguish a closed thinking segment from a finished response. On Qwen3, \emph{normal completion} (closed and finished, C\&F) requires emitting \closemark{} and finishing without hitting the token cap. \emph{Strict boxed accuracy} on MATH, GPQA and Belebele credits a correct box after that delimiter, even if generation later hits the cap. A permissive grader can also credit a box inside the trace. IFEval scores only the post-delimiter response. On AIME, avg@8 counts correct C\&F draws out of 240, while pass@8 counts problems solved at least once. We cap math and science outputs at 16,384 tokens, with 32,768-token controls on MATH and AIME. IFEval and Belebele use 8,192 tokens.

\paragraph{Baselines and inference.}
Throughout, \textbf{Full} uses the original expert budget. \textbf{Renorm} normalizes the top-$k$ weights to sum to one. Comparing rules at the same $k$ tests weighting; comparing to Full measures the net change. Except for the native comparison in Section~\ref{sec:intro}, our primary MATH reference uses the full-router gain-control kernel at unit scale (5,197 tokens; 1,241.9~s). We report both references in Table~\ref{tab:qwen_math_detail}.

Batch speedup is $t_{\rm full}/t_{\rm arm}$ for identical prompts, including failed requests. We use vLLM~0.33.0 \citep{vllm} on one B200 (Qwen3: BF16, concurrency 32; GPT-OSS: eager, concurrency 16). We pair scores by question, keeping repeated draws together. Appendix~\ref{app:outcomes} details intervals, exact tests and Monte Carlo sign flips; Appendix~\ref{app:cross} describes clustering for translated items.

\section{How much of the stopping failure is routing gain?}
\label{sec:mechanism}
\paragraph{Changing gain without removing experts.}
In Pre-LN Qwen3 \citep{xiong2020layer,liu2020understanding}, scaling the full $k_0=8$ expert sum by a positive constant $\beta$ in every layer alters branch magnitude without changing local direction or expert IDs; downstream token and state shifts are part of the intervention.
\begin{figure*}[t]
\centering
\includegraphics[width=\textwidth]{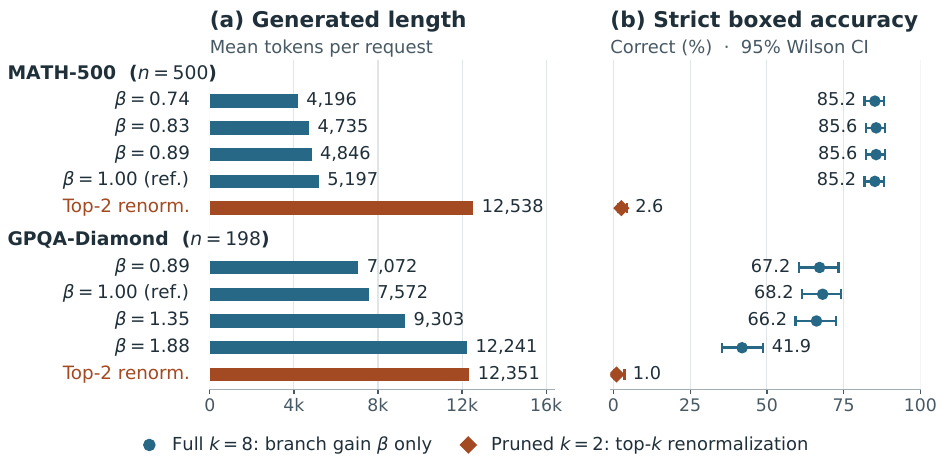}
\caption{Expert count is not the sole determinant of output length. Circles run all eight Qwen3 experts and vary only branch gain $\beta$; diamonds use two renormalized experts. On greedy GPQA, amplified full routing ($\beta=1.88$) approaches top-2 Renorm's mean length (12.2k vs.\ 12.4k) yet retains 72.2\% normal completion versus 5.6\%. Whiskers show marginal 95\% Wilson intervals.}
\label{fig:gain}
\end{figure*}

On MATH-500, lowering $\beta$ from 1 to 0.74 cuts mean length from 5,197 to 4,196 tokens ($1.22\times$ batch speedup) with unchanged aggregate accuracy (426/500; ten gains and ten losses). On greedy GPQA, raising $\beta$ to 1.88 increases mean length from 7,572 to 12,241 and lowers accuracy from 68.2\% to 41.9\% (Figure~\ref{fig:gain}). Yet 72.2\% finish normally, compared with 5.6\% for top-2 Renorm at a similar mean length (12,351 tokens). Thus the tested scalar reproduces much of the length increase without reproducing the completion failure. Matching mean length does not match the gain at every token and layer.

\paragraph{Norm vs.\ direction across 256 closing prefixes.}
We fix the token IDs immediately before the first \closemark{} in 256 Full traces of at most 10,240 tokens: all 128 eligible GPQA traces and the first 128 of 436 eligible MATH traces (Appendix~\ref{app:probes}). At the current input to each layer, let $d_j$ and $n_j$ denote the unit direction and norm of the output using $j$ experts. We either restore the full norm ($n_8d_k$) or restore the full direction ($n_kd_8$) in all 48 layers. Both diagnostics require all eight expert outputs. The prefix is fixed but downstream states can change. Restoring a direction supplies more information than restoring a scalar; the two interventions are not equal-cost alternatives.

% Generated by analysis/render_orthoscale_r6.py from analysis/ortho_r6_master_stats.json.
\begin{table}[t]
\centering\scriptsize
\setlength{\tabcolsep}{2.2pt}
\begin{tabular}{@{}lrr@{}}
\toprule
Direction & Full norm (med.) & Top-$2$ norm (med.) \\
\midrule
Full ($k_0{=}8$) & 0.981\,[0.97,0.99] (1.00) & 0.854\,[0.82,0.89] (1.00) \\
Top-$2$ & 0.648\,[0.61,0.69] (0.82) & 0.006\,[0.00,0.01] (0.00) \\
\bottomrule
\end{tabular}
\caption{Mean next-token $P(\texttt{</think>})$ [95\% CI] (median) across 256 full-model closing prefixes (128 GPQA + 128 MATH-500, $\le 10{,}240$ tokens). Breakdown, $k=4$, and $\beta=1.35$: Table~\ref{tab:r6_stopping_full}.}
\label{tab:stop_cross}
\end{table}

At $k=2$, renormalization collapses mean $P(\closemark)$ from $0.981$ (median $1.000$) to $0.006\;[0.002,0.010]$ (median $0.000$, Top-1 $1.6\%$; Tables~\ref{tab:stop_cross} and~\ref{tab:r6_stopping_full}). Restoring only norm recovers $0.648\;[0.606,0.691]$ (median $0.821$, Top-1 $80.1\%$); restoring full direction yields $0.854\;[0.815,0.890]$ (median $0.998$); gate-only Keep-Orig and Auto reach $0.765$ and $0.768$. Neither factor alone recovers full routing.

\paragraph{Which layers affect the next token?}
On 128 closing prefixes (64 per task), we change routing in one 12-layer band at a time (Table~\ref{tab:r6_layer_band}). Pruning any one of the first three bands leaves mean $P(\closemark)\ge0.961$. Pruning layers 36--47 reduces it to $0.233\;[0.186,0.282]$. Conversely, restoring those layers in a top-2 model raises the probability to $0.657\;[0.588,0.724]$, compared with at most 0.071 for any earlier band.

The effect of a single change depends on the preceding layers. With full routing upstream, imposing the top-2 norm in layers 36--47 lowers the probability more than imposing the top-2 direction (0.703 vs.\ 0.944). With top-2 routing upstream, restoring direction helps more than restoring norm (0.320 vs.\ 0.092). These swaps localize sensitivity at a closing prefix. They do not tell us which layers determine whether free generation reaches such a prefix.

\paragraph{Do four experts delay closure beyond sampling variation?}
At $k=4$, Renorm lengthens MATH and GPQA outputs by 15.4\% and 16.6\% relative to the primary references (Tables~\ref{tab:qwen_math_detail}--\ref{tab:qwen_gpqa_detail}), yet retains mean $P(\closemark)=0.944$ at Full closing prefixes. We therefore examine when the model closes on its own trajectories.

\begin{figure*}[t]
\centering
\includegraphics[width=\textwidth]{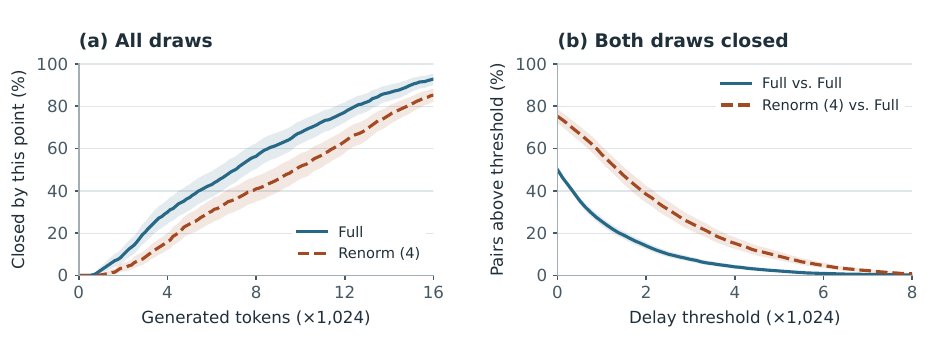}
\caption{When does thinking end? On GPQA-Diamond, each router generates eight responses to each of 198 questions ($T=1$, top-$p=1$). (a) Fraction of all draws that have emitted \closemark{} by each token budget. Early stops without closure remain in the denominator. (b) Among pairs that both close, fraction in which the first named policy closes later than a different Full draw by more than the indicated threshold. The Full--Full curve measures sampling variation. Bands are pointwise 95\% intervals from resampling questions, not pairs.}
\label{fig:gpqa_closure}
\end{figure*}

In a separate GPQA experiment, we use eight draws per question and router ($T=1$, top-$p=1$). By token 8,192, 56.4\% of Full draws have closed, compared with 41.0\% under four-expert Renorm. This gap of $-15.4$ percentage points (pp) $[-18.9,-12.0]$ includes all draws, without selecting for closure or delay (Figure~\ref{fig:gpqa_closure}a). By 16,384 tokens the gap narrows to $-7.6$~pp $[-10.2,-5.1]$.

Even two Full draws on the same question often close at different times. Among ordered pairs in which both draws close, one Full draw trails another by more than 128 tokens in 45.9\% of pairs. Replacing the first draw with Renorm raises this fraction to 73.4\%, a paired increase of $27.5$~pp $[24.0,31.0]$ (Figure~\ref{fig:gpqa_closure}b; Appendix~\ref{app:probes}). This timing shift does not by itself identify its mechanism.

\paragraph{Does Full recognize the delayed prefix as ready to close?}
In the single-draw probe cohort, 167 of 198 GPQA pairs close under both routers. In 116 pairs Renorm closes more than 128 tokens later. For the 62 delayed pairs that fit the probe budget, we score the Renorm prefix at two positions: where Full closed on its own trajectory ($c_8$) and where Renorm closed ($c_4$). Full assigns near-zero probability to the delimiter at $c_8$ on the Renorm trajectory, but 0.860 at $c_4$ (Table~\ref{tab:r6_k4_drift}). On these selected traces the two contexts differ even under the same evaluator. The repeated draws above control for variation in timing, not in these conditional probabilities.

\paragraph{Recovering completion vs.\ accuracy on pruned prefixes.}
We next start from unfinished top-2 GPQA traces rather than positions known to precede a delimiter. At 4,096 generated tokens, 166 of 198 traces are still open. We re-encode each prefix under five policies and sample three suffixes per policy within the remaining budget (Table~\ref{tab:r5_qwen_panel}). Continuing with Renorm produces no normal finishes in 498 draws. Restoring norm alone raises completion by 56.4~pp; restoring direction alone raises it by 79.9~pp.

The clearest separation comes from comparing full routing to direction restoration. Full yields six fewer normal finishes (392 vs.\ 398) but 131 more correct answers (295 vs.\ 164). The paired difference is $-1.2$~pp $[-8.6,+6.0]$ for completion and $+26.3$~pp $[+19.1,+33.5]$ for correctness (Table~\ref{tab:r5_qwen_contrasts}).

Similar completion rates need not mean that the same draws finish. In the 308 pairs where both policies finish normally, Full answers 234 correctly and direction restoration answers 136 correctly. These pairs account for 98 of the 131 additional correct answers. The deployable Auto rule also finishes more often than Full in this sample (82.1\% vs.\ 78.7\%) but answers fewer questions correctly (39.0\% vs.\ 59.2\%).

Both single-factor interventions improve completion over Renorm at all three cutoffs (Holm $p<0.001$ within each cutoff; Table~\ref{tab:r6_multicutoff}). Their smaller gains at later cutoffs coincide with a shorter suffix budget and a different set of open traces, so they do not isolate the effect of prefix depth.

% Generated from verified follow-up cells by analysis/render_orthoscale_r5.py.
\begin{table}[tbp]
\centering\small
\begin{tabular}{@{}lrr@{}}
\toprule
Continued with & C\&F (\%) & Box (\%) \\
\midrule
Neither (Renorm) & 0.0 & 0.0 \\
Norm only & 56.4 & 22.9 \\
Direction only & 79.9 & 32.9 \\
Both (full) & 78.7 & 59.2 \\
Auto & 82.1 & 39.0 \\
\bottomrule
\end{tabular}
\caption{Recovery from the same 166 Qwen3 GPQA prefixes, sampled under Renorm with two experts. At token 4,096 each arm receives three fresh suffix draws (498 per arm) and 12,288 tokens per draw. C\&F requires closure and a normal below-cap finish; Box credits a correct answer after closure. Only the crossed rows require both routed outputs per layer.}
\label{tab:r5_qwen_panel}
\end{table}

\section{Routing gain geometry and weight rules}
\label{sec:method}
Renormalizing weights after pruning does not preserve branch magnitude. For sorted router probabilities $p_i$, expert outputs $E_i$, and $m_j=\sum_{i\le j}p_i$, let $y_j=\sum_{i\le j}(p_i/m_j)E_i$. Retained gate mass $r$ and gate $\ell_2$ fraction $\rho$ are
\begin{equation}
 r=\frac{m_k}{m_{k_0}}, \qquad
 \rho=\left(\frac{\sum_{i\le k}p_i^2}{\sum_{i\le k_0}p_i^2}\right)^{1/2}.
 \label{eq:fractions}
\end{equation}
Renormalization after dropping positive mass always increases the gate norm by $G=\rho/r>1$ ($G^2$ is the gate-energy ratio of \citealp{zhu2026rscale}). Identifying this factor with the change in root-mean-square branch norm requires an additional assumption. One sufficient condition is $\mathbb{E}[\langle E_i,E_j\rangle\mid p]=\sigma^2(p)\delta_{ij}$ (Appendix~\ref{app:probes}).

In a 16-trace GPQA diagnostic, scaling by $1/G$ leaves a mean absolute relative norm error of 3.1--4.2\% at $k=4$ and 7.0--9.6\% at $k=2$ in the sampled layers from 6 to 36. At layer 47 these errors rise to 15.5\% and 34.7\% (Table~\ref{tab:token_diag}). Thus preserving gate norm is not equivalent to restoring the actual output norm in the preceding probes.

\paragraph{Fixed-endpoint rules and a tokenwise control.}
For fixed router logits, the three rules below keep the same top-$k$ experts and change only their weights. They use the top-$k_0$ logits without evaluating the dropped experts (implementation costs in Appendix~\ref{app:systems}):
\begin{equation}
 w_i(\lambda) = \frac{p_i}{m_{k_0}}\,\rho^{-\lambda}.
 \label{eq:auto}
\end{equation}
\textbf{Keep-Orig} ($\lambda=0$) scales $y_k$ by $r$, preserving the original weights \citep{ebing2026watch,chen2026twobudget}. This minimizes mean squared reconstruction error when the kept and dropped mixtures have zero conditional cross-moment. \textbf{L2 Restore} ($\lambda=1$) scales $y_k$ by $r/\rho$, exactly preserving the gate $\ell_2$ norm \citep[][App.~E]{zhu2026rscale}. \textbf{Auto} sets $\lambda=1-r$ to interpolate between these endpoints. We test whether adapting the exponent to the token helps beyond adapting the multiplier through $r$ and $\rho$ alone.

\section{Gain correction across expert budgets}
\label{sec:results}
% Numerical rows from the archived runs; captions revised for the preprint.
\begin{table*}[t]
\centering
\small
\renewcommand{\arraystretch}{1}
\begin{tabular}{@{}llrrrrrr@{}}
\toprule
 &  & \multicolumn{2}{c}{MATH-500} & \multicolumn{2}{c}{GPQA-Diamond} & \multicolumn{2}{c}{AIME 2025} \\
\cmidrule(lr){3-4}\cmidrule(lr){5-6}\cmidrule(lr){7-8}
$k$ & Routing & Box & Speed & Box & Speed & avg@8 & Speed \\
\midrule
8 & Full & 85.2 & 1.00 & 68.2 & 1.00 & 50.0 & 1.00 \\
\midrule
4 & Renorm & 83.0 & 0.96 & 61.4 & 0.97 & 35.8 & 1.03 \\
4 & Keep-Orig & 85.6 & 1.26 & 67.3 & 1.29 & 53.8 & 1.18 \\
4 & L2 Restore & 85.6 & 1.16 & 67.2 & 1.20 & 50.4 & 1.14 \\
4 & Auto & 85.6 & 1.21 & 66.2 & 1.24 & 47.5 & 1.15 \\
\midrule
2 & Renorm & 2.6 & 0.45 & 2.4 & 0.87 & 0.0 & 1.15$^\dagger$ \\
2 & Keep-Orig & 81.2 & 1.63 & 49.5 & 1.36 & 29.6 & 1.38 \\
2 & L2 Restore & 80.8 & 1.56 & 54.9 & 1.35 & 37.9 & 1.31 \\
2 & Auto & 82.4 & 1.65 & 52.0 & 1.36 & 31.2 & 1.30 \\
\bottomrule
\end{tabular}
\caption{Qwen3 under natural generation (one B200, $B=32$, 16,384-token cap). Box is post-delimiter boxed accuracy (\%); GPQA pools three seeds. AIME avg@8 is the percentage of all draws that are correct, closed and finished below the cap. MATH uses the unit-gain Full kernel (85.2\%; native Full: 84.6\%). Speed is $t_{\rm full}/t_{\rm arm}$. $^\dagger$On AIME, top-2 Renorm finishes the batch faster but delivers no correct answers: 42.5\% stop early without closing, while 48.3\% of Full draws hit the cap. Counts and lengths: Tables~\ref{tab:qwen_math_detail}--\ref{tab:qwen_aime_detail}.}
\label{tab:qwen_main}
\end{table*}

\paragraph{Four experts: the weighting rule changes the speed comparison.}
On MATH, four-expert Renorm takes 1,299.5~s and Keep-Orig takes 989.4~s. The two policies execute the same number of experts, but generate 5,998 and 4,656 tokens per problem, respectively. Keep-Orig yields a $1.26\times$ speedup over Full on MATH and $1.29\times$ on GPQA. The paired accuracy changes are $+0.4$~pp $[-1.21,+2.01]$ and $-0.8$~pp $[-4.21,+2.36]$. Neither interval rules out a loss of more than one point.

At $k=4$, Keep-Orig matches or exceeds Auto's observed accuracy on all three tasks (Table~\ref{tab:qwen_main}). At $k=6$, Keep-Orig, a fixed $\lambda=0.25$ and Auto all shorten batch time on these tasks, but the gains are smaller. The six-expert grid uses a contemporaneous Full reference (Appendix~\ref{app:six}); it does not establish simultaneous noninferiority (Table~\ref{tab:r6_claim_audit}).

\paragraph{Two experts: stopping rescue vs.\ task difficulty.}
At 16k, only 24 of 500 MATH responses finish normally under two-expert Renorm. A permissive grader credits 162 responses (32.4\%), but only 13 (2.6\%) contain a correct post-delimiter box. Auto delivers 412 correct boxes. Of the net gain of 399, 387 come from pairs in which only Auto finishes normally (Table~\ref{tab:term_4way}). Auto still trails the unit-gain Full reference by 2.8~pp (Auto minus Full: $[-5.16,-0.44]$) despite a $1.65\times$ speedup.

The distinction between comparators matters. All three corrections improve accuracy over same-budget Renorm in each of the seven tested 16k task--budget combinations at $k\in\{2,3,4\}$ (Holm $p\le0.032$ within each combination; Table~\ref{tab:cis}). Against Full, however, two-expert Auto loses 16.2~pp on GPQA and 18.8~pp on AIME. Even L2 Restore loses 13.3 and 12.1~pp, respectively.

\paragraph{Decoupling output caps from stopping failure (32k controls).}
On MATH-500, doubling the cap raises top-2 Renorm accuracy from 13 to 15 correct boxes in 500 attempts (13 gains, 11 losses; exact McNemar $p=0.839$). At each budget, only 24 of 500 responses finish normally. At 32k, 270 stop early without closing and 206 hit the cap. The 16k limit alone therefore cannot explain the low delivery rate (Table~\ref{tab:r6_cap32k}).

On AIME, the share of Full draws reaching the cap falls from 48.3\% to 11.7\%. Full's avg@8 rises from 50.0\% to 80.8\%, while $k=4$ Keep-Orig rises from 53.8\% to 74.6\%. The paired Keep-Orig minus Full difference changes from $+3.75$~pp $[0.00,+7.50]$ to $-6.25$~pp $[-14.58,+2.08]$. This reverses the point ranking, but neither interval excludes zero. These within-budget comparisons are not a test of the router-by-budget interaction. All four policies at 32k solve 26 of 30 problems at least once, despite a 9.6~pp range in correct-draw rates.

\paragraph{Does each token need its own exponent?}
We keep each token's $r$ and $\rho$ but replace the exponent with $1-k/k_0$ or a value drawn from a shuffled calibration bank. In greedy decoding, Auto outperforms a layer-mean \emph{gain} on four-expert GPQA (68.2\% vs.\ 62.1\%), yet all eight intervals comparing Auto with fixed or shuffled \emph{exponents} on MATH and GPQA include zero (Tables~\ref{tab:exponent} and~\ref{tab:ablations}). The distinction matters: a fixed exponent still produces token-dependent weights.

On sampled GPQA, Auto matches or trails both controls in point accuracy. Its difference from the fixed exponent is $-1.5$~pp $[-4.7,+1.9]$ at $k=4$ and $-2.2$~pp $[-6.6,+2.0]$ at $k=2$ (Table~\ref{tab:r6_t06_exponent}). We find no consistent benefit from this particular adaptive exponent.

% Generated by analysis/make_orthoscale_geometry.py.
\begin{table}[t]
\centering\small
\setlength{\tabcolsep}{4pt}
\begin{tabular}{@{}lrrrr@{}}
\toprule
 & \multicolumn{2}{c}{MATH-500} & \multicolumn{2}{c}{GPQA} \\
\cmidrule(lr){2-3}\cmidrule(l){4-5}
Rule & $k=4$ & $k=2$ & $k=4$ & $k=2$ \\
\midrule
Auto ($1-r$) & 85.6 & 82.4 & 68.2 & 46.5 \\
Fixed $\lambda$ & 86.0 & 82.8 & 65.2 & 49.5 \\
Mean gain & 85.0 & 82.4 & 62.1 & 50.5 \\
Shuffled gain & 86.4 & 82.8 & 67.2 & 47.5 \\
Shuffled $\lambda$ & 85.4 & 81.4 & 69.2 & 51.5 \\
\bottomrule
\end{tabular}
\caption{Does matching the exponent to the token improve accuracy? Qwen3 strict boxed scores (\%), with greedy decoding on both tasks. Fixed and shuffled $\lambda$ preserve the token's own gates; the latter draws the exponent from layer-specific calibration values. Unlike Table~\ref{tab:qwen_main}, the GPQA results here are not sampled.}
\label{tab:exponent}
\end{table}

\paragraph{Calibration transfer.}
On MATH-500, layer-wise distribution alignment (LDA; \citealp{kim2026distribution}) and RScale \citep{zhu2026rscale} score 82.0\% and 81.0\% when calibrated for two experts. Reusing four-expert fits at two experts lowers these scores to 70.4\% and 72.0\%. Auto (82.4\%) and Keep-Orig (81.2\%) need no calibration. The paired difference between Auto and RScale fitted for two experts is $+1.4\;[-1.1,+3.9]$~pp.

\section{How much time does shorter generation save?}
\label{sec:systems}
\begin{figure*}[t]
\centering
\includegraphics[width=\textwidth]{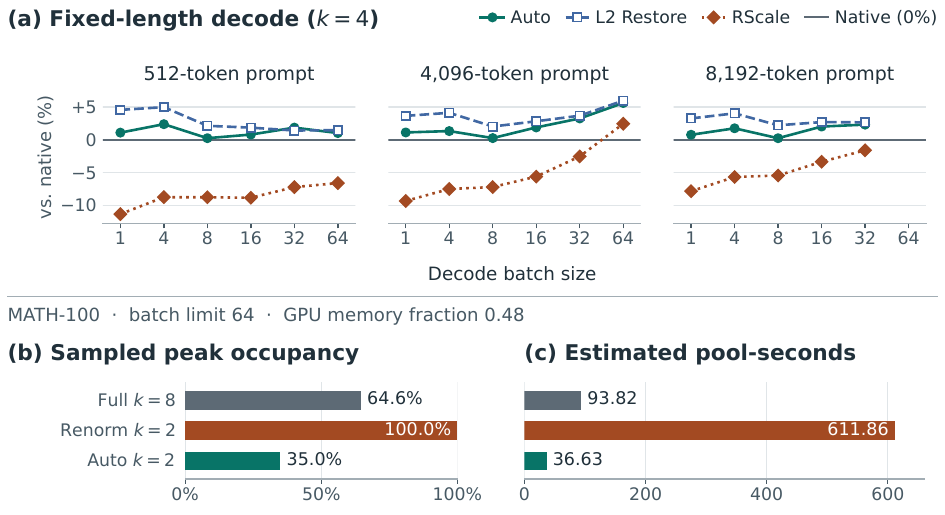}
\caption{Two views of Qwen3 serving cost. (a) Fixed-length decode speedup relative to native $k=4$ varies with batch size and context length. (b--c) Under natural generation on MATH-100 (88~GiB, $B=64$), top-2 Renorm saturates the KV pool (100\% peak), whereas Auto peaks at 35--38.5\% and cuts cumulative pool occupancy by $\sim$60\% under identical reserved memory.}
\label{fig:systems}
\end{figure*}

\paragraph{Faster batches need not deliver more correct answers.}
Relative to Full, $k=2$ Auto delivers $\CorrectRateMath\times$ as many strict MATH answers/s and $\CorrectRateGPQA\times$ on GPQA, but only $\CorrectRateAIME\times$ as many correct C\&F draws/s on AIME despite finishing $1.30\times$ faster (75 vs.\ 120; Table~\ref{tab:delivered_rate}). At $k=4$, Keep-Orig raises delivered rate to $1.26\text{--}1.28\times$ at 16k ($0.98\times$ on 32k AIME).

\paragraph{Warmed repeats and length-schedule replay.}
After an untimed warmup, three MATH-500 repetitions give $1{,}254.9\pm0.1$~s for Full, $961.6\pm0.1$~s for four-expert Keep-Orig, and $748.8\pm7.2$~s for two-expert Auto (mean $\pm$ SD; Table~\ref{tab:r6_warm_math}). These times include changes in both execution and the number of generated tokens.

To separate these effects, we force each router to generate the per-request lengths recorded under each policy. Full takes 1,250.8~s on its own schedule and 954.0~s on Auto's. Auto takes 1,008.3 and 750.7~s on the same two schedules. Averaging the two orders of switching router and schedule assigns $55.43\pm0.25\%$ of the replayed log speedup to length for $k=2$ Auto and $65.99\pm0.15\%$ for $k=3$ Keep-Orig (Table~\ref{tab:r6_replay_3rep}). The replay fixes lengths, not token identities; the remainder includes changes in expert load, not just kernel time.

\paragraph{Timestamp-integrated KV-cache occupancy.}
In a separate natural-generation experiment on 100 MATH prompts ($B=64$, 88~GiB pool), we sample live key--value (KV) cache occupancy every 0.25~s. Top-2 Renorm fills the pool and uses 634.9 pool-seconds, $6.86\times$ Full's 92.51. Auto at $k=2$ uses 37.70 pool-seconds ($-59.3\%$) and Keep-Orig at $k=3$ uses 38.14 ($-58.8\%$; Table~\ref{tab:r6_kv_hf}). These differences combine occupancy and elapsed time; the reserved memory is unchanged.

\section{Transfer across NLP tasks and architectures}
\label{sec:cross}
\paragraph{Instruction following and reading comprehension.}
On IFEval and Belebele, four-expert Renorm increases mean output length by 42\% and 38\%, respectively. The batches run at $0.82\times$ and $0.84\times$ Full speed (Table~\ref{tab:r7_nlp_main}). At two experts the failure modes differ: 95.0\% of IFEval responses hit the 8k cap, whereas 39.2\% of Belebele responses stop early without closing.

Gain corrections at $k=2$ restore Belebele accuracy from 0.9\% to 84.0--86.9\% and run at $1.22\text{--}1.34\times$ Full speed. On IFEval, even the most accurate two-expert correction, L2 Restore, reaches only 71.5\% compared with Full's 88.5\% and runs at $0.46\times$ Full speed. At $k=4$, all three rules improve over Renorm on IFEval (Holm $p\le0.018$), but none matches Full's point accuracy.

\paragraph{A completion gap on Arabic items.}
On 200 Arabic Belebele questions, two-expert Keep-Orig answers 169 correctly and L2 Restore answers 138. Unlike the GPQA recovery comparison, most of this gap comes from pairs in which only one policy finishes normally (25 of 31 additional correct answers; Table~\ref{tab:nlp_paired}). On the same source questions in Chinese and Japanese, L2 Restore instead has a small point advantage. This exploratory contrast concerns these translations and prompts, not a causal effect of script. The German subset contains different questions and is excluded from the matched contrast (Appendix~\ref{app:cross}).

% Numerical rows from the archived runs; captions revised for the preprint.
\begin{table}[t]
\centering\small
\setlength{\tabcolsep}{3.5pt}
\begin{tabular}{@{}llrrrr@{}}
\toprule
 &  & \multicolumn{2}{c}{IFEval (En)} & \multicolumn{2}{c}{Belebele (4 lg.)} \\
\cmidrule(lr){3-4}\cmidrule(l){5-6}
$k$ & Rule & Strict & Sp. & Box & Sp. \\
\midrule
8 & Full & 88.5 & 1.00 & 92.0 & 1.00 \\
\midrule
4 & Renorm & 79.3 & 0.82 & 91.0 & 0.84 \\
4 & Keep-Orig & 83.4 & 1.01 & 92.8 & 1.32 \\
4 & L2 Restore & 85.4 & 1.07 & 92.0 & 1.20 \\
4 & Auto & 85.8 & 1.02 & 93.1 & 1.30 \\
\midrule
2 & Renorm & 0.0 & 0.20 & 0.9 & 0.26 \\
2 & Keep-Orig & 34.9 & 0.25 & 85.8 & 1.27 \\
2 & L2 Restore & 71.5 & 0.46 & 84.0 & 1.22 \\
2 & Auto & 66.4 & 0.39 & 86.9 & 1.34 \\
\bottomrule
\end{tabular}
\caption{Qwen3, greedy decoding, $B=32$, 8,192-token cap, warmed. IFEval: prompt-level strict accuracy (\%, 541 prompts). Belebele: post-delimiter boxed accuracy (\%, 200 questions per language). Sp.: batch speed relative to Full. See Tables~\ref{tab:r7_nlp_detail} and~\ref{tab:nlp_paired} for breakdowns and paired intervals.}
\label{tab:r7_nlp_main}
\end{table}

\paragraph{Gemma-4: Sandwich-LN placement and formatting.}
Gemma-4 normalizes its routed branch before adding a shared feed-forward branch \citep{takase2023sandwich}. Positive scalars before this normalization approximately cancel (Appendix~\ref{app:probes}). On four-expert GPQA, pre-norm LDA raises boxed accuracy from 53.0\% to 59.6\%, but accuracy allowing an unboxed final option falls from 64.3\% to 61.6\% at nearly unchanged length. After normalization, scaling by $\rho$ \citep{ebing2026watch} beats scaling by $r$ (56.7\% vs.\ 27.6\% final-option accuracy), but trails the unscaled branch (64.3\%) and shuffled $\rho$ (59.6\%; Table~\ref{tab:gemma_summary}). Correlated early-layer outputs provide one possible explanation for the weak performance of the isotropic proxy (Table~\ref{tab:gemma_gram}).

% Generated by analysis/make_orthoscale_controls.py from analysis/ortho_r4_master_stats.json. Do not edit by hand.
\begin{table}[t]
\centering\small
\setlength{\tabcolsep}{4pt}
\begin{tabular}{@{}lrrrr@{}}
\toprule
Arm & Box & MC & Gen. & Speed \\
\midrule
Full ($k=8$) & 67.8 & 69.5 & 10,792 & 1.00 \\
Renorm ($k=4$) & 53.0 & 64.3 & 11,459 & 1.03 \\
Pre-norm LDA & 59.6 & 61.6 & 11,452 & 1.02 \\
Post-norm $r$ & 11.3 & 27.6 & 10,469 & 1.10 \\
Post-norm $\rho$ & 49.0 & 56.7 & 10,440 & 1.11 \\
Post-norm shuf.\ $\rho$ & 52.2 & 59.6 & 10,207 & 1.14 \\
\bottomrule
\end{tabular}
\caption{Gemma-4 GPQA summary (3 seeds, $k=4$ except Full). Box requires a post-delimiter box; MC also accepts an unboxed final option. Full details and CIs: Tables~\ref{tab:cross_arch} and~\ref{tab:cis_cross}.}
\label{tab:gemma_summary}
\end{table}

\paragraph{GPT-OSS: coarser granularity and recovery.}
GPT-OSS-20B routes $k_0=4$ of 32 experts (MXFP4 eager). Halving to $k=2$ gives milder inflation: Auto's gains over Renorm on MATH-200 ($+3.0$~pp), GPQA ($+6.6$), and AIME ($+6.7$) all have CIs spanning zero (Table~\ref{tab:oss_full}). At $k=1$, Auto rescues MATH-200 (1.0\%$\to$52.5\%) at only $0.73\times$ full speed. On Harmony prefixes at $L=2{,}048$ (Appendix~\ref{app:recovery}), single-factor norm ($+66.7$~pp) and direction ($+60.0$~pp) strongly rescue $k=1$ completion ($n=35$, Holm $p<0.001$), whereas neither is resolved at $k=2$ ($+3.5$/$-2.4$~pp; $n=96$; Tables~\ref{tab:r5_oss_counts}--\ref{tab:r5_oss_contrasts}).

\section{Related work}
\label{sec:related}
\paragraph{Expert selection versus branch weighting.}
Test-time expert reduction changes which experts run through pruning, skipping, search or sampling \citep{lu2024not,huang2024harder,han2025des,expertsample,chen2026twothirds,steimle2026skip}. A separate decision is how to weight the experts that remain. \citet{ebing2026watch} study norm overshoot in multilingual MoEs, and \citet{chen2026twobudget} decouple the normalization and execution budgets. LDA \citep{kim2026distribution} and RScale \citep{zhu2026rscale} use calibrated statistics or gate energy. We use these approaches as comparisons to ask how weighting affects the transition from reasoning to answering and the workload generated before that transition.

\paragraph{Deliberate versus inadvertent length shifts.}
Reasoning length can be controlled through prompts, control tokens and stopping rules \citep{chen2025overthinking,muennighoff2025s1,pu2025thoughtterminator,wen2026budgetthinker}. \citet{wang2025rice} use experts to steer reasoning effort deliberately. We hold prompts and decoding settings fixed within comparisons and measure length changes induced by compression.

\citet{nguyen2026stop} find that weight-pruned models can still recognize where the dense model would stop. Our four-expert result resembles this behavior, but at two experts even the local delimiter probability collapses. \citet{park2026slimwise} show that pruning the expert pool can change output length and study handing a full prefill cache to a pruned decoder. We instead vary the active budget and weights per token, then replay output lengths to measure their contribution to batch time.

\section{Conclusion}
\label{sec:conclusion}
The number of active experts determines neither how long a reasoning model will generate nor how many correct answers it will deliver per second. On Qwen3, reducing the expert budget can delay the transition to answering. At two experts, changing the routed update also sharply reduces the probability of closing at prefixes where Full would stop. Restoring completion does not ensure a correct answer.

For evaluation, we recommend reporting natural batch time alongside strict answer accuracy, separating early stops from cap hits, and repeating comparisons at a larger budget when many requests hit the cap. Fixed-length benchmarks remain useful for profiling execution, but they omit the change in workload that accounted for most of the log speedup in our two replays.\label{sec:main_end}

\section*{Limitations}
Our closing probes select short enough traces for teacher forcing. We have a Full--Full control for closure times but not for the fixed-prefix probability comparison on delayed draws. Continuations re-encode the prefix under each policy rather than switching a live KV cache. Neither design identifies which layer changes would recover normal completion from the start of generation.

We evaluate four language subsets, not a balanced sample of languages or scripts. The probes do not test multilingual traces. Output budgets still constrain the results: 11.7--20.4\% of 32k AIME draws reach the cap. Neither four- nor six-expert results establish simultaneous noninferiority across tasks.

We study three checkpoints with different training, expert granularity and normalization. They do not isolate these factors. The isotropic approximation weakens in Qwen3's last layer and Gemma's early layers. We did not measure GPT-OSS Gram matrices. Our systems results concern single-GPU offline batches, not online latency targets, multi-node expert parallelism or energy consumption.

\section*{Ethical considerations}
All experiments use publicly available benchmarks and open-weight models without personal data or human subjects. Aggressive expert pruning can return fluent but incorrect or constraint-violating answers faster, posing reliability risks if deployed without strict accuracy auditing. GPU wall time and KV occupancy are operational proxies rather than direct measurements of energy or carbon footprint.

\bibliography{orthoscale_refs,orthoscale_context,benchmarks}
\appendix
\clearpage
\section{Derivations and trace diagnostics}
\label{app:probes}

\paragraph{Gate norm: an identity.}
Renormalization increases the norm of the \emph{weights} whenever it drops positive mass. To see why, let $g_i=p_i/m_{k_0}$ be the full weights for $i\le k_0$, in descending order, and $r=\sum_{i\le k}g_i$ the retained mass.
Write $a=\sum_{i\le k}g_i^2$ and $b=\sum_{k<i\le k_0}g_i^2$. The squared norm is $a+b$ for the full weights and $a/r^2$ for the renormalized weights (zero on dropped experts). The pruned/full norm ratio is therefore $G=\rho/r$, with $\rho^2=a/(a+b)$.
For $0<r<1$, the gate-weighted mean among kept experts, $a/r$, is at least the corresponding mean among dropped experts, $b/(1-r)$: every kept weight is at least as large as every dropped weight. Thus $\rho^2\ge r$ and $G^2\ge 1/r>1$. The top $k$ weights also retain at least their proportional share, $r\ge k/k_0$, so $0<1-r\le1-k/k_0$. If no mass is dropped, the weights are unchanged.

\paragraph{Branch norm: a moment assumption.}
For expert outputs $E_i$, let $H_{ij}=\langle E_i,E_j\rangle$. Any weight vector $w$ determined by the router satisfies
$\mathbb E[\|\sum_i w_i E_i\|^2\mid p]=w^\top\mathbb E[H\mid p]w$.
Under the isotropic second-moment assumption $\mathbb E[H\mid p]=\sigma^2(p)I$, the ratio of conditional root-mean-square (RMS) branch norms, pruned over full, equals $G$. This need not hold on each token.
If $\mathbb E[H\mid p]$ instead has diagonal $\sigma^2$ and off-diagonal $c\sigma^2$, the expected squared norm of a unit-sum mixture is
\begin{equation}
 \sigma^2\big[(1-c)\|w\|^2+c\big].
\end{equation}
For $c>0$, the pruned/full RMS ratio is closer to one than $G$. Correcting by $1/G$ can then leave the branch too small. On the recorded tokens, we measure relative norm error after correction as $(1/G)\|y_k\|/\|y_{k_0}\|-1$ (Table~\ref{tab:token_diag}).

\paragraph{Reconstruction versus norm matching.}
Keep-Orig and L2 Restore target different quantities. For reconstruction, choose $s$ to minimize $\mathbb E[\|s y_k-y_{k_0}\|^2\mid p]$.
Let $y_D$ be the mixture of the dropped experts normalized by their own mass. Substituting $y_{k_0}=r y_k+(1-r)y_D$ and setting the derivative to zero gives
\begin{equation}
 s^*= r+(1-r)\frac{\mathbb E[\langle y_k,y_D\rangle\mid p]}
                         {\mathbb E[\|y_k\|^2\mid p]},
 \label{eq:mmse_normal}
\end{equation}
provided the expected kept-branch energy is nonzero. A zero conditional cross-term suffices for Keep-Orig's $s^*=r$; pairwise orthogonality is unnecessary. If all experts are identical and nonzero, $s^*=1$, not $r$. L2 Restore's $s_1=r/\rho$ instead matches the full \emph{gate norm} exactly and the conditional branch RMS under the isotropic model.

For a given $\lambda\in[0,1]$, minimizing $(1-\lambda)\log^2(s/r)+\lambda\log^2(s/s_1)$ over $s>0$ gives $\log s=(1-\lambda)\log r+\lambda\log s_1$, or $s=r\rho^{-\lambda}$. This interpolation does not select $\lambda$. Auto sets $\lambda=1-r$ (Equation~\ref{eq:auto}); its gate norm relative to full routing is $\rho^{1-\lambda}=\rho^r$, between Keep-Orig's $\rho$ and L2 Restore's 1. This identity does not bound final-answer accuracy.
Both $r$ and $\rho$ can be computed from exponentials of logits shifted by their maximum: the full softmax denominator cancels. Auto still needs the retained mass $r$ to set its exponent.

\paragraph{Scaling after normalization.}
Gemma adds $u_k=N_2(y_k)$ to a shared branch, then normalizes their sum. With $N_2(y)=g\odot y/\sqrt{\|y\|^2/D+\epsilon}$, a positive gain applied before $N_2$ approximately cancels when the scaled and unscaled mean squares both dominate $\epsilon$. A channel-wise affine map can still change direction.
After $N_2$ but before addition, the least-squares scalar for reconstructing $u_{k_0}$ from $u_k$ on one token is $\alpha^*=\langle u_k,u_{k_0}\rangle/\|u_k\|^2$.
In the $\epsilon\to0$ limit, $\alpha^*=\rho$ if $g$ is uniform and the expert outputs are orthogonal with equal norms \emph{on that token}. Here $\rho$ uses $q_i=p_i s_i$ in place of $p_i$ in the squared-gate ratio, where $s_i$ is Gemma's per-expert multiplier.

Isotropy \emph{in expectation} is not enough. Take two expert outputs $u\ne0$ and $\xi u$, with $\xi=\pm1$ equiprobable, weights $(0.6,0.4)$ and $k=1$. Their conditional expected Gram matrix is proportional to the identity. Yet for either sign, both the kept and the full output point along $u$. They normalize to the same vector in the zero-$\epsilon$ limit, giving $\alpha^*=1$ while $\rho=0.6/\sqrt{0.52}\approx0.832$. In general, $\rho$ is only a proxy for the optimal post-normalization scalar.

\paragraph{Qwen3: projection and stopping probes.}
In each of 48 layers we evaluate the eight selected experts at the same hidden state and form their $8\times 8$ Gram matrix in double precision. For the top-four correlation matrix, we summarize its eigenvalues $\nu_i$ by the participation ratio $(\sum_i \nu_i)^2/\sum_i\nu_i^2$.
The oracle scalar rescales the kept mixture; a second oracle fits four free coefficients in the kept experts' span. Both use the full output as their target, so neither is an inference-time baseline. In a separate 16-trace audit, the scalar removes 99.0\% of the squared error that the unrestricted within-span fit can remove, not 99\% of total pruning error.

The initial 12-position stopping probe in Table~\ref{tab:dir_norm} used 12 of 16 full-model GPQA traces closing within 10,240 tokens. To examine two tasks and quantify sampling uncertainty, Table~\ref{tab:r6_stopping_full} expands this protocol to 256 closed full-model traces (128 GPQA + 128 MATH-500, $\le 10{,}240$ tokens), evaluating $k=2$, $k=4$, and full-router $\beta=1.35$ with 20,000-resample question bootstraps, medians, IQRs, Top-1 delimiter rates, and last-256-position KL divergence. \emph{Selection funnel (source trajectories: seed~1, $T=1.0$, top-$p=1.0$, 16,384-token cap):} on GPQA ($N=198$), 185 full-model traces closed (13 unclosed), 57 closed after 10,240 total tokens, and \emph{all} 128/128 eligible traces entered the probe; on MATH-500 ($N=500$), 481 closed (19 unclosed), 45 closed after 10,240 tokens, and the first 128 of 436 eligible traces in dataset order entered to match GPQA's sample size.

Table~\ref{tab:r6_layer_band} partitions Qwen3's 48 layers into four 12-layer bands across 128 traces (64 GPQA + 64 MATH-500) to measure the effect of restoration (restoring norm, direction, or full routing in one band of an otherwise $k=2$ Renorm model) and corruption (substituting top-2 norm, direction, or both in one band of an otherwise Full $k=8$ model). Table~\ref{tab:r6_k4_drift} compares closing contexts on matched GPQA traces (same seed~1, $T=1.0$, top-$p=1.0$ source cohort) where $k=4$ Renorm closed more than 128 tokens later than Full $k=8$, probing $P(\closemark)$ along the $k=4$-generated trajectory at both Full's closing index $t=c_8$ and $k=4$'s closing index $t=c_4$. \emph{Selection funnel:} across all 198 matched GPQA questions, 167 closed under both arms (mean $c_4-c_8=+1{,}273$ tokens, median $+1{,}038$), 18 closed only under Full $k=8$ ($k=4$ Renorm failed to close), 5 closed only under $k=4$, and 8 closed under neither. Among the 167 jointly closed pairs, 116 (69.5\%) satisfied $c_4>c_8+128$, 8 (4.8\%) were within $\pm 128$ tokens, and 43 (25.7\%) closed earlier under $k=4$. All 62 of the 116 lengthened pairs fitting within the 10,240-token Hugging Face cap entered Table~\ref{tab:r6_k4_drift}; the excluded 54 lengthened pairs (plus 18 unclosed under $k=4$) represent an even longer $k=4$ tail. In all teacher-forced probes, token IDs are fixed while downstream layer hidden states respond to the intervention.

\paragraph{Repeated-draw control for closure times.}
Figure~\ref{fig:gpqa_closure} uses a separate set of GPQA-Diamond runs with eight samples per question and policy (seed 0, $T=1$, top-$p=1$, batch limit 8, 16,384 output tokens). We use the one-based position of the first \closemark{} in the generated tokens. The fraction closed by a given position divides by all 1,584 draws for that policy, not just those that reach the position. Thus a stop without the delimiter never counts as a closure. At the cap, 1,471 Full and 1,351 Renorm draws have closed. These are delimiter counts, not C\&F counts.

For the conditional comparison we form all $8\cdot7$ ordered pairs of distinct draw indices $(i,j)$ for each question. The reference is Full draw $i$; draw $j$ comes from Full or four-expert Renorm. We exclude $i=j$ in both cases and retain pairs with two observed closures. We pool counts across questions, so questions with more eligible pairs have more weight in this comparison. The delay exceeds 128 tokens in 4,560/9,930 Full--Full pairs and 6,659/9,072 Renorm--Full pairs. As a sensitivity check, restricting both generated responses to at most 10,240 tokens gives 2,767/6,204 and 3,805/4,878, respectively. This restriction differs from the total context limit of the teacher-forced probe.

All intervals here use 20,000 paired bootstrap resamples of the 198 questions. Each resample keeps all draws and recomputes both ratios, including their denominators. Neither the pairs nor the points along a curve are independent replicates. The intervals are pointwise, and the curves describe closure within a finite budget, not a hazard conditional on still generating.

\paragraph{Within-token alignment and across-token prediction.}
For Gemma, let $K$ and $D'$ be the kept and dropped sums with their full-router weights, including expert multipliers. Table~\ref{tab:gemma_gram} measures $\alpha^*$ directly and reports the signed within-token cross-term $2\langle K,D'\rangle/\|K+D'\|^2$. Its mean is positive at every sampled layer. At layer 7, $\bar{\alpha}^*=0.988$ and $\bar\rho=0.886$; scaling by $\rho$ raises local relative error from 0.257 (unscaled) to 0.277.

Table~\ref{tab:tail_probe} instead measures how the dropped residual varies \emph{across} tokens. Its effective rank is $(\sum_i \sigma_i^2)^2/\sum_i\sigma_i^4$, where $\sigma_i$ are the dropped-residual singular values. This rank measures neither within-token alignment nor how accurately the residual can be predicted. On four held-out Qwen3 traces at $k=2$, adding the width-512 tail predictor reduces layer-47 relative error from 0.581 to 0.222. Middle layers show little or no benefit; layer 36 improves from 0.584 to 0.541.

% Generated by analysis/make_orthoscale_geometry.py.
\begin{table*}[t]
\centering\small
\begin{tabular}{@{}lrrrrrrrr@{}}
\toprule
Layer & $R_4$ & $R_2$ & Med$_4$ & IQR$_4$ & MAE$_4$ & MAE$_2$ & CV$_4$ & Cross (\%) \\
\midrule
0 & 1.245 & 1.480 & -0.046 & 0.083 & 0.066 & 0.193 & 0.359 & 20.1 \\
6 & 1.354 & 1.850 & +0.010 & 0.045 & 0.032 & 0.071 & 0.236 & 5.6 \\
12 & 1.358 & 1.870 & +0.006 & 0.053 & 0.036 & 0.077 & 0.240 & 5.6 \\
18 & 1.345 & 1.852 & +0.002 & 0.050 & 0.031 & 0.070 & 0.228 & 5.5 \\
24 & 1.353 & 1.859 & -0.001 & 0.058 & 0.038 & 0.084 & 0.234 & 6.5 \\
30 & 1.349 & 1.860 & +0.008 & 0.048 & 0.031 & 0.071 & 0.223 & 4.2 \\
36 & 1.359 & 1.859 & +0.010 & 0.061 & 0.042 & 0.096 & 0.280 & 6.3 \\
42 & 1.370 & 1.893 & +0.031 & 0.057 & 0.053 & 0.125 & 0.384 & 5.5 \\
47 & 1.127 & 1.212 & -0.145 & 0.119 & 0.155 & 0.347 & 0.499 & 32.5 \\
\bottomrule
\end{tabular}
\caption{Qwen3 geometry on 16 GPQA traces. $R_k$ is the measured mean norm ratio $\|y_k\|/\|y_8\|$, not the squared gate ratio $G^2$. Med, IQR and MAE describe the tokenwise relative error after multiplying by $1/G$. CV is the coefficient of variation in kept expert norms; Cross is the retained--dropped cross-Gram fraction.}
\label{tab:token_diag}
\end{table*}

\begin{table*}[t]
\centering\small
\begin{tabular}{@{}llrrrrr@{}}
\toprule
$k$ & Outcome & $d_8,n_8$ & $d_8,n_k$ & $d_k,n_8$ & $d_k,n_k$ & Auto \\
\midrule
4 & Mean $P(\mathrm{close})$ & 0.947 & 0.854 & 0.989 & 0.984 & 0.987 \\
4 & Top-1 close fraction & 1.000 & 0.917 & 1.000 & 1.000 & 1.000 \\
4 & Mean next-token KL & 0.000 & 0.060 & 0.077 & 0.136 & 0.083 \\
2 & Mean $P(\mathrm{close})$ & 0.947 & 0.718 & 0.507 & 0.034 & 0.811 \\
2 & Top-1 close fraction & 1.000 & 0.750 & 0.667 & 0.083 & 0.917 \\
2 & Mean next-token KL & 0.000 & 0.260 & 0.370 & 0.978 & 0.360 \\
\bottomrule
\end{tabular}
\caption{Qwen3 on the same 12 full-model GPQA prefixes. $d_j,n_j$ denote the direction and norm of the branch using $j$ experts. Close is evaluated immediately before the reference delimiter; KL is measured from the full-model next-token distribution over the last 256 predictive positions.}
\label{tab:dir_norm}
\end{table*}

\begin{table*}[t]
\centering\small
\begin{tabular}{@{}lrrrrrrrr@{}}
\toprule
Layer & Cross & CV & $\bar r$ & $\bar\rho$ & $\bar\alpha^*$ & Err(1) & Err($\rho$) & Err($r$) \\
\midrule
0 & +0.112 & 0.830 & 0.709 & 0.922 & 0.985 & 0.163 & 0.185 & 0.334 \\
7 & +0.173 & 0.400 & 0.657 & 0.886 & 0.988 & 0.257 & 0.277 & 0.414 \\
15 & +0.191 & 0.318 & 0.629 & 0.860 & 0.952 & 0.330 & 0.341 & 0.460 \\
22 & +0.175 & 0.447 & 0.697 & 0.914 & 0.935 & 0.288 & 0.284 & 0.380 \\
29 & +0.125 & 0.437 & 0.680 & 0.897 & 0.896 & 0.362 & 0.346 & 0.423 \\
\bottomrule
\end{tabular}
\caption{Gemma-4 within-token Gram and post-normalization errors, $k=4$, on 16 GPQA traces. Cross measures the signed contribution of the kept--dropped cross term to full-branch energy. Err$(c)=\|c u_4-u_8\|/\|u_8\|$. Bars denote averages.}
\label{tab:gemma_gram}
\end{table*}

\begin{table*}[t]
\centering\small
\begin{tabular}{@{}llrrrrrrrr@{}}
\toprule
Model & Layer & $r_4$ & Base$_4$ & MLP$_4$ & Tail$_4$ & $r_2$ & Base$_2$ & MLP$_2$ & Tail$_2$ \\
\midrule
Qwen3 & 0 & 15.6 & 0.235 & 0.179 & 0.179 & 12.4 & 0.487 & 0.327 & 0.328 \\
 & 12 & 395.8 & 0.368 & 0.383 & 0.389 & 300.5 & 0.571 & 0.565 & 0.569 \\
 & 24 & 459.1 & 0.404 & 0.449 & 0.447 & 354.0 & 0.614 & 0.621 & 0.629 \\
 & 36 & 231.9 & 0.360 & 0.363 & 0.361 & 155.6 & 0.584 & 0.546 & 0.541 \\
 & 47 & 2.3 & 0.285 & 0.140 & 0.133 & 2.1 & 0.581 & 0.224 & 0.222 \\
\midrule
Gemma-4 & 0 & 24.4 & 0.205 & 0.165 & 0.164 & 38.2 & 0.358 & 0.320 & 0.316 \\
 & 7 & 6.3 & 0.283 & 0.213 & 0.212 & 13.4 & 0.482 & 0.404 & 0.402 \\
 & 15 & 7.5 & 0.352 & 0.287 & 0.286 & 17.6 & 0.564 & 0.499 & 0.497 \\
 & 22 & 39.8 & 0.291 & 0.264 & 0.262 & 107.5 & 0.542 & 0.509 & 0.508 \\
 & 29 & 31.8 & 0.368 & 0.347 & 0.343 & 33.6 & 0.612 & 0.581 & 0.579 \\
\bottomrule
\end{tabular}
\caption{Across-token effective rank $r_k$ and held-out relative error of the dropped residual. Base uses the uncorrected retained contribution; MLP and Tail add a width-512 SwiGLU or router-modulated predictor trained on 12 traces and tested on four disjoint traces. Subscripts are the expert budget, not the retained mass.}
\label{tab:tail_probe}
\end{table*}

% Generated by analysis/render_orthoscale_r6.py from analysis/ortho_r6_master_stats.json.
\begin{table*}[tbp]
\centering\footnotesize
\setlength{\tabcolsep}{3.0pt}
\begin{tabular}{@{}lrrrrrrr@{}}
\toprule
Condition & GPQA ($n=128$) & MATH ($n=128$) & Pooled ($n=256$) [95\% CI] & Med. & IQR & Top-1 & KL$_{256}$ \\
\midrule
Full ($d_8, n_8$) & 0.962 & 1.000 & 0.981 [0.969, 0.991] & 1.000 & 0.001 & 0.988 & 0.000 \\
$k=2$ Dir only ($d_8, n_2$) & 0.709 & 0.998 & 0.854 [0.815, 0.890] & 0.998 & 0.043 & 0.871 & 0.288 \\
$k=2$ Norm only ($d_2, n_8$) & 0.605 & 0.691 & 0.648 [0.606, 0.691] & 0.821 & 0.597 & 0.801 & 0.346 \\
$k=2$ Renorm ($d_2, n_2$) & 0.008 & 0.004 & 0.006 [0.002, 0.010] & 0.000 & 0.000 & 0.016 & 0.936 \\
$k=2$ Keep-Orig & 0.686 & 0.844 & 0.765 [0.725, 0.804] & 0.926 & 0.222 & 0.894 & 0.382 \\
$k=2$ Auto & 0.688 & 0.848 & 0.768 [0.729, 0.806] & 0.923 & 0.240 & 0.894 & 0.340 \\
\midrule
$k=4$ Dir only ($d_8, n_4$) & 0.906 & 1.000 & 0.953 [0.933, 0.971] & 1.000 & 0.005 & 0.961 & 0.066 \\
$k=4$ Norm only ($d_4, n_8$) & 0.993 & 1.000 & 0.996 [0.994, 0.998] & 1.000 & 0.000 & 1.000 & 0.074 \\
$k=4$ Renorm ($d_4, n_4$) & 0.889 & 0.999 & 0.944 [0.918, 0.967] & 0.999 & 0.003 & 0.949 & 0.132 \\
$k=4$ Keep-Orig & 0.994 & 1.000 & 0.997 [0.995, 0.998] & 1.000 & 0.001 & 1.000 & 0.086 \\
Full $k=8$ ($\beta=1.35$) & 0.858 & 1.000 & 0.929 [0.903, 0.953] & 1.000 & 0.010 & 0.941 & 0.064 \\
\bottomrule
\end{tabular}
\caption{Large-scale local stopping probe across 256 closed full-model prefixes (128 GPQA + 128 MATH-500). Mean $P(\texttt{</think>})$ with 20,000-resample question bootstrap 95\% CIs, median, interquartile range (IQR), Top-1 delimiter rank fraction, and mean next-token KL over the last 256 predictive positions.}
\label{tab:r6_stopping_full}
\end{table*}

% Numerical rows from the archived runs; captions revised for the preprint.
\begin{table*}[tbp]
\centering\footnotesize
\setlength{\tabcolsep}{3.0pt}
\begin{tabular}{@{}lrrrrrr@{}}
\toprule
 & \multicolumn{3}{c}{Restore one band of $k{=}2$ Renorm} & \multicolumn{3}{c}{Prune one band of Full $k{=}8$} \\
\cmidrule(lr){2-4}\cmidrule(l){5-7}
Band & Norm only & Dir only & Full & Norm only & Dir only & Both ($d_2,n_2$) \\
\midrule
L0--11 & 0.006\,[0.00,0.01] & 0.048\,[0.03,0.07] & 0.053\,[0.03,0.08] & 0.999\,[1.00,1.00] & 0.992\,[0.98,1.00] & 0.993\,[0.98,1.00] \\
L12--23 & 0.005\,[0.00,0.01] & 0.087\,[0.05,0.12] & 0.013\,[0.01,0.02] & 0.999\,[1.00,1.00] & 0.990\,[0.98,1.00] & 0.995\,[0.99,1.00] \\
L24--35 & 0.046\,[0.02,0.07] & 0.125\,[0.09,0.16] & 0.071\,[0.05,0.10] & 0.999\,[1.00,1.00] & 0.994\,[0.99,1.00] & 0.961\,[0.93,0.99] \\
L36--47 & 0.092\,[0.06,0.13] & 0.320\,[0.25,0.39] & 0.657\,[0.59,0.72] & 0.703\,[0.64,0.77] & 0.944\,[0.92,0.96] & 0.233\,[0.19,0.28] \\
\bottomrule
\end{tabular}
\caption{Mean next-token $P(\closemark)$ [95\% bootstrap CI] on 128 Full closing prefixes (64 GPQA and 64 MATH). Only the indicated band changes. Left: starting from top-2 Renorm, restore Full norm, direction or both. Right: starting from Full, substitute top-2 norm, direction or both. These are probabilities at fixed token prefixes, not completion rates under free generation.}
\label{tab:r6_layer_band}
\end{table*}

% Numerical rows from the archived runs; captions revised for the preprint.
\begin{table*}[tbp]
\centering\small
\setlength{\tabcolsep}{4pt}
\begin{tabular}{@{}lrrrr@{}}
\toprule
Evaluated policy & At $t = c_8$ (where Full closed) & Top-1 & At $t = c_4$ (where $k=4$ closes) & Top-1 \\
\midrule
Full ($k=8$) & 0.0000 (med 0.0000) & 0.000 & 0.860 [0.788, 0.923] & 0.887 \\
$k=4$ Renorm & 0.0000 (med 0.0000) & 0.000 & 0.910 [0.852, 0.957] & 0.952 \\
$k=4$ Keep-Orig & 0.0000 (med 0.0000) & 0.000 & 0.967 [0.931, 0.990] & 0.984 \\
\bottomrule
\end{tabular}
\caption{Delimiter prediction on 62 GPQA pairs selected for delayed closure under four-expert Renorm. Mean closing positions are 3,465 for Full and 5,183 for Renorm. Each row scores the \emph{same Renorm trajectory} at both positions. Values at $c_8$ round to zero. Conditioning on a delay makes this a comparison of contexts, not an estimate of excess delay due to pruning.}
\label{tab:r6_k4_drift}
\end{table*}

\section{Qwen3: free generation from pruned prefixes}
\label{app:qwen_recovery}

\paragraph{Which prefixes enter?}
We use one archived GPQA-Diamond trajectory per question under naive top-two routing (198 questions; source seed 1, temperature 1, top-$p=1$). The prompt does not count toward the output budget. A trajectory is eligible if it continues beyond generated token 4,096 and has not emitted \closemark{} in those first 4,096 tokens. All 166 eligible questions enter the primary comparison. In the original draw, one of the 166 later closed, 100 reached their cap without closing and 65 stopped early without closing. These outcomes were unknown at the cutoff; they appear only as descriptive strata in Table~\ref{tab:r5_qwen_strata}. An earlier switch experiment on the same sources informed the design, but none of its continuations enters the paired comparison.

\paragraph{What is held fixed?}
We re-encode the identical prompt and prefix token IDs under each assigned policy. This fixes the text, not the cached keys and values of the original router. Each arm gets three fresh suffix draws per prefix (replicate labels 11, 29 and 47); for question index $q$ and replicate label $r$, all five arms use seed $1000q+r$. Each draw can generate 12,288 additional tokens with natural EOS, at temperature 1 and top-$p=1$. We use vLLM on one B200 per worker with up to 64 concurrent continuations.

\paragraph{Interventions and endpoints.}
Let $y_k$ and $y_0$ denote the renormalized pruned and full routed outputs evaluated at a layer's current hidden state. Norm only returns $y_k\|y_0\|/\|y_k\|$; direction only returns $y_0\|y_k\|/\|y_0\|$. Both require the dropped experts: these are measurements of actual output vectors, not gate estimates. The other arms use naive top-two routing, full routing, or the deployable Auto rule. Downstream hidden states and tokens can change. We compare quality here, not the diagnostic arms' speed.

We checked the actual vectors produced during CUDA graph replay on three decoded inputs per arm in all 48 layers (720 comparisons, separate from the outcome draws). All matched the reference formed by rerouting the same inputs with the native BF16 expert kernel; the maximum relative $\ell_2$ error against an independent PyTorch matrix-multiplication reference was 0.00649. A separate check that required syntactically valid TeX boxes on all 1,562 closed continuations changed no correctness decisions.

The primary endpoint is valid closure followed by normal termination strictly below the shared cap. We also count any closure, closure within the next 256, 1,024 or 4,096 tokens, strict post-closure boxed correctness, and mean new tokens over all continuations. A correct final box can precede a cap finish and count for the boxed endpoint but not normal completion. We average repetitions within question and bootstrap the 166 questions jointly across arms (20,000 draws). The two primary contrasts compare each single-factor restoration with fresh same-policy resampling. We use exact two-sided question-level sign flips and Holm correction within this pair. Conditional contrasts and the additive interaction are secondary.

\paragraph{Where are the additional correct answers?}
We pair Full and direction restoration by question, prefix and suffix seed. Of 498 pairs, both finish normally in 308 (234 vs.\ 136 correct boxes), only Full in 84 (61 vs.\ 1), only direction restoration in 90 (0 vs.\ 27), and neither in 16 (0 vs.\ 0). These groups partition the net difference in correct counts as $98+60-27+0=131$. They are defined by outcomes after the intervention, so the within-group differences are descriptive. The paired intervals in Table~\ref{tab:r5_qwen_contrasts} use all eligible questions.

\paragraph{Is the next token already a closing marker?}
Separately, we read the probability of \closemark{} immediately after token 4,096 (one probability per arm per question). In units of $10^{-6}$, the means were 0.14 for the pruned router, 15.70 for norm only, 10.18 for direction only, 3.96 for full routing and 4.09 for Auto. All five medians were below $2\times10^{-9}$. Unlike Table~\ref{tab:stop_cross}, this cutoff was not selected to precede a delimiter. The distinction persists over short windows: only 19 of 498 full-router continuations closed within the next 256 tokens, whereas 403 closed by the end of the remaining 12,288-token budget. Neither count by itself establishes that the answer was correct.

\paragraph{Multi-cutoff sensitivity ($L\in\{2{,}048, 4{,}096, 8{,}192\}$).}
To test whether single-factor rescue depends on the $L=4{,}096$ branch point, we repeat the exact five-arm re-encoding protocol on the same frozen top-two GPQA source cohort at $L=2{,}048$ (182 still-open questions, remaining budget 14,336 tokens) and $L=8{,}192$ (136 still-open questions, remaining budget 8,192 tokens), using two matched suffix replicates per question (labels 11 and 29; 364 and 272 draws/arm, respectively). Table~\ref{tab:r6_multicutoff} summarizes all three cutoffs side by side. Fresh top-two resampling yields 0.0\% normal completion at every cutoff. Both norm-only and direction-only restorations yield large, statistically significant rescues at all three cutoffs (Holm-adjusted $p<0.001$), with smaller gains at the latest cutoff. The remaining token budget, eligible questions and number of suffix draws are not held constant across cutoffs.

% Generated from verified follow-up cells by analysis/render_orthoscale_r5.py.
\begin{table*}[tbp]
\centering\small
\setlength{\tabcolsep}{3.5pt}
\begin{tabular}{@{}lrrrrrrrrr@{}}
\toprule
Continuation & C\&F & Closed & Box & $\le256$ & $\le1$k & $\le4$k & Cap & Early & Tokens \\
\midrule
\multicolumn{10}{@{}l}{Qwen3 $8\to2$: 166 questions; 498 continuations per arm} \\
Neither (Renorm) & 0 & 0 & 0 & 0 & 0 & 0 & 297 & 201 & 9,618 \\
Norm only & 281 & 312 & 114 & 4 & 26 & 113 & 166 & 51 & 8,300 \\
Direction only & 398 & 420 & 164 & 61 & 111 & 205 & 50 & 50 & 6,233 \\
Both (full) & 392 & 403 & 295 & 19 & 51 & 209 & 96 & 10 & 6,383 \\
Auto & 409 & 427 & 194 & 13 & 39 & 187 & 79 & 10 & 6,750 \\
\bottomrule
\end{tabular}
\caption{Counts over all eligible question--replicate pairs. Closed need not imply closed and normally finished (C\&F). Box credits only a correct box following closure. The three windows count closure by 256, 1,024 and 4,096 additional tokens, inclusive. Cap counts a length finish; Early counts below-cap stops without closure. Tokens is mean additional generated tokens, including unfinished continuations. The first \texttt{</think>} after the cutoff defines closure.}
\label{tab:r5_qwen_counts}
\end{table*}

% Generated from verified follow-up cells by analysis/render_orthoscale_r5.py.
\begin{table*}[tbp]
\centering\small
\setlength{\tabcolsep}{3.5pt}
\begin{tabular}{@{}lrrr@{}}
\toprule
Contrast & $\Delta$ C\&F [95\% CI] & $\Delta$ box [95\% CI] & $p_{\rm H}$ \\
\midrule
\multicolumn{4}{@{}l}{Qwen3 $8\to2$: 166 questions; 498 continuations per arm} \\
Norm only $-$ neither & $+56.4\;[+50.8, +61.8]$ & $+22.9\;[+18.3, +27.7]$ & $<0.001$ \\
Direction only $-$ neither & $+79.9\;[+75.7, +83.9]$ & $+32.9\;[+27.1, +39.0]$ & $<0.001$ \\
Both $-$ neither & $+78.7\;[+73.1, +84.1]$ & $+59.2\;[+52.4, +65.9]$ & --- \\
Auto $-$ neither & $+82.1\;[+77.7, +86.1]$ & $+39.0\;[+33.3, +44.8]$ & --- \\
Both $-$ norm only & $+22.3\;[+15.1, +29.5]$ & $+36.3\;[+29.7, +43.0]$ & --- \\
Both $-$ direction only & $-1.2\;[-8.6, +6.0]$ & $+26.3\;[+19.1, +33.5]$ & --- \\
Direction--norm interaction & $-57.6\;[-66.7, -48.6]$ & $+3.4\;[-5.0, +11.8]$ & --- \\
\bottomrule
\end{tabular}
\caption{Paired risk differences (percentage points), intervention minus comparator. Percentile intervals jointly resample questions 20,000 times, keeping all suffix draws. The two primary C\&F contrasts per cohort use exact two-sided question-level sign flips and Holm adjustment; other contrasts and the additive interaction (both $-$ direction only $-$ norm only $+$ neither) are descriptive.}
\label{tab:r5_qwen_contrasts}
\end{table*}

% Generated from verified follow-up cells by analysis/render_orthoscale_r5.py.
\begin{table*}[tbp]
\centering\small
\setlength{\tabcolsep}{3.5pt}
\begin{tabular}{@{}lrrrrrr@{}}
\toprule
Original finish & Draws & Neither & Norm only & Direction only & Both & Auto \\
\midrule
Unclosed, capped & 300 & 0 & 159 & 237 & 231 & 237 \\
Unclosed, early stop & 195 & 0 & 121 & 160 & 158 & 169 \\
Eventually closed & 3 & 0 & 1 & 1 & 3 & 3 \\
\bottomrule
\end{tabular}
\caption{C\&F continuation counts by what happened \emph{after} the cutoff in the original Qwen3 draw. These retrospective strata describe the 166 eligible questions, not randomized groups; the primary comparison includes all of them.}
\label{tab:r5_qwen_strata}
\end{table*}

% Generated by analysis/render_orthoscale_r6.py from analysis/ortho_r6_master_stats.json.
\begin{table*}[tbp]
\centering\small
\setlength{\tabcolsep}{3.5pt}
\begin{tabular}{@{}llrrrrrr@{}}
\toprule
Cutoff ($N_q$ / draws) & Continued with & C\&F (\%) & 95\% CI & Box (\%) & Cap & Early & New tok \\
\midrule
$L=2{,}048$ (182/364) & Neither (Renorm) & 0.0 & [0.0, 0.0] & 0.0 & 208 & 156 & 10,960 \\
 & Norm only & 67.6 & [62.1, 73.1] & 30.2 & 88 & 30 & 9,386 \\
 & Direction only & 81.6 & [76.9, 86.0] & 35.7 & 39 & 28 & 7,864 \\
 & Both (full) & 83.5 & [78.3, 88.2] & 63.2 & 60 & 0 & 7,396 \\
 & Auto & 88.2 & [84.3, 91.8] & 45.0 & 37 & 6 & 7,412 \\
\midrule
$L=4{,}096$ (166/498) & Neither (Renorm) & 0.0 & [0.0, 0.0] & 0.0 & 297 & 201 & 9,618 \\
 & Norm only & 56.4 & [50.8, 61.8] & 22.9 & 166 & 51 & 8,300 \\
 & Direction only & 79.9 & [75.7, 83.9] & 32.9 & 50 & 50 & 6,233 \\
 & Both (full) & 78.7 & [73.1, 84.1] & 59.2 & 96 & 10 & 6,383 \\
 & Auto & 82.1 & [77.7, 86.1] & 39.0 & 79 & 10 & 6,750 \\
\midrule
$L=8{,}192$ (136/272) & Neither (Renorm) & 0.0 & [0.0, 0.0] & 0.0 & 214 & 58 & 7,214 \\
 & Norm only & 29.4 & [23.9, 35.3] & 12.1 & 164 & 28 & 6,819 \\
 & Direction only & 44.9 & [38.2, 51.5] & 19.9 & 77 & 73 & 4,792 \\
 & Both (full) & 69.5 & [62.5, 76.5] & 55.9 & 81 & 2 & 4,803 \\
 & Auto & 55.9 & [48.9, 62.9] & 28.3 & 112 & 8 & 5,869 \\
\bottomrule
\end{tabular}
\caption{Multi-cutoff Qwen3 GPQA prefix recovery ($L\in\{2{,}048, 4{,}096, 8{,}192\}$ from the same frozen top-two source cohort; remaining budgets 14,336, 12,288 and 8,192 tokens). Across all three cutoffs, restoring either norm or direction rescues normal completion from near-zero under fresh top-two resampling (Holm $p<0.001$), while strict boxed accuracy trails full routing even when completion matches or exceeds it.}
\label{tab:r6_multicutoff}
\end{table*}

\section{Task outcomes and inference}
\label{app:outcomes}

\paragraph{Closing versus finishing.}
The model-specific delimiter ends the reasoning segment. An end-of-sequence token (EOS) can end generation without that delimiter; conversely, a request can emit the delimiter and then hit the cap. We count a request as closed and finished (C\&F) if it emits the delimiter and its recorded finish reason is not \texttt{length}.
Table~\ref{tab:term_4way} gives both the per-arm counts and the four paired groups: both arms C\&F, only the intervention, only the comparator, or neither.

Strict boxed accuracy credits a correct box after the delimiter, even if the request later hits the cap. On multiple-choice questions the final-option grader also accepts an explicit final option if no final box is present. The permissive box grader may instead fall back to a box in the reasoning trace: the two graders accept different answer strings.
C\&F accuracy counts correct C\&F requests over \emph{all} requests. On AIME~2025, avg@8 counts correct C\&F draws out of 240 (30 questions, eight draws each); pass@8 counts questions with at least one such draw. We use the boxed grade for these draws where recorded and the archived answer grade otherwise.

\paragraph{Which requests enter the length comparison?}
Mean generated length includes every request. The paired thinking-length ratio uses only requests that are C\&F in both arms, matched by question and seed or draw. It divides the intervention's \emph{sum} of thinking tokens by the comparator's sum on those same pairs.
On GPQA only 38/594 question--seed pairs are jointly C\&F under renormalized $k=2$ and full $k=8$ (Table~\ref{tab:qwen_gpqa_detail}). Renormalization uses 0.72 times as many thinking tokens on these 38 pairs, yet raises mean generated length from 7,867 to 10,438 tokens across all 594 requests per arm.

\paragraph{Full routing versus same-budget renormalization.}
The paired score differences in Table~\ref{tab:cis} are intervention minus comparator, in percentage points. The full-routing contrast measures the net change in accuracy under the reduced router. The same-$k$ Renorm contrast measures the change due to the gain rule at that budget. Table~\ref{tab:cis_controls} compares the corrections directly.
On MATH-500, the reference for pairing and speed is full $k=8$ with the gain-control kernel at $\beta=1$ (1,241.93 seconds). The native full-router run (1,264.48 seconds) is a separate comparator (Table~\ref{tab:qwen_math_detail}). On sampled GPQA, accuracy pools correct counts over three seeds; speedup divides mean full-router elapsed time by mean intervention elapsed time.

\paragraph{Intervals and paired tests.}
With one draw per question, we report Wilson intervals for each arm and use the exact two-sided McNemar test for paired binary scores. For $b$ wins and $c$ losses among $n$ pairs, the paired adjusted-Wald interval is centered at $(b-c)/n$; only its standard error uses the adjusted counts $(b+0.5,c+0.5,n+2)$.
For repeated draws, we resample questions with replacement, jointly across arms, for marginal and paired 95\% percentile intervals. Each of the 20,000 bootstrap samples keeps all three GPQA seeds or all eight AIME draws together for each selected question. An interval containing zero does not by itself establish equivalence within a prespecified margin.

For the repeated-draw tests, let $d_q$ be the difference between the two arms' mean scores on question $q$. We flip the signs of the nonzero $d_q$ independently and compare the absolute sum with the observed $|\sum_q d_q|$. With $m\le20$ nonzero differences we enumerate all $2^m$ assignments; the two-sided $p$-value is the fraction at least as extreme as observed. Otherwise we draw $B=100{,}000$ sign assignments by Monte Carlo and report $(h+1)/(B+1)$, where $h$ counts draws at least as extreme.
The $p_{\rm H}$ column of Table~\ref{tab:cis} uses one Holm family per benchmark and $k$: Keep-Orig, L2 Restore and Auto, each versus Renorm at that same $k$.

\paragraph{Output budgets and discordant pairs.}
We repeat selected MATH-500 and AIME arms at 32,768 tokens with \texttt{max\_model\_len=36,864} (Table~\ref{tab:r6_cap32k}). Each within-budget AIME comparison keeps the eight draws for a problem together. We report no joint interaction interval across caps. On MATH at 16k, each of the three four-expert corrections yields 428/500 correct boxes, with nine wins and seven losses against Full (426/500; McNemar $p=0.804$). Three-expert Keep-Orig has the same total but 15 wins and 13 losses ($p=0.851$). Equal totals do not imply identical predictions. Table~\ref{tab:r6_claim_audit} summarizes the scope of the comparisons.

\begin{table*}[tbp]
\centering\small
\renewcommand{\arraystretch}{1.22}
\begin{tabularx}{\textwidth}{@{}>{\raggedright\arraybackslash}p{3.2cm}*{2}{>{\raggedright\arraybackslash}X}@{}}
\toprule
Comparison & Observation & Scope of inference \\
\midrule
Full branch scaling & At similar mean lengths on greedy GPQA, $\beta=1.88$ and top-2 Renorm yield 72.2\% and 5.6\% C\&F. & A constant scalar does not reproduce the distribution of token- and layer-specific gains. \\
Layer swaps & Restoring layers 36--47 raises delimiter probability to 0.657; restoring any earlier band gives at most 0.071. & Next-token prediction on 128 Full closing prefixes, not free-generation completion. \\
Four-expert timing & By token 8,192, 41.0\% of Renorm draws and 56.4\% of Full draws have closed. & Includes all 3,168 draws. The separate comparison at $c_8$ and $c_4$ selects 62 delayed pairs. \\
Unfinished prefixes & At 4,096 tokens, Full exceeds direction restoration by 26.3~pp in accuracy but not in observed completion. & Same prefix text, recomputed caches. Cohorts and remaining budgets vary across cutoffs. \\
Output budget & At 32k only 15/500 top-2 Renorm MATH answers are strictly correct. Keep-Orig and Full change rank on AIME. & Doubling the cap does not resolve MATH failure. AIME intervals do not establish a winner or a budget interaction. \\
Same-budget gain correction & All three rules outperform Renorm in the seven 16k reasoning comparisons at $k=2,3,4$. & Holm correction within task and budget. Six-expert GPQA and other architectures do not show uniform gains. \\
Token adaptation & Auto minus fixed exponent is $-1.5$ and $-2.2$~pp on sampled GPQA at $k=4,2$. & Neither contrast resolves a difference. The comparison varies the exponent, not all token dependence. \\
Accuracy vs.\ Full & GPQA Keep-Orig at $k=4$: $-0.8$~pp $[-4.2,+2.4]$. & Neither $k=4$ nor the exploratory $k=6$ grid establishes simultaneous noninferiority within one point. \\
Length and cache & Shorter schedules account for 55--66\% of replayed log speedup. Top-2 Auto uses 59\% fewer pool-seconds. & Separate MATH-500 timing and MATH-100 occupancy measurements. Only time was decomposed by schedule. \\
\bottomrule
\end{tabularx}
\caption{What each Qwen3 comparison measures. Closure, normal completion and correct delivery are distinct endpoints.}
\label{tab:r6_claim_audit}
\end{table*}

% Generated by analysis/make_orthoscale_outcomes.py from ortho_r4_master_stats.json.
\begin{table*}[t]
\centering
\small
\renewcommand{\arraystretch}{1}
\begin{tabular}{@{}llrrrrrrr@{}}
\toprule
$k$ & Routing & Box & Gen. & Both & Think & Cap & Time (s) & Speed \\
\midrule
8 & Full & 426 (85.2) & 5,197 & 480 & 1.00 & 20 (4.0) & 1,241.9 & 1.00 \\
8 & Full (native) & 423 (84.6) & 5,212 & 474 & 1.00 & 23 (4.6) & 1,264.5 & 0.98 \\
8 & Full ($\beta=0.89$) & 428 (85.6) & 4,846 & 475 & 0.92 & 18 (3.6) & 1,166.6 & 1.06 \\
8 & Full ($\beta=0.83$) & 428 (85.6) & 4,735 & 474 & 0.88 & 21 (4.2) & 1,142.2 & 1.09 \\
8 & Full ($\beta=0.74$) & 426 (85.2) & 4,196 & 472 & 0.74 & 19 (3.8) & 1,019.8 & 1.22 \\
\midrule
4 & Renorm & 415 (83.0) & 5,998 & 462 & 1.19 & 33 (6.6) & 1,299.5 & 0.96 \\
4 & Keep-Orig & 428 (85.6) & 4,656 & 474 & 0.87 & 16 (3.2) & 989.4 & 1.26 \\
4 & L2 Restore & 428 (85.6) & 5,073 & 472 & 0.96 & 21 (4.2) & 1,070.3 & 1.16 \\
4 & Auto & 428 (85.6) & 4,876 & 474 & 0.91 & 20 (4.0) & 1,026.3 & 1.21 \\
4 & LDA (target $k$) & 429 (85.8) & 4,553 & 474 & 0.83 & 19 (3.8) & 978.0 & 1.27 \\
4 & RScale (target $k$) & 427 (85.4) & 4,714 & 473 & 0.88 & 17 (3.4) & 1,026.0 & 1.21 \\
\midrule
3 & Renorm & 395 (79.0) & 5,413 & 442 & 1.02 & 33 (6.6) & 1,131.0 & 1.10 \\
3 & Keep-Orig & 428 (85.6) & 3,776 & 473 & 0.66 & 14 (2.8) & 755.4 & 1.64 \\
3 & L2 Restore & 428 (85.6) & 4,134 & 474 & 0.74 & 15 (3.0) & 837.3 & 1.48 \\
3 & Auto & 423 (84.6) & 4,091 & 468 & 0.70 & 21 (4.2) & 847.2 & 1.47 \\
\midrule
2 & Renorm & 13 (2.6) & 12,538 & 24 & 1.83 & 256 (51.2) & 2,741.0 & 0.45 \\
2 & Keep-Orig & 406 (81.2) & 3,920 & 468 & 0.69 & 22 (4.4) & 760.6 & 1.63 \\
2 & L2 Restore & 404 (80.8) & 4,046 & 453 & 0.70 & 24 (4.8) & 796.9 & 1.56 \\
2 & Auto & 412 (82.4) & 3,904 & 467 & 0.69 & 19 (3.8) & 751.0 & 1.65 \\
2 & LDA (target $k$) & 410 (82.0) & 3,793 & 469 & 0.66 & 19 (3.8) & 727.4 & 1.71 \\
2 & RScale (target $k$) & 405 (81.0) & 3,739 & 466 & 0.63 & 24 (4.8) & 768.3 & 1.62 \\
2 & LDA ($4{\to}2$) & 352 (70.4) & 5,095 & 410 & 0.89 & 43 (8.6) & 1,033.8 & 1.20 \\
2 & RScale ($4{\to}2$) & 360 (72.0) & 4,942 & 413 & 0.86 & 39 (7.8) & 1,020.6 & 1.22 \\
\bottomrule
\end{tabular}
\caption{Qwen3 MATH-500 ($N=500$, greedy). Box reports strict correct, $n$ (\%). Gen.\ is mean generated tokens over all requests. Both is the number for which the arm and full routing both closed and finished below the cap; Think is the ratio of summed thinking tokens on that subset (arm/full). Cap reports hits, $n$ (\%). Speed and pairing use the same-kernel, unit-gain full run; native full is a separate comparator. Transferred maps were fitted at $k=4$ and applied at $k=2$.}
\label{tab:qwen_math_detail}
\end{table*}

\begin{table*}[t]
\centering
\small
\renewcommand{\arraystretch}{1}
\begin{tabular}{@{}llrrrrrrr@{}}
\toprule
$k$ & Routing & Box (by seed) & SD & Gen.$\pm$SD & Both & Think & Cap & Time (s) \\
\midrule
8 & Full & 405 (134, 139, 132) & 1.8 & $7,867\pm102$ & 556 & 1.00 & 38 (6.4) & 807.2 \\
\midrule
4 & Renorm & 365 (116, 125, 124) & 2.5 & $9,175\pm49$ & 500 & 1.20 & 59 (9.9) & 834.5 \\
4 & Keep-Orig & 400 (135, 131, 134) & 1.1 & $7,030\pm53$ & 549 & 0.88 & 18 (3.0) & 623.5 \\
4 & L2 Restore & 399 (133, 137, 129) & 2.0 & $7,399\pm76$ & 539 & 0.93 & 33 (5.6) & 673.1 \\
4 & Auto & 393 (129, 129, 135) & 1.7 & $7,196\pm86$ & 534 & 0.90 & 32 (5.4) & 648.4 \\
\midrule
2 & Renorm & 14 (5, 6, 3) & 0.8 & $10,438\pm234$ & 38 & 0.72 & 209 (35.2) & 923.8 \\
2 & Keep-Orig & 294 (101, 95, 98) & 1.5 & $7,374\pm100$ & 528 & 0.96 & 35 (5.9) & 592.7 \\
2 & L2 Restore & 326 (107, 103, 116) & 3.4 & $7,352\pm33$ & 534 & 0.95 & 26 (4.4) & 597.9 \\
2 & Auto & 309 (105, 99, 105) & 1.7 & $7,322\pm258$ & 534 & 0.93 & 26 (4.4) & 592.3 \\
\bottomrule
\end{tabular}
\caption{Qwen3 GPQA-Diamond: the same 198 questions at each of 3 seeds ($N=594$). Box lists the total strict boxed correct and its per-seed counts; SD is accuracy SD across seeds (pp), not a confidence interval. Gen.\ is the all-request token mean with seed SD; time is the mean seed makespan. Both, Think and Cap use the definitions in Table~\ref{tab:qwen_math_detail}.}
\label{tab:qwen_gpqa_detail}
\end{table*}

\begin{table*}[t]
\centering
\small
\renewcommand{\arraystretch}{1}
\begin{tabular}{@{}llrrrrrrr@{}}
\toprule
$k$ & Routing & Correct & pass@8 & Gen. & Both & Think & Cap & Time (s) \\
\midrule
8 & Full & 120/240 & 20/30 & 13,526 & 124 & 1.00 & 116 (48.3) & 1,733.9 \\
\midrule
4 & Renorm & 86/240 & 15/30 & 14,544 & 84 & 1.22 & 152 (63.3) & 1,686.9 \\
4 & Keep-Orig & 129/240 & 22/30 & 13,102 & 111 & 0.93 & 108 (45.0) & 1,473.0 \\
4 & L2 Restore & 121/240 & 20/30 & 13,395 & 108 & 0.99 & 112 (46.7) & 1,526.0 \\
4 & Auto & 114/240 & 20/30 & 13,179 & 104 & 0.94 & 120 (50.0) & 1,504.7 \\
\midrule
2 & Renorm & 0/240 & 0/30 & 13,915 & 6 & 0.79 & 125 (52.1) & 1,511.9 \\
2 & Keep-Orig & 71/240 & 13/30 & 12,092 & 96 & 0.78 & 104 (43.3) & 1,256.0 \\
2 & L2 Restore & 91/240 & 16/30 & 12,488 & 100 & 0.81 & 113 (47.1) & 1,321.1 \\
2 & Auto & 75/240 & 14/30 & 12,644 & 95 & 0.82 & 110 (45.8) & 1,330.5 \\
\bottomrule
\end{tabular}
\caption{Qwen3 AIME 2025: 30 questions, 8 draws each. Correct gives C\&F-correct draws (boxed grader where recorded, otherwise the archived answer grader); pass@8 counts questions with at least one such draw. Gen.\ includes all draws; Both, Think and Cap follow Table~\ref{tab:qwen_math_detail}. Draws of the same question are not independent observations.}
\label{tab:qwen_aime_detail}
\end{table*}

\begin{table*}[t]
\centering
\small
\renewcommand{\arraystretch}{1}
\begin{tabular}{@{}llrrrr@{}}
\toprule
$k$ & Routing & Arm 95\% CI & vs.\ Full ($k=8$) & vs.\ Renorm (same $k$) & $p_{\rm H}$ \\
\midrule
\multicolumn{6}{l}{\emph{MATH-500: strict boxed accuracy}} \\
4 & Keep-Orig & $[82.25, 88.41]$ & $+0.4\;[-1.21, +2.01]$ & $+2.6\;[+0.70, +4.50]$ & $0.03187$ \\
4 & L2 Restore & $[82.25, 88.41]$ & $+0.4\;[-1.21, +2.01]$ & $+2.6\;[+0.70, +4.50]$ & $0.03187$ \\
4 & Auto & $[82.25, 88.41]$ & $+0.4\;[-1.21, +2.01]$ & $+2.6\;[+0.70, +4.50]$ & $0.03187$ \\
3 & Keep-Orig & $[82.25, 88.41]$ & $+0.4\;[-1.70, +2.50]$ & $+6.6\;[+3.96, +9.24]$ & $2.14\times10^{-6}$ \\
3 & L2 Restore & $[82.25, 88.41]$ & $+0.4\;[-1.39, +2.19]$ & $+6.6\;[+4.07, +9.13]$ & $7.50\times10^{-7}$ \\
3 & Auto & $[81.17, 87.50]$ & $-0.6\;[-2.67, +1.47]$ & $+5.6\;[+3.15, +8.05]$ & $8.36\times10^{-6}$ \\
2 & Keep-Orig & $[77.54, 84.38]$ & $-4.0\;[-6.48, -1.52]$ & $+78.6\;[+74.97, +82.23]$ & $2.97\times10^{-118}$ \\
2 & L2 Restore & $[77.12, 84.01]$ & $-4.4\;[-7.16, -1.64]$ & $+78.2\;[+74.55, +81.85]$ & $3.97\times10^{-118}$ \\
2 & Auto & $[78.82, 85.49]$ & $-2.8\;[-5.16, -0.44]$ & $+79.8\;[+76.20, +83.40]$ & $3.11\times10^{-118}$ \\
\midrule
\multicolumn{6}{l}{\emph{GPQA-Diamond: strict boxed accuracy}} \\
4 & Keep-Orig & $[61.45, 73.23]$ & $-0.8\;[-4.21, +2.36]$ & $+5.9\;[+1.85, +9.93]$ & $0.01296$ \\
4 & L2 Restore & $[61.28, 73.06]$ & $-1.0\;[-4.04, +2.19]$ & $+5.7\;[+2.36, +9.09]$ & $0.00393$ \\
4 & Auto & $[60.27, 72.05]$ & $-2.0\;[-5.72, +1.68]$ & $+4.7\;[+0.84, +8.59]$ & $0.02266$ \\
2 & Keep-Orig & $[44.11, 55.05]$ & $-18.7\;[-24.07, -13.47]$ & $+47.1\;[+41.41, +52.86]$ & $0.0000300$ \\
2 & L2 Restore & $[49.16, 60.77]$ & $-13.3\;[-17.85, -8.92]$ & $+52.5\;[+46.46, +58.59]$ & $0.0000300$ \\
2 & Auto & $[46.30, 57.58]$ & $-16.2\;[-21.55, -10.94]$ & $+49.7\;[+43.77, +55.56]$ & $0.0000300$ \\
\midrule
\multicolumn{6}{l}{\emph{AIME 2025: C\&F avg@8}} \\
4 & Keep-Orig & $[37.92, 69.17]$ & $+3.8\;[0.00, +7.50]$ & $+17.9\;[+9.58, +27.50]$ & $0.0003662$ \\
4 & L2 Restore & $[35.42, 65.83]$ & $+0.4\;[-5.42, +6.25]$ & $+14.6\;[+5.83, +23.33]$ & $0.00781$ \\
4 & Auto & $[32.08, 62.92]$ & $-2.5\;[-8.75, +3.75]$ & $+11.7\;[+4.17, +20.00]$ & $0.00781$ \\
2 & Keep-Orig & $[15.83, 44.58]$ & $-20.4\;[-31.25, -10.42]$ & $+29.6\;[+15.83, +44.58]$ & $0.0002441$ \\
2 & L2 Restore & $[23.75, 52.50]$ & $-12.1\;[-20.42, -5.00]$ & $+37.9\;[+23.75, +52.50]$ & $0.0000916$ \\
2 & Auto & $[17.08, 46.67]$ & $-18.8\;[-29.58, -9.17]$ & $+31.2\;[+17.08, +46.67]$ & $0.0002441$ \\
\bottomrule
\end{tabular}
\caption{Qwen3 marginal score intervals (\%) and paired differences (arm minus comparator, pp [95\% CI]). MATH uses Wilson marginal and paired adjusted-Wald intervals as defined in Appendix~\ref{app:outcomes}. The GPQA and AIME cluster bootstrap resamples whole questions jointly across arms, keeping the three seeds or eight draws together. The $p_{\rm H}$ column compares each endpoint with Renorm, Holm-adjusting across three endpoints at each task and $k$ (paired McNemar on MATH; question-level sign randomization on GPQA/AIME). For AIME $k=4$ Keep-Orig vs.\ \emph{full}, $p_{\rm H}=0.28125$. Tables~\ref{tab:cis_controls} and~\ref{tab:cis_cross} give head-to-head and cross-checkpoint comparisons.}
\label{tab:cis}
\end{table*}

\begin{table*}[t]
\centering
\small
\renewcommand{\arraystretch}{1}
\begin{tabular}{@{}llrr@{}}
\toprule
Task & $k$ & Auto $-$ Keep-Orig & Auto $-$ L2 Restore \\
\midrule
MATH-500 & 4 & $0.0\;[-1.41, +1.41]$ & $0.0\;[-1.61, +1.61]$ \\
MATH-500 & 3 & $-1.0\;[-2.56, +0.56]$ & $-1.0\;[-2.35, +0.35]$ \\
MATH-500 & 2 & $+1.2\;[-1.17, +3.57]$ & $+1.6\;[-0.90, +4.10]$ \\
\midrule
GPQA-Diamond & 4 & $-1.2\;[-4.04, +1.68]$ & $-1.0\;[-4.04, +2.02]$ \\
GPQA-Diamond & 2 & $+2.5\;[-1.52, +6.57]$ & $-2.9\;[-7.24, +1.52]$ \\
\midrule
AIME 2025 & 4 & $-6.2\;[-11.25, -2.08]$ & $-2.9\;[-7.92, +1.67]$ \\
AIME 2025 & 2 & $+1.7\;[-4.58, +7.92]$ & $-6.7\;[-12.92, -1.25]$ \\
\midrule
MATH-500 calibration & $k$ & Auto $-$ LDA & Auto $-$ RScale \\
\midrule
Target & 4 & $-0.2\;[-1.86, +1.46]$ & $+0.2\;[-1.46, +1.86]$ \\
Target & 2 & $+0.4\;[-1.91, +2.71]$ & $+1.4\;[-1.07, +3.87]$ \\
Transfer & 2 & $+12.0\;[+8.47, +15.53]$ & $+10.4\;[+7.00, +13.80]$ \\
\midrule
Task & $k$ & \multicolumn{2}{c}{L2 Restore $-$ Keep-Orig} \\
\midrule
GPQA-Diamond & 2 & \multicolumn{2}{c}{$+5.4\;[+1.35, +9.43]$} \\
AIME 2025 & 2 & \multicolumn{2}{c}{$+8.3\;[+1.67, +15.83]$} \\
\bottomrule
\end{tabular}
\caption{Qwen3 head-to-head differences, in pp [paired 95\% CI]. Each column names the arm and its comparator at the same inference $k$. Scores and resampling units are those of Table~\ref{tab:cis}. Target calibration uses the evaluated $k$; transfer uses a $k=4$ fit at $k=2$.}
\label{tab:cis_controls}
\end{table*}

\begin{table*}[t]
\centering
\small
\renewcommand{\arraystretch}{1}
\begin{tabular}{@{}lllrr@{}}
\toprule
Arm $A$ ($k$) & $A$ 95\% CI (\%) & Comparator $B$ ($k$) & $A-B$ (pp) & Paired 95\% CI (pp) \\
\midrule
\multicolumn{5}{l}{\emph{Gemma-4 GPQA-Diamond: strict post-delimiter final answer}} \\
Post-$\rho$ (4) & $[50.51, 62.79]$ & Renorm (4) & $-7.6$ & $[-12.12, -3.03]$ \\
 &  & Full (8) & $-12.8$ & $[-17.68, -7.91]$ \\
 &  & Post-$r$ (4) & $+29.1$ & $[+23.23, +35.02]$ \\
\midrule
\multicolumn{5}{l}{\emph{Gemma-4 GPQA-Diamond: strict post-delimiter box}} \\
Post-$\rho$ (4) & $[43.10, 54.55]$ & Renorm (4) & $-4.0$ & $[-8.75, +0.84]$ \\
 &  & Full (8) & $-18.9$ & $[-23.91, -13.80]$ \\
 &  & Post-$r$ (4) & $+37.7$ & $[+32.15, +43.27]$ \\
\midrule
\multicolumn{5}{l}{\emph{GPT-OSS-20B MATH-200: C\&F accuracy}} \\
Auto (1) & $[45.60, 59.31]$ & Renorm (1) & $+51.5$ & $[+44.54, +58.46]$ \\
\midrule
\multicolumn{5}{l}{\emph{GPT-OSS-20B MATH-200: C\&F accuracy}} \\
Auto (2) & $[75.54, 86.27]$ & Renorm (2) & $+3.0$ & $[-2.89, +8.89]$ \\
 &  & Full (4) & $-1.5$ & $[-6.63, +3.63]$ \\
 &  & Keep-Orig (2) & $+4.5$ & $[-0.78, +9.78]$ \\
\midrule
\multicolumn{5}{l}{\emph{GPT-OSS-20B GPQA-Diamond: C\&F accuracy}} \\
Auto (2) & $[46.59, 60.35]$ & Renorm (2) & $+6.6$ & $[-0.97, +14.10]$ \\
 &  & Full (4) & $-2.0$ & $[-9.15, +5.11]$ \\
 &  & Keep-Orig (2) & $+1.0$ & $[-5.85, +7.87]$ \\
\midrule
\multicolumn{5}{l}{\emph{GPT-OSS-20B AIME 2025: C\&F accuracy}} \\
Auto (2) & $[21.87, 54.49]$ & Renorm (2) & $+6.7$ & $[-9.39, +22.73]$ \\
 &  & Full (4) & $-20.0$ & $[-37.19, -2.81]$ \\
 &  & Keep-Orig (2) & $+10.0$ & $[-9.09, +29.09]$ \\
\bottomrule
\end{tabular}
\caption{Cross-checkpoint intervals. Gemma-4 GPQA uses question-cluster bootstrap intervals over three seeds; boxed and final multiple-choice scores are distinct. GPT-OSS uses one draw per question, with archived C\&F correctness over all requests (not boxed or permissive accuracy), Wilson marginal and paired adjusted-Wald intervals.}
\label{tab:cis_cross}
\end{table*}

\begin{table*}[t]
\centering
\small
\renewcommand{\arraystretch}{1}
\begin{tabular}{@{}llrrrr@{}}
\toprule
Arm $A$ ($k$) & Arm $B$ ($k$) & Both C\&F & Only $A$ & Only $B$ & Neither \\
\midrule
\multicolumn{6}{l}{\emph{Qwen3 MATH-500: strict boxed}} \\
Keep-Orig (3) & Full (8) & 473 (418/421) & 13 (10/0) & 7 (0/5) & 7 (0/0) \\
Auto (2) & Full (8) & 467 (404/415) & 13 (8/0) & 13 (0/11) & 7 (0/0) \\
Auto (2) & Renorm (2) & 24 (23/11) & 456 (389/2) & 0 (0/0) & 20 (0/0) \\
\midrule
\multicolumn{6}{l}{\emph{Qwen3 GPQA-Diamond: strict boxed}} \\
Auto (4) & Full (8) & 534 (380/394) & 28 (13/0) & 22 (0/11) & 10 (0/0) \\
Renorm (2) & Full (8) & 38 (13/23) & 2 (1/0) & 518 (0/382) & 36 (0/0) \\
Auto (2) & Renorm (2) & 39 (14/14) & 529 (295/0) & 1 (0/0) & 25 (0/0) \\
\midrule
\multicolumn{6}{l}{\emph{Qwen3 AIME 2025: C\&F correct}} \\
Renorm (2) & Full (8) & 6 (0/6) & 7 (0/0) & 118 (0/114) & 109 (0/0) \\
Auto (2) & Renorm (2) & 6 (4/0) & 124 (71/0) & 7 (0/0) & 103 (0/0) \\
\midrule
\multicolumn{6}{l}{\emph{Gemma-4 GPQA-Diamond: strict post-delimiter final answer}} \\
Post-$\rho$ (4) & Post-$r$ (4) & 350 (243/145) & 119 (94/0) & 65 (0/19) & 60 (0/0) \\
\bottomrule
\end{tabular}
\par\medskip
\begin{tabular}{@{}lrrrrrrrrr@{}}
\toprule
 &  & \multicolumn{4}{c}{Termination counts} & \multicolumn{4}{c}{Correct counts} \\
\cmidrule(lr){3-6}\cmidrule(lr){7-10}
Arm ($k$) & $N$ & C\&F & Closed@cap & Open@cap & Early & Box & Final & C\&F & Perm. \\
\midrule
\multicolumn{10}{l}{\emph{Qwen3 MATH-500}} \\
Keep-Orig (3) & 500 & 486 & 1 & 13 & 0 & 428 & 428 & 428 & 429 \\
Full (8) & 500 & 480 & 2 & 18 & 0 & 426 & 426 & 426 & 427 \\
Auto (2) & 500 & 480 & 2 & 17 & 1 & 412 & 412 & 412 & 414 \\
Renorm (2) & 500 & 24 & 8 & 248 & 220 & 13 & 13 & 11 & 162 \\
\midrule
\multicolumn{10}{l}{\emph{Qwen3 GPQA-Diamond}} \\
Auto (4) & 594 & 562 & 12 & 20 & 0 & 393 & 393 & 393 & 394 \\
Full (8) & 594 & 556 & 8 & 30 & 0 & 405 & 405 & 405 & 406 \\
Renorm (2) & 594 & 40 & 2 & 207 & 345 & 14 & 15 & 14 & 134 \\
Auto (2) & 594 & 568 & 9 & 17 & 0 & 309 & 309 & 309 & 309 \\
\midrule
\multicolumn{10}{l}{\emph{Qwen3 AIME 2025}} \\
Renorm (2) & 240 & 13 & 3 & 122 & 102 & 0 & 0 & 0 & 2 \\
Full (8) & 240 & 124 & 9 & 107 & 0 & --- & --- & 120 & 120 \\
Auto (2) & 240 & 130 & 11 & 99 & 0 & 75 & 75 & 75 & 75 \\
\midrule
\multicolumn{10}{l}{\emph{Gemma-4 GPQA-Diamond}} \\
Post-$\rho$ (4) & 594 & 469 & 16 & 109 & 0 & 291 & 337 & 291 & 291 \\
Post-$r$ (4) & 594 & 415 & 12 & 167 & 0 & 67 & 164 & 67 & 67 \\
\bottomrule
\end{tabular}
\caption{Closure and grading. Top: each paired cell gives the stratum size and correct counts $(A/B)$ under the named score. Bottom: every request either closed below the cap (C\&F), closed at cap, remained open at cap, or ended early while open. Box and Final use post-delimiter graders; C\&F gates the archived answer score on closure below cap, whereas Perm.\ uses that grader without the gate. This grader need not agree with Final. Bottom counts cover all $N$ requests. A dash means no scorer recorded; zero is an observed count.}
\label{tab:term_4way}
\end{table*}

% Numerical rows from the archived runs; captions revised for the preprint.
\begin{table*}[tbp]
\centering\small
\setlength{\tabcolsep}{3.5pt}
\begin{tabular}{@{}lrrrrrrrr@{}}
\toprule
Benchmark / Router & $k$ & Strict / C\&F (\%) & Perm.\ (\%) & C\&F & Cap & Early & Gen. & Speed \\
\midrule
\multicolumn{9}{@{}l}{\textit{MATH-500 ($n=500$, greedy, 32,768-token cap)}} \\
Full & 8 & 87.8 & 87.8 & 498 & 2 & 0 & 5,569 & 1.00 \\
Renorm & 2 & 3.0 & 35.8 & 24 & 206 & 270 & 19,556 & 0.24 \\
Auto & 2 & 83.8 & 84.0 & 496 & 3 & 1 & 4,226 & 1.39 \\
\midrule
\multicolumn{9}{@{}l}{\textit{AIME 2025 ($30\times 8=240$, $T=0.6$, 32,768-token cap; pass@8 in caption)}} \\
Full & 8 & 80.8 & 80.8 & 212 & 28 & 0 & 17,530 & 1.00 \\
Renorm & 4 & 71.2 & 71.2 & 191 & 49 & 0 & 20,688 & 0.88 \\
Keep-Orig & 4 & 74.6 & 75.0 & 205 & 35 & 0 & 17,638 & 1.06 \\
Auto & 4 & 72.1 & 72.1 & 197 & 43 & 0 & 18,203 & 1.01 \\
\bottomrule
\end{tabular}
\caption{Qwen3 at 32,768 tokens. The first score column gives strict boxed accuracy on MATH-500 and correct C\&F draws on AIME. C\&F, Cap and Early are counts. All four AIME policies achieve 26/30 pass@8. Against Full, the paired avg@8 differences for Renorm, Keep-Orig and Auto are $-9.58$ $[-16.67,-3.33]$, $-6.25$ $[-14.58,+2.08]$ and $-8.75$ $[-16.25,-1.25]$~pp, respectively (95\% question bootstrap intervals). For Keep-Orig the two-sided sign-flip $p=0.182$ is unadjusted. See Table~\ref{tab:cis} for the 16k comparisons.}
\label{tab:r6_cap32k}
\end{table*}

\section{Fixed-scale, tokenwise and layer-budget controls}
\label{app:controls}

\paragraph{Replacing a token's gain or its exponent.}
The upper panel of Table~\ref{tab:ablations} varies gain with all eight experts active; the lower panel compares gain rules at fixed reduced $k$. For the mean and shuffle controls we collect tokenwise gains and exponents on separate calibration traces, by layer and budget. Mean-Auto replaces the gain with its layer mean. Shuf-Auto uses a shuffled bank of 1,024 calibration gains per layer. Shuf-$\lambda$ replaces only the exponent, keeping the current token's $r$ and $\rho$. These controls use calibration data; they are neither calibration-free rules nor exact permutations of the test tokens.
Fixing $\lambda=1-k/k_0$ still lets the gain vary by token; fixing the gain itself at $\sqrt{k/k_0}$ does not. Neither requires calibration.

\paragraph{Fitting and transferring a correction.}
We fit RScale and LDA on eight GSM8K and eight AIME~2024 traces, truncated to 1,024 tokens each. The full router supplies the teacher-forced layer inputs. The target-budget comparison fits each correction at the $k$ used for evaluation; the transfer comparison applies the $k=4$ fit at $k=2$ without refitting.

\paragraph{Greedy exponent sweep.}
On 30 AIME~2024 problems at $k=4$, fixed $\lambda=0$ and $0.5$ each give 66.7\% strict boxed accuracy, versus 56.7\% for $\lambda=1$ and 60.0\% for Auto. At $k=2$, the same fixed exponents score 36.7\%, 46.7\% and 43.3\%, respectively; Auto scores 33.3\%. This small diagnostic does not establish that a token-specific exponent selects the best gain.

\paragraph{Allocating experts across layers.}
Uniform $k=3$ uses 144 expert slots per token across the model. To test placement at that budget, Table~\ref{tab:ablations_slots} compares uniform L2 with L2 schedules that redistribute the same 144 slots. Keeping eight experts in the first and last layers and two elsewhere uses only 108 slots; its comparison with uniform $k=3$ changes both placement and budget.

\paragraph{Sampled ($T=0.6$) GPQA exponent controls.}
Because Table~\ref{tab:exponent} and Table~\ref{tab:ablations} evaluate exponent controls under greedy decoding ($T=0$), Table~\ref{tab:r6_t06_exponent} repeats the fixed-exponent ($\lambda=1-k/k_0$) and shuffled-exponent controls under the primary sampled GPQA-Diamond protocol ($T=0.6$, top-$p=0.95$, three seeds, $N=594$ per arm) at both $k=4$ and $k=2$, paired by question cluster against Table~\ref{tab:qwen_gpqa_detail}'s Auto runs.

% Generated by analysis/make_orthoscale_controls.py from analysis/ortho_r4_master_stats.json. Do not edit by hand.
\begin{table*}[t]
\centering
\small
\setlength{\tabcolsep}{4pt}
\renewcommand{\arraystretch}{1.05}
\begin{tabular*}{\linewidth}{@{\extracolsep{\fill}}lrrrrrrr@{}}
\toprule
\multicolumn{8}{@{}l}{\textit{Full router: change only the branch gain}} \\
Gain & Box (\%) & C\&F (\%) & Gen. & Both C\&F ($n$) & Think/full & $L^2$/full & Speed ($\times$) \\
\midrule
$\beta=1.00$ & 68.2 & 92.4 & 7,572 & 183 & 1.000 & 1.00 & 1.00 \\ % rev_qwen_gpqa_k8_b100__vs__gpqa_k8_b100
$\beta=0.89$ & 67.2 & 94.9 & 7,072 & 178 & 0.920 & 0.88 & 1.08 \\ % rev_qwen_gpqa_k8_b089__vs__gpqa_k8_b100
$\beta=1.35$ & 66.2 & 89.4 & 9,303 & 171 & 1.282 & 1.39 & 0.79 \\ % r4_qwen_gpqa_k8_b135__vs__gpqa_k8_b100
$\beta=1.88$ & 41.9 & 72.2 & 12,241 & 131 & 1.638 & 2.11 & 0.60 \\ % r4_qwen_gpqa_k8_b188__vs__gpqa_k8_b100
\bottomrule
\end{tabular*}
\par\medskip
\begin{tabular*}{\linewidth}{@{\extracolsep{\fill}}lrrrrrrrrrr@{}}
\toprule
Reduced router & \multicolumn{5}{c}{$k=4$} & \multicolumn{5}{c}{$k=2$} \\
\cmidrule(lr){2-6}\cmidrule(l){7-11}
Method & Box & C\&F & Gen. & $L^2$ & Speed & Box & C\&F & Gen. & $L^2$ & Speed \\
\midrule
Renorm & 62.1 & 91.9 & 8,484 & 1.18 & 1.01 & 1.0 & 5.6 & 12,351 & 2.32 & 0.70 \\ % rev_qwen_gpqa_k4_naive; r2_qwen_gpqa_k2_naive
Keep-Orig ($\lambda=0$) & 68.7 & 97.0 & 6,529 & 0.77 & 1.35 & 42.9 & 88.4 & 7,651 & 1.07 & 1.19 \\ % rev_qwen_gpqa_k4_l1; rev_qwen_gpqa_k2_l1
L2 Restore ($\lambda=1$) & 68.2 & 95.5 & 7,232 & 0.94 & 1.19 & 51.5 & 92.9 & 7,088 & 0.91 & 1.29 \\ % rev_qwen_gpqa_k4_l2; rev_qwen_gpqa_k2_l2
Auto ($\lambda=1-r$) & 68.2 & 96.0 & 6,747 & 0.83 & 1.30 & 46.5 & 91.9 & 7,262 & 0.95 & 1.29 \\ % r2_qwen_gpqa_k4_auto; r2_qwen_gpqa_k2_auto
\midrule
Rigid gain $\sqrt{k/k_0}$ & 65.7 & 94.9 & 6,974 & 0.87 & 1.24 & 52.0 & 92.9 & 7,145 & 0.93 & 1.31 \\ % r4_qwen_gpqa_k4_sqrtk; r4_qwen_gpqa_k2_sqrtk
Mean-Const (L2) & 66.2 & 92.9 & 7,174 & 0.93 & 1.18 & 53.5 & 94.4 & 7,502 & 0.98 & 1.29 \\ % rev_qwen_gpqa_k4_const_l2; rev_qwen_gpqa_k2_const_l2
Scale-RMS (per layer) & 66.2 & 93.9 & 7,197 & 0.94 & 1.20 & \multicolumn{5}{c}{---} \\ % rev_qwen_gpqa_k4_scale_rms
Mean-Auto (per layer) & 62.1 & 93.9 & 6,955 & 0.89 & 1.24 & 50.5 & 92.4 & 7,076 & 0.92 & 1.31 \\ % r4_qwen_gpqa_k4_mean_auto; r4_qwen_gpqa_k2_mean_auto
Shuffled L2 gain & 67.7 & 93.9 & 7,172 & 0.93 & 1.20 & 54.5 & 95.5 & 7,023 & 0.88 & 1.34 \\ % rev_qwen_gpqa_k4_shuf_l2; rev_qwen_gpqa_k2_shuf_l2
Shuf-Auto & 67.2 & 96.0 & 6,803 & 0.84 & 1.28 & 47.5 & 94.4 & 7,238 & 0.93 & 1.32 \\ % r4_qwen_gpqa_k4_shuf_auto; r4_qwen_gpqa_k2_shuf_auto
Fixed $\lambda=1-k/k_0$ & 65.2 & 94.4 & 6,906 & 0.88 & 1.27 & 49.5 & 96.5 & 7,343 & 0.94 & 1.27 \\ % r4_qwen_gpqa_k4_konst_lam; r4_qwen_gpqa_k2_konst_lam
Shuffled $\lambda$ & 69.2 & 96.5 & 6,891 & 0.87 & 1.27 & 51.5 & 94.9 & 6,855 & 0.84 & 1.41 \\ % r4_qwen_gpqa_k4_shuf_lam; r4_qwen_gpqa_k2_shuf_lam
\midrule
Affine LDA (per-$k$ fit) & 67.2 & 96.0 & 6,566 & 0.82 & 1.30 & 51.5 & 92.9 & 6,850 & 0.87 & 1.37 \\ % rev_qwen_gpqa_k4_affine_lda; rev_qwen_gpqa_k2_affine_lda
RScale (per-$k$ fit) & 64.1 & 93.9 & 6,650 & 0.82 & 1.30 & 51.5 & 93.4 & 6,421 & 0.77 & 1.48 \\ % r4_qwen_gpqa_k4_rscale; r4_qwen_gpqa_k2_rscale
Affine LDA ($4\to2$) & \multicolumn{5}{c}{---} & 44.9 & 89.9 & 7,528 & 0.95 & 1.35 \\ % rev_qwen_gpqa_k2_affine_lda_from_k4
RScale ($4\to2$) & \multicolumn{5}{c}{---} & 48.5 & 90.9 & 7,590 & 0.97 & 1.21 \\ % r4_qwen_gpqa_k2_rscale_from_k4
\bottomrule
\end{tabular*}
\par\medskip
{\raggedright At $k=4$, Auto minus Mean-Auto is $+6.1\;[+0.85,+11.27]$ percentage points (paired 95\% CI); Auto minus Shuf-Auto is $+1.0\;[-4.27,+6.29]$. Shuffling $\lambda$ keeps each token's own $r$ and $\rho$; shuffling the gain does not. The separate calibration pass for RScale and the mean/shuffled Auto gains used 16 traces (14,873 tokens) and took 18.04~s including fitting, excluding model load.\par}
\caption{Greedy Qwen3-30B-A3B on GPQA-Diamond ($n=198$, batch 32, 16,384-token cap). Box is strict post-delimiter boxed accuracy; C\&F is the percentage that close and finish below the cap. Gen.\ is mean generated tokens over \emph{all} requests. Think/full is the ratio of summed thinking tokens on the indicated jointly C\&F questions only. $L^2$ is the ratio of summed squared generation lengths; speed is full/arm elapsed time. Both use full $k_0=8$, $\beta=1$ as reference.}
\label{tab:ablations}
\end{table*}

\begin{table*}[t]
\centering
\small
\setlength{\tabcolsep}{4pt}
\renewcommand{\arraystretch}{1.05}
\begin{tabular*}{\linewidth}{@{\extracolsep{\fill}}llrrrrrrr@{}}
\toprule
Policy & Layer schedule & Slots & Box & C\&F acc. & C\&F rate & Gen. & $L^2$ & Speed \\
\midrule
Renorm & $[3_{48}]$ & 144 & 53.5 & 53.5 & 88.4 & 9,089 & 1.27 & 1.02 \\ % r2_qwen_gpqa_k3_naive
Keep-Orig & $[3_{48}]$ & 144 & 61.6 & 61.6 & 96.5 & 6,535 & 0.78 & 1.37 \\ % r2_qwen_gpqa_k3_l1
Auto & $[3_{48}]$ & 144 & 62.6 & 62.6 & 95.5 & 6,718 & 0.82 & 1.37 \\ % r3_qwen_gpqa_k3_auto
Uniform L2 Restore & $[3_{48}]$ & 144 & 65.7 & 65.7 & 95.5 & 6,787 & 0.84 & 1.32 \\ % r2_qwen_gpqa_k3_l2
BPin L2 Restore & $[8,3_{18},2_{10},3_{18},8]$ & 144 & 61.1 & 61.1 & 96.5 & 6,927 & 0.85 & 1.34 \\ % r4_qwen_gpqa_bpin144_832_l2
BPin L2 Restore & $[8_{4},2_{40},8_{4}]$ & 144 & 54.0 & 54.0 & 95.5 & 7,730 & 1.03 & 1.19 \\ % r4_qwen_gpqa_bpin144_82_l2
InvU L2 Restore & $[2_{12},4_{24},2_{12}]$ & 144 & --- & 60.6 & 94.4 & 6,805 & 0.86 & 1.30 \\ % ortho_c1_qwen_gpqa_invu3_l2
\midrule
\multicolumn{9}{@{}l}{\textit{Lower-budget comparison (not slot-matched)}} \\
BPin L2 Restore & $[8,2_{46},8]$ & 108 & 55.6 & 55.6 & 93.9 & 6,950 & 0.86 & 1.33 \\ % r2_qwen_gpqa_bpin_k2_l2
\bottomrule
\end{tabular*}
\par\medskip
{\raggedright Relative to uniform L2, the two 144-slot boundary-pinned (BPin) schedules change boxed accuracy by $-4.5\;[-9.50,+0.41]$ and $-11.6\;[-17.61,-5.63]$ percentage points, respectively (paired 95\% CIs).\par}
\caption{Which layers receive the slots? Greedy Qwen3 GPQA, with subscripts giving the number of consecutive layers. The first seven rows spend the same 144 slots ($\bar{k}=3$); the last spends 108. Box and C\&F accuracy are percentages of \emph{all} questions. C\&F accuracy credits a correct grade only on closed, below-cap outputs; it is not the C\&F rate. InvU lacks a strict boxed grade. Gen., $L^2$ and speed use the definitions in Table~\ref{tab:ablations}.}
\label{tab:ablations_slots}
\end{table*}

\begin{table*}[t]
\centering
\small
\setlength{\tabcolsep}{4pt}
\renewcommand{\arraystretch}{1.05}
\begin{tabular*}{\linewidth}{@{\extracolsep{\fill}}rlrrrrrr@{}}
\toprule
$k$ & Method & Box (\%) & Auto $-$ arm [95\% CI] & Wins:losses & Gen. & Cap (\%) & Speed \\
\midrule
4 & Auto ($1-r$) & 85.6 & --- & --- & 4,876 & 4.0 & 1.21 \\ % r2_qwen_m500_k4_auto
4 & Fixed exponent ($\lambda=0.50$) & 86.0 & $-0.4\;[-1.81,+1.01]$ & 5:7 & 4,778 & 3.2 & 1.24 \\ % auto_k4__minus__r4_qwen_m500_k4_konst_lam
4 & Mean-Auto ($\bar s=0.682$) & 85.0 & $+0.6\;[-1.06,+2.26]$ & 10:7 & 4,607 & 4.0 & 1.28 \\ % auto_k4__minus__r4_qwen_m500_k4_mean_auto
4 & Shuf-Auto & 86.4 & $-0.8\;[-2.09,+0.49]$ & 3:7 & 4,447 & 2.4 & 1.33 \\ % auto_k4__minus__r4_qwen_m500_k4_shuf_auto
4 & Shuffled $\lambda$ & 85.4 & $+0.2\;[-1.36,+1.76]$ & 8:7 & 4,713 & 3.2 & 1.26 \\ % auto_k4__minus__r4_qwen_m500_k4_shuf_lam
\midrule
2 & Auto ($1-r$) & 82.4 & --- & --- & 3,904 & 3.8 & 1.65 \\ % r2_qwen_m500_k2_auto
2 & Fixed exponent ($\lambda=0.75$) & 82.8 & $-0.4\;[-2.50,+1.70]$ & 13:15 & 4,121 & 4.4 & 1.55 \\ % auto_k2__minus__r4_qwen_m500_k2_konst_lam
2 & Mean-Auto ($\bar s=0.476$) & 82.4 & $0.0\;[-2.17,+2.17]$ & 15:15 & 3,857 & 3.6 & 1.69 \\ % auto_k2__minus__r4_qwen_m500_k2_mean_auto
2 & Shuf-Auto & 82.8 & $-0.4\;[-2.27,+1.47]$ & 10:12 & 3,940 & 4.2 & 1.64 \\ % auto_k2__minus__r4_qwen_m500_k2_shuf_auto
2 & Shuffled $\lambda$ & 81.4 & $+1.0\;[-1.27,+3.27]$ & 19:14 & 3,976 & 4.2 & 1.64 \\ % auto_k2__minus__r4_qwen_m500_k2_shuf_lam
\bottomrule
\end{tabular*}
\caption{Greedy Qwen3 MATH-500: Auto minus each control's strict boxed accuracy on the \emph{same} 500 problems, one draw per problem. 8 of 8 paired intervals include zero. Differences and adjusted-Wald 95\% CIs are in pp; wins:losses are discordant pairs for Auto. Mean-Auto fixes a gain per layer ($\bar s$ is the global mean); Shuf-Auto shuffles the gain within layer. Gen.\ and cap rate include all requests; speed is elapsed time at full $k_0=8$, $\beta=1$, divided by arm time.}
\label{tab:r4_m500_ctrl}
\end{table*}

% Numerical rows from the archived runs; captions revised for the preprint.
\begin{table*}[tbp]
\centering\small
\setlength{\tabcolsep}{3.5pt}
\begin{tabular}{@{}rlrrrrr@{}}
\toprule
$k$ & Rule & Box (\%) [95\% CI] & Auto $-$ rule [95\% CI] & $p$ & Gen. & Speed \\
\midrule
4 & Auto ($1-r$) & 66.2 [60.1, 71.9] & --- & --- & 7,196 & 1.24 \\
4 & Fixed $\lambda=1-k/k_0$ & 67.7 [61.6, 73.4] & $-1.5\;[-4.7, +1.9]$ & 0.418 & 7,195 & 1.24 \\
4 & Shuffled $\lambda$ & 66.2 [60.1, 71.9] & $0.0\;[-3.0, +3.0]$ & 1.000 & 7,223 & 1.23 \\
4 & Keep-Orig & 67.3 [61.3, 73.1] & --- & --- & 7,030 & 1.29 \\
4 & L2 Restore & 67.2 [61.1, 72.9] & --- & --- & 7,399 & 1.20 \\
\midrule
2 & Auto ($1-r$) & 52.0 [46.5, 57.6] & --- & --- & 7,322 & 1.36 \\
2 & Fixed $\lambda=1-k/k_0$ & 54.2 [48.5, 59.9] & $-2.2\;[-6.6, +2.0]$ & 0.358 & 7,194 & 1.37 \\
2 & Shuffled $\lambda$ & 52.5 [47.0, 58.1] & $-0.5\;[-4.7, +3.7]$ & 0.876 & 7,262 & 1.35 \\
2 & Keep-Orig & 49.5 [44.1, 54.9] & --- & --- & 7,374 & 1.36 \\
2 & L2 Restore & 54.9 [49.2, 60.4] & --- & --- & 7,352 & 1.35 \\
\bottomrule
\end{tabular}
\caption{Exponent ablation on sampled GPQA-Diamond ($T=0.6$, top-$p=0.95$, three seeds, 594 outputs per policy). Intervals use 20,000 question-level bootstrap resamples. Two-sided sign flips are enumerated for at most 20 nonzero question differences and sampled otherwise (Appendix~\ref{app:outcomes}). Keep-Orig and L2 Restore are repeated from Table~\ref{tab:qwen_gpqa_detail} for comparison.}
\label{tab:r6_t06_exponent}
\end{table*}

\section{Cross-checkpoint settings}
\label{app:cross}

\paragraph{Gemma.}
The sampled runs use a 16,384-token cap, temperature 1 and top-$p=0.95$. The post-normalization gain multiplies only the normalized routed branch, \emph{before} adding the shared branch, not the entire residual stream. Table~\ref{tab:cross_arch} compares post-normalization $\rho$ both with $r$ at the same site and with leaving the reduced branch unscaled. All tables use unified naming (\emph{Keep-Orig}, \emph{L2 Restore}, \emph{Post-norm $\rho$}).

\paragraph{GPT-OSS.}
GPT-OSS runs in eager mode with concurrency 16, an 8,192-token cap, temperature 1 and top-$p=1$. The runner uses \texttt{dtype=auto}; the released checkpoint stores expert weights in MXFP4 \citep{openai2025gptoss}.
The MATH subset contains 200 questions. Each of the 30 AIME questions has one draw, so its score does not measure eight-draw coverage as Qwen3 pass@8 does. Table~\ref{tab:oss_full} distinguishes C\&F accuracy from permissive accuracy: both use all requests as the denominator, but only the former requires closure and a below-cap finish.

\paragraph{Qwen3 non-math NLP and multilingual transfer.}
For IFEval we use the original instructions without a boxing request and score the response after \closemark{} with the official strict and loose verifiers. An unclosed trace receives an empty final response. For Belebele we present the passage, question and four options in the target language, with English field labels and a request in English to box the choice letter. Both tasks use greedy decoding, an 8,192-token cap and a batch limit of 32. We warm up on the first 32 prompts for 64 tokens outside the timed run.

\paragraph{Which translations are matched?}
We took the first 200 test rows from each of \texttt{zho\_Hans}, \texttt{deu\_Latn}, \texttt{jpn\_Jpan} and \texttt{arb\_Arab}. Although Belebele is parallel, file order is not identical. We joined each archived example to the public test split by exact passage, question, four options and gold answer, then identified source questions by the pair \texttt{(link, question\_number)}. Chinese, Japanese and Arabic cover the same 200 questions from 112 source links. German covers 200 other questions from 109 different links. Thus the pooled score weights each of the 800 language--question rows equally; it is not a comparison on a common four-language subset.

We draw 20,000 bootstrap samples of the 221 source links with replacement, retaining all questions, translations and policy outcomes for each sampled link. Each replicate divides the sum of paired score differences by the number of rows drawn. For within-language or matched three-language analyses we resample only the relevant links. We report pointwise percentile intervals, not selection-adjusted tests.

\paragraph{An exploratory matched contrast.}
For each of the 200 shared questions, we subtract the mean Chinese and Japanese Keep-Orig minus L2 Restore difference from the corresponding Arabic difference at $k=2$. The resulting contrast is $+17.75$~pp $[+10.45,+25.38]$ for boxed accuracy and $+17.50$~pp $[+11.00,+24.27]$ for C\&F. We examined this contrast after observing the Arabic results. It controls question identity, not translation quality, tokenization or language-specific prompt effects. Table~\ref{tab:nlp_paired} also partitions the Arabic accuracy gap by observed completion. These post-intervention groups describe where the gap occurs; they do not identify a mediated causal effect.

% Numerical rows from the archived runs; captions revised for the preprint.
\begin{table*}[tbp]
\centering\scriptsize
\setlength{\tabcolsep}{3.0pt}
\begin{tabular}{@{}llrrrrrrrrr@{}}
\toprule
\multicolumn{11}{@{}l}{\textit{IFEval (English instruction following, $n=541$, official Google verifier on post-delimiter response)}} \\
$k$ & Routing & Prompt S & Inst S & Prompt L & C\&F & Cap & Early & Gen. & Time (s) & Speed \\
\midrule
8 & Full & 88.5 & 92.3 & 91.5 & 99.1 & 0.9 & 0.0 & 1,249 & 266.9 & 1.00 \\
\midrule
4 & Renorm & 79.3 & 83.6 & 83.0 & 96.9 & 1.7 & 1.5 & 1,778 & 326.0 & 0.82 \\
4 & Keep-Orig & 83.4 & 88.6 & 87.4 & 97.6 & 2.4 & 0.0 & 1,461 & 264.2 & 1.01 \\
4 & L2 Restore & 85.4 & 89.7 & 89.7 & 98.9 & 1.1 & 0.0 & 1,417 & 250.4 & 1.07 \\
4 & Auto & 85.8 & 89.7 & 90.2 & 98.0 & 2.0 & 0.0 & 1,442 & 262.3 & 1.02 \\
\midrule
2 & Renorm & 0.0 & 0.8 & 0.0 & 0.7 & 95.0 & 4.2 & 7,991 & 1359.4 & 0.20 \\
2 & Keep-Orig & 34.9 & 36.9 & 37.3 & 42.1 & 57.9 & 0.0 & 6,096 & 1049.7 & 0.25 \\
2 & L2 Restore & 71.5 & 76.3 & 76.3 & 86.5 & 13.3 & 0.2 & 3,424 & 575.2 & 0.46 \\
2 & Auto & 66.4 & 69.9 & 69.9 & 78.2 & 21.6 & 0.2 & 4,015 & 679.9 & 0.39 \\
\bottomrule
\end{tabular}
\par\medskip
\begin{tabular}{@{}llrrrrrrrrrrr@{}}
\toprule
\multicolumn{13}{@{}l}{\textit{Belebele multilingual reading comprehension (4 languages $\times$ 200 items $= 800$ responses per policy; per-language columns show strict Box \%)}} \\
$k$ & Routing & Box & MC & Perm. & zh & de & ja & ar & C\&F & Early & Gen. & Speed \\
\midrule
8 & Full & 92.0 & 92.0 & 92.0 & 92.0 & 92.5 & 91.5 & 92.0 & 99.2 & 0.0 & 1,406 & 1.00 \\
\midrule
4 & Renorm & 91.0 & 91.0 & 91.0 & 91.5 & 92.0 & 88.5 & 92.0 & 99.4 & 0.0 & 1,934 & 0.84 \\
4 & Keep-Orig & 92.8 & 92.8 & 92.8 & 94.0 & 93.5 & 90.0 & 93.5 & 100.0 & 0.0 & 1,289 & 1.32 \\
4 & L2 Restore & 92.0 & 92.0 & 92.0 & 94.0 & 92.5 & 89.0 & 92.5 & 99.8 & 0.0 & 1,385 & 1.20 \\
4 & Auto & 93.1 & 93.1 & 93.1 & 94.0 & 94.0 & 90.0 & 94.5 & 100.0 & 0.0 & 1,293 & 1.30 \\
\midrule
2 & Renorm & 0.9 & 0.9 & 21.1 & 0.5 & 1.0 & 1.0 & 1.0 & 2.5 & 39.2 & 6,223 & 0.26 \\
2 & Keep-Orig & 85.8 & 85.8 & 86.1 & 88.0 & 88.0 & 82.5 & 84.5 & 97.4 & 0.4 & 1,362 & 1.27 \\
2 & L2 Restore & 84.0 & 84.2 & 87.9 & 90.0 & 92.0 & 85.0 & 69.0 & 94.6 & 3.4 & 1,445 & 1.22 \\
2 & Auto & 86.9 & 87.0 & 88.1 & 90.5 & 91.0 & 85.0 & 81.0 & 98.0 & 1.1 & 1,319 & 1.34 \\
\bottomrule
\end{tabular}
\caption{Detailed non-math NLP and multilingual results on Qwen3-30B-A3B (greedy, $B=32$, 8,192-token cap, warmed). Prompt S / Inst S / Prompt L are official IFEval prompt-level strict, instruction-level strict, and prompt-level loose scores (\%). On Belebele, Box requires a post-delimiter \texttt{\textbackslash boxed\{\}}, MC accepts an explicit post-delimiter choice letter, and Perm.\ allows trace fallback.}
\label{tab:r7_nlp_detail}
\end{table*}

\begin{table*}[tbp]
\centering\small
\setlength{\tabcolsep}{5pt}
\begin{tabular}{@{}llrrr@{}}
\toprule
 & & IFEval & \multicolumn{2}{c}{Belebele} \\
\cmidrule(lr){3-3}\cmidrule(l){4-5}
$k$ & Rule & Strict vs.\ Full & Box vs.\ Full & Box vs.\ Renorm \\
\midrule
4 & Renorm    & $-9.24\;[-12.18,-6.30]$ & $-1.00\;[-2.69,+0.62]$ & --- \\
4 & Keep-Orig & $-5.18\;[-7.96,-2.39]$ & $+0.75\;[-0.62,+2.17]$ & $+1.75\;[0.00,+3.61]$ \\
4 & L2 Restore & $-3.14\;[-5.68,-0.60]$ & $0.00\;[-1.46,+1.42]$ & $+1.00\;[-0.63,+2.73]$ \\
4 & Auto & $-2.77\;[-5.41,-0.13]$ & $+1.13\;[-0.12,+2.44]$ & $+2.13\;[+0.65,+3.67]$ \\
\midrule
2 & Renorm & $-88.54\;[-91.28,-85.80]$ & $-91.13\;[-93.38,-88.62]$ & --- \\
2 & Keep-Orig & $-53.60\;[-58.09,-49.12]$ & $-6.25\;[-8.87,-3.71]$ & $+84.88\;[+81.64,+87.92]$ \\
2 & L2 Restore & $-17.01\;[-20.95,-13.06]$ & $-8.00\;[-10.49,-5.58]$ & $+83.13\;[+80.21,+85.90]$ \\
2 & Auto & $-22.18\;[-26.40,-17.96]$ & $-5.13\;[-7.44,-2.91]$ & $+86.00\;[+82.88,+88.90]$ \\
\bottomrule
\end{tabular}
\par\medskip
\begin{tabular}{@{}lrrrr@{}}
\toprule
Arabic, $k=2$: normal completion & Questions & Keep-Orig correct & L2 correct & Difference \\
\midrule
Both policies & 158 & 141 & 135 & $+6$ \\
Keep-Orig only & 36 & 27 & 0 & $+27$ \\
L2 Restore only & 5 & 1 & 3 & $-2$ \\
Neither & 1 & 0 & 0 & $0$ \\
\midrule
All & 200 & 169 & 138 & $+31$ \\
\bottomrule
\end{tabular}
\caption{Top: paired differences in percentage points with pointwise 95\% intervals. IFEval uses paired adjusted-Wald intervals on 541 prompts. Belebele resamples 221 source links jointly across translations and policies. Bottom: strict correct counts on Arabic items. A correct box can precede a length finish, so one Keep-Orig response earns credit despite not finishing normally. The overall Arabic gap is $+15.5$~pp $[+8.81,+22.45]$ (112 source links).}
\label{tab:nlp_paired}
\end{table*}

% Generated by analysis/make_orthoscale_controls.py from analysis/ortho_r4_master_stats.json. Do not edit by hand.
\begin{table*}[t]
\centering
\small
\setlength{\tabcolsep}{4pt}
\renewcommand{\arraystretch}{1.05}
\begin{tabular*}{\linewidth}{@{\extracolsep{\fill}}lrrrrrrr@{}}
\toprule
\multicolumn{8}{@{}l}{\textit{GPQA-Diamond: the same 198 questions at three seeds}} \\
Arm & Box & MC & $\Delta_{\rm ren}$ & Gen. & Tok/s & Time (s) & Speed \\
\midrule
Full ($k=8$) & $67.8\pm2.5$ & $69.5\pm1.5$ & --- & $10{,}792\pm71$ & 2,159 & 990 & 1.00 \\ % rev_gemma_gpqa_k8_none; r2_gemma_gpqa_k8_none_s1; r2_gemma_gpqa_k8_none_s2
Renorm & $53.0\pm5.3$ & $64.3\pm1.5$ & ref. & $11{,}459\pm138$ & 2,350 & 965 & 1.03 \\ % rev_gemma_gpqa_k4_none; rev_gemma_gpqa_k4_none_s1; rev_gemma_gpqa_k4_none_s2
Pre-norm affine LDA & $59.6\pm3.3$ & $61.6\pm3.3$ & $-2.7$ & $11{,}452\pm144$ & 2,344 & 968 & 1.02 \\ % rev_gemma_gpqa_k4_pre_affine_lda; rev_gemma_gpqa_k4_pre_affine_lda_s1; rev_gemma_gpqa_k4_pre_affine_lda_s2
Post-norm $r$ & $11.3\pm2.8$ & $27.6\pm2.6$ & $-36.7$ & $10{,}469\pm69$ & 2,309 & 898 & 1.10 \\ % r4_gemma_gpqa_k4_post_l1_s0; r4_gemma_gpqa_k4_post_l1_s1; r4_gemma_gpqa_k4_post_l1_s2
Post-norm $\rho$ & $49.0\pm0.9$ & $56.7\pm1.8$ & $-7.6$ & $10{,}440\pm82$ & 2,315 & 893 & 1.11 \\ % rev_gemma_gpqa_k4_psnr_triton; rev_gemma_gpqa_k4_psnr_triton_s1; rev_gemma_gpqa_k4_psnr_triton_s2
Post-norm constant ($0.892$) & $49.0\pm0.5$ & $59.6\pm3.2$ & $-4.7$ & $10{,}522\pm149$ & 2,323 & 897 & 1.10 \\ % rev_gemma_gpqa_k4_post_const; r2_gemma_gpqa_k4_post_const_s1; r2_gemma_gpqa_k4_post_const_s2
Post-norm shuffled $\rho$ & $52.2\pm3.4$ & $59.6\pm2.0$ & $-4.7$ & $10{,}207\pm140$ & 2,324 & 870 & 1.14 \\ % rev_gemma_gpqa_k4_post_shuf; r2_gemma_gpqa_k4_post_shuf_s1; r2_gemma_gpqa_k4_post_shuf_s2
Pre-LDA + post $\rho$ & $56.2\pm0.3$ & $57.2\pm0.8$ & $-7.1$ & $10{,}268\pm102$ & 2,300 & 884 & 1.12 \\ % rev_gemma_gpqa_k4_lda_plus_psnr_s0; rev_gemma_gpqa_k4_lda_plus_psnr_s1; rev_gemma_gpqa_k4_lda_plus_psnr_s2
Pre-LDA + post constant & $56.4\pm1.5$ & $58.6\pm1.0$ & $-5.7$ & $10{,}488\pm110$ & 2,315 & 897 & 1.10 \\ % r2_gemma_gpqa_k4_lda_plus_pconst_s0; r2_gemma_gpqa_k4_lda_plus_pconst_s1; r2_gemma_gpqa_k4_lda_plus_pconst_s2
\bottomrule
\end{tabular*}
\par\medskip
{\raggedright Post-norm $\rho$ minus post-norm $r$: Box $+37.7\;[+32.15,+43.27]$, MC $+29.1\;[+23.23,+35.02]$ pp. Post-norm $\rho$ minus top-$4$ renorm: MC $-7.6\;[-12.12,-3.03]$ pp. Paired 95\% CIs resample questions with all seeds attached. $\rho$ saves 1,019 tokens per request versus renorm and 29 versus post-norm $r$.\par}
\caption{Gemma-4-26B-A4B on GPQA ($T=1$, batch 32). All modified arms use $k=4$. Both scores require the closing delimiter. Box requires a boxed answer; MC also accepts an explicit unboxed final letter if there is no box. Scores are pooled percentages; $\pm$ is the across-seed SD on the fixed question set, not a CI. $\Delta_{\rm ren}$ is the MC difference (pp) from top-$4$ renorm. Gen.\ is mean tokens per request ($\pm$ seed SD); tok/s is total tokens/total seconds. Time is mean elapsed seconds per seed; speed is full $k_0=8$ time divided by arm time.}
\label{tab:cross_arch}
\end{table*}

\begin{table*}[t]
\centering
\small
\setlength{\tabcolsep}{4pt}
\renewcommand{\arraystretch}{1.05}
\begin{tabular*}{\linewidth}{@{\extracolsep{\fill}}lrrrrrrr@{}}
\toprule
Arm & Score (\%) & $\Delta_{\rm ren}$ [95\% CI] & Pass@8 & Gen. & Tok/s & Time (s) & Speed \\
\midrule
\multicolumn{8}{@{}l}{\textit{MATH-500: strict boxed accuracy (one draw per question)}} \\
Full ($k=8$) & 86.2 & --- & --- & 4,130 & 2,274.5 & 908 & 1.00 \\ % r2_gemma_m500_k8_none
Top-$4$ renorm & 81.8 & ref. & --- & 5,106 & 2,476.1 & 1,031 & 0.88 \\ % r2_gemma_m500_k4_none
Post-norm $\rho$ ($k=4$) & 82.6 & $+0.8\;[-2.04,+3.64]$ & --- & 4,202 & 2,447.5 & 858 & 1.06 \\ % rev_gemma_m500_k4_psnr_triton
\midrule
\multicolumn{8}{@{}l}{\textit{AIME 2025: C\&F-correct draws (30 questions, eight draws each)}} \\
Full ($k=8$) & 59.2 & --- & 23/30 & 12,123 & 2,275.9 & 1,278 & 1.00 \\ % ortho_c2_gemma_aime_p8_k8_none
Top-$4$ renorm & 49.2 & ref. & 22/30 & 13,063 & 2,439.3 & 1,285 & 0.99 \\ % ortho_c2_gemma_aime_p8_k4_none
Post-norm $\rho$ ($k=4$) & 48.3 & $-0.8\;[-7.50,+5.83]$ & 18/30 & 12,424 & 2,378.1 & 1,254 & 1.02 \\ % ortho_c2_gemma_aime_p8_k4_psnr
\bottomrule
\end{tabular*}
\caption{Gemma-4 MATH and AIME ($T=1$, batch 32). On MATH, $\Delta_{\rm ren}$ compares strict boxed scores on paired questions. The AIME archive has no strict boxed scores: its score is the fraction of all draws both correct and closed before the cap (avg@8); pass@8 counts questions with at least one such draw. AIME's paired CI resamples questions, keeping all eight draws. Both differences are in pp relative to top-$4$ renorm; speed instead uses each benchmark's full $k_0=8$ elapsed time. Gen.\ averages over all requests. At pass@8, $\rho$ gains 0 questions and loses 4 relative to top-$4$ renorm.}
\label{tab:gemma_math_aime}
\end{table*}

\begin{table*}[t]
\centering
\small
\setlength{\tabcolsep}{4pt}
\renewcommand{\arraystretch}{1.05}
\begin{tabular*}{\linewidth}{@{\extracolsep{\fill}}rlrrrrrrrr@{}}
\toprule
$k$ & Arm & C\&F acc. & Perm. & $\Delta_{\rm ren}$ & C\&F rate & Gen. (median) & Tok/s & Time (s) & Speed \\
\midrule
\multicolumn{10}{@{}l}{\textit{MATH-200 ($n=200$)}} \\
4 & Full & 83.0 & 83.0 & --- & 96.5 & 1,549 (726) & 278.1 & 1,114 & 1.00 \\ % ortho_c2_oss_m200_k4_none
2 & Renorm & 78.5 & 79.5 & ref. & 93.5 & 2,009 (928) & 319.7 & 1,257 & 0.89 \\ % ortho_c2_oss_m200_k2_none
2 & Auto & 81.5 & 82.0 & $+3.0$ & 99.0 & 1,411 (715) & 263.9 & 1,069 & 1.04 \\ % r3_oss_m200_k2_auto
2 & Keep-Orig & 77.0 & 77.0 & $-1.5$ & 98.0 & 1,426 (666) & 266.3 & 1,071 & 1.04 \\ % ortho_c2_oss_m200_k2_l1
2 & L2 Restore & 81.5 & 81.5 & $+3.0$ & 97.5 & 1,375 (692) & 256.1 & 1,074 & 1.04 \\ % ortho_c2_oss_m200_k2_l2
1 & Renorm & 1.0 & 3.0 & ref. & 12.0 & 6,231 (8,192) & 352.6 & 3,534 & 0.32 \\ % ortho_c2_oss_m200_k1_none
1 & Auto & 52.5 & 52.5 & $+51.5$ & 89.0 & 2,324 (1,227) & 302.8 & 1,535 & 0.73 \\ % r3_oss_m200_k1_auto
1 & L2 Restore & 58.5 & 58.5 & $+57.5$ & 93.0 & 2,139 (1,132.5) & 287.9 & 1,486 & 0.75 \\ % ortho_c2_oss_m200_k1_l2
\midrule
\multicolumn{10}{@{}l}{\textit{GPQA-Diamond ($n=198$)}} \\
4 & Full & 55.6 & 55.6 & --- & 88.9 & 3,303 (2,377) & 336.8 & 1,942 & 1.00 \\ % ortho_c2_oss_gpqa_k4_none
2 & Renorm & 47.0 & 48.5 & ref. & 78.8 & 3,617 (2,391) & 318.6 & 2,248 & 0.86 \\ % ortho_c2_oss_gpqa_k2_none
2 & Auto & 53.5 & 53.5 & $+6.6$ & 98.5 & 1,948 (1,312) & 295.2 & 1,306 & 1.49 \\ % r3_oss_gpqa_k2_auto
2 & Keep-Orig & 52.5 & 52.5 & $+5.6$ & 96.5 & 1,702 (1,133) & 312.7 & 1,078 & 1.80 \\ % ortho_c2_oss_gpqa_k2_l1
2 & L2 Restore & 51.5 & 51.5 & $+4.5$ & 96.0 & 2,051 (1,256) & 308.1 & 1,318 & 1.47 \\ % ortho_c2_oss_gpqa_k2_l2
\midrule
\multicolumn{10}{@{}l}{\textit{AIME 2025 ($n=30$)}} \\
4 & Full & 56.7 & 56.7 & --- & 56.7 & 5,729 (6,324.5) & 238.6 & 720 & 1.00 \\ % ortho_c1s_oss_aime_k4_none
2 & Renorm & 30.0 & 30.0 & ref. & 33.3 & 7,020 (8,192) & 291.8 & 722 & 1.00 \\ % ortho_c1s_oss_aime_k2_none
2 & Auto & 36.7 & 36.7 & $+6.7$ & 73.3 & 4,976 (4,470) & 234.2 & 637 & 1.13 \\ % r3_oss_aime_k2_auto
2 & Keep-Orig & 26.7 & 26.7 & $-3.3$ & 70.0 & 5,108 (4,410) & 251.6 & 609 & 1.18 \\ % ortho_c1s_oss_aime_k2_l1
2 & L2 Restore & 46.7 & 46.7 & $+16.7$ & 76.7 & 4,813 (4,605) & 246.4 & 586 & 1.23 \\ % ortho_c1s_oss_aime_k2_l2
1 & L2 Restore & 13.3 & 13.3 & --- & 56.7 & 6,224 (6,917) & 237.5 & 786 & 0.92 \\ % ortho_c1s_oss_aime_k1_l2
\bottomrule
\end{tabular*}
\par\medskip
{\raggedright Direct Auto-minus-renorm estimates (pp; paired 95\% CIs): MATH-200 $k=2$ $+3.0\;[-2.89,+8.89]$; MATH-200 $k=1$ $+51.5\;[+44.54,+58.46]$; GPQA-Diamond $k=2$ $+6.6\;[-0.97,+14.10]$; AIME 2025 $k=2$ $+6.7\;[-9.39,+22.73]$.\par}
\caption{GPT-OSS-20B: all 19 eager, batch-16 runs ($k_0=4$, $T=1$, one draw, 8,192-token cap). C\&F accuracy counts correct closed, below-cap outputs over all questions; Perm.\ allows the permissive extractor on any output; C\&F rate measures completion irrespective of correctness. The non-Auto arms lack strict boxed grades. $\Delta_{\rm ren}$ is the C\&F accuracy difference (pp) from renorm at the same $k$; AIME has no renorm arm at $k=1$. Gen.\ is the all-request mean (median). Speed is full/arm elapsed time \emph{within benchmark}, not a throughput ratio.}
\label{tab:oss_full}
\end{table*}

\section{GPT-OSS: free generation from pruned prefixes}
\label{app:recovery}

\paragraph{Which prefixes enter?}
For GPT-OSS-20B we draw two separate source trajectories on each of the same 198 GPQA questions, one under each reduced budget ($k=2$ and $k=1$; native $k_0=4$). We use the checkpoint's medium-effort chat template, temperature 1, top-$p=1$ and source seed 1. The cutoff is 2,048 of 8,192 generated tokens, the same fraction of the output cap as on Qwen3. An eligible request is still generating beyond the cutoff and inside a valid assistant analysis message at that position. A final message without preceding analysis is not an analysis-to-final transition; a generic end token is not sufficient either. We recognize the transition from the tokenized message boundary, assistant role and final-channel header, and score only the text of that final message.

Fewer one-expert prefixes qualified, but not because more requests ended early. At $k=1$, 35 qualified and 38 ended by the cutoff. Of the remaining 125, one had already entered the final channel, 118 lacked the expected analysis opening and six contained an unrecognized subsequent header. At $k=2$, 96 qualified, 81 ended by the cutoff, seven had already entered the final channel and 14 lacked the expected opening. The prompt token IDs matched on all 198 questions; only 18 questions qualified at both budgets. Recovery rates therefore describe prefixes still in parseable analysis, not all requests.

\paragraph{Continuation and scoring.}
We use the same five interventions and question-level analyses as in Appendix~\ref{app:qwen_recovery}. Exact prompt and prefix token IDs are re-encoded in each arm, followed by at most 6,144 new tokens with natural EOS. For question index $q$ and suffix replicate label $r\in\{11,29,47\}$, all arms within a budget use seed $1000003q+r$. Each worker uses one B200 with up to 16 concurrent eager MXFP4 continuations. Normal completion additionally requires valid termination after a recognized analysis-to-final transition. We score strict final boxes and explicit unboxed final options separately. The two primary tests (norm only or direction only versus fresh same-router resampling) form one Holm family per source budget.

For the crossed interventions we compute both branch outputs in a single native four-expert dispatch: one copy of each hidden state uses the original logits, and the other keeps the native top-$k$ indices but gives the remaining experts zero softmax weight. The Auto probe uses the same implementation for the retained output; its gain uses only the gates, not the full output. This is a quality comparison, not a timing measurement of a $k$-expert implementation. A greedy control matched the native reduced router's output tokens and termination at both budgets. Independent calculations from checkpoint weights checked the crossed vectors in the first, middle and last layers.

\paragraph{How often does resampling alone recover?}
Fresh same-router resampling produced a normal finish in 18/105 one-expert continuations, but in 215/288 two-expert continuations. Restoring either norm or direction increased normal completion in the one-expert cohort (both Holm-adjusted $p<0.001$). In the two-expert cohort neither change was resolved: norm only gave 225/288 and direction only gave 208/288 (adjusted $p=0.466$ and $0.469$, respectively). This limits the recovery claim to the settings in which it was observed; it does not establish a zero effect at two experts.

\paragraph{Few cap hits need not mean successful delivery.}
On the 35 one-expert source prefixes, Auto reduced cap finishes from 55 to four out of 105 draws relative to fresh one-expert resampling. Yet 59 Auto draws stopped below the cap without a valid transition to the final channel, compared with 30 under resampling. Auto produced 40 normal completions and 17 strictly correct boxes. Full routing produced 98 and 52 on those same prefixes, despite nearly identical mean continuation lengths (1,214 tokens for Auto; 1,223 for full routing). On the 96 two-expert prefixes, neither Auto nor fresh top-two resampling produced an early stop without closure. Auto had 33 capped draws versus 73 under resampling; the remaining draws finished normally.

% Generated from verified follow-up cells by analysis/render_orthoscale_r5.py.
\begin{table*}[tbp]
\centering\small
\setlength{\tabcolsep}{3.5pt}
\begin{tabular}{@{}lrrrrrrrrrr@{}}
\toprule
Continuation & C\&F & Closed & Box & Option & $\le256$ & $\le1$k & $\le4$k & Cap & Early & Tokens \\
\midrule
\multicolumn{11}{@{}l}{GPT-OSS $4\to2$: 96 questions; 288 continuations per arm} \\
Neither (Renorm) & 215 & 216 & 98 & 106 & 25 & 78 & 181 & 73 & 0 & 3,262 \\
Norm only & 225 & 227 & 106 & 111 & 30 & 83 & 190 & 63 & 0 & 3,025 \\
Direction only & 208 & 211 & 104 & 121 & 29 & 76 & 182 & 79 & 1 & 3,285 \\
Both (full) & 210 & 214 & 116 & 123 & 32 & 78 & 187 & 78 & 0 & 3,233 \\
Auto & 255 & 255 & 119 & 124 & 42 & 98 & 221 & 33 & 0 & 2,461 \\
\midrule
\multicolumn{11}{@{}l}{GPT-OSS $4\to1$: 35 questions; 105 continuations per arm} \\
Neither (Renorm) & 18 & 21 & 0 & 1 & 2 & 8 & 16 & 55 & 30 & 4,396 \\
Norm only & 88 & 97 & 19 & 20 & 20 & 72 & 96 & 0 & 8 & 1,035 \\
Direction only & 81 & 81 & 34 & 38 & 26 & 44 & 74 & 6 & 18 & 1,636 \\
Both (full) & 98 & 98 & 52 & 52 & 45 & 72 & 95 & 5 & 2 & 1,223 \\
Auto & 40 & 42 & 17 & 17 & 15 & 30 & 40 & 4 & 59 & 1,214 \\
\bottomrule
\end{tabular}
\caption{Counts over all eligible question--replicate pairs. Closed need not imply closed and normally finished (C\&F). Box credits only a correct box following closure. Option also accepts a final-channel option without a box. The three windows count closure by 256, 1,024 and 4,096 additional tokens, inclusive. Cap counts a length finish; Early counts below-cap stops without closure. Tokens is mean additional generated tokens, including unfinished continuations. A valid Harmony analysis-to-final transition defines closure.}
\label{tab:r5_oss_counts}
\end{table*}

% Generated from verified follow-up cells by analysis/render_orthoscale_r5.py.
\begin{table*}[tbp]
\centering\small
\setlength{\tabcolsep}{3.5pt}
\begin{tabular}{@{}lrrr@{}}
\toprule
Contrast & $\Delta$ C\&F [95\% CI] & $\Delta$ box [95\% CI] & $p_{\rm H}$ \\
\midrule
\multicolumn{4}{@{}l}{GPT-OSS $4\to2$: 96 questions; 288 continuations per arm} \\
Norm only $-$ neither & $+3.5\;[-1.7, +8.7]$ & $+2.8\;[-2.8, +8.0]$ & 0.466 \\
Direction only $-$ neither & $-2.4\;[-8.0, +3.1]$ & $+2.1\;[-3.8, +7.6]$ & 0.469 \\
Both $-$ neither & $-1.7\;[-7.6, +4.2]$ & $+6.2\;[0.0, +12.5]$ & --- \\
Auto $-$ neither & $+13.9\;[+8.3, +19.4]$ & $+7.3\;[+1.7, +12.8]$ & --- \\
Both $-$ norm only & $-5.2\;[-10.8, +0.3]$ & $+3.5\;[-2.8, +9.7]$ & --- \\
Both $-$ direction only & $+0.7\;[-3.5, +5.2]$ & $+4.2\;[-1.7, +10.1]$ & --- \\
Direction--norm interaction & $-2.8\;[-9.4, +3.8]$ & $+1.4\;[-6.2, +9.0]$ & --- \\
\midrule
\multicolumn{4}{@{}l}{GPT-OSS $4\to1$: 35 questions; 105 continuations per arm} \\
Norm only $-$ neither & $+66.7\;[+56.2, +76.2]$ & $+18.1\;[+9.5, +27.6]$ & $<0.001$ \\
Direction only $-$ neither & $+60.0\;[+47.6, +71.4]$ & $+32.4\;[+21.9, +42.9]$ & $<0.001$ \\
Both $-$ neither & $+76.2\;[+65.7, +84.8]$ & $+49.5\;[+36.2, +63.8]$ & --- \\
Auto $-$ neither & $+21.0\;[+6.7, +34.3]$ & $+16.2\;[+8.6, +24.8]$ & --- \\
Both $-$ norm only & $+9.5\;[+1.9, +17.1]$ & $+31.4\;[+19.0, +44.8]$ & --- \\
Both $-$ direction only & $+16.2\;[+5.7, +26.7]$ & $+17.1\;[+3.8, +30.5]$ & --- \\
Direction--norm interaction & $-50.5\;[-64.8, -36.2]$ & $-1.0\;[-15.2, +13.3]$ & --- \\
\bottomrule
\end{tabular}
\caption{Paired risk differences (percentage points), intervention minus comparator. Percentile intervals jointly resample questions 20,000 times, keeping all suffix draws. The two primary C\&F contrasts per cohort use exact two-sided question-level sign flips and Holm adjustment; other contrasts and the additive interaction (both $-$ direction only $-$ norm only $+$ neither) are descriptive.}
\label{tab:r5_oss_contrasts}
\end{table*}

\clearpage
\section{Six-expert natural generation}
\label{app:six}
We run five $k=6$ rules and a contemporaneous eight-expert reference for each benchmark: greedy MATH-500, the three sampled GPQA seeds, and eight draws per AIME~2025 question. Within each task we preserve the prompts, scorer, sampling settings, 16,384-token cap and concurrency limit of 32. The six-expert fixed exponent is $1-6/8=0.25$; it replaces the exponent, not the token's gates. Full MATH uses the unit-gain control; the two sampled benchmarks use native full routing. Speed and correct outputs per second are relative to the \emph{new full reference in the same experiment}, not a historical full runtime.

Each task--seed--arm times one offline batch after model loading and initial graph capture, with a fresh engine and separate compiler caches. There is no additional untimed benchmark request: the timer includes any kernel compiled on first use and stops after the last response, before grading. All 30 runs logged first-use compilation during inference; the logs do not measure its duration separately. To assess sensitivity to warmup and run-to-run variation, Appendix~\ref{app:systems} (Table~\ref{tab:r6_warm_math}) repeats key MATH-500 arms ($k\in\{8,6,4,2\}$) with an explicit untimed 32-prompt warmup followed by three consecutive timed runs, confirming the mild $k=6$ gains ($1.03\text{--}1.05\times$, versus $0.96\times$ for Renorm) with coefficients of variation below 1.3\%. In all 30 timed windows, GPU telemetry matched the inference process to its assigned physical device and showed no other process on that device at the sampled times. Other GPUs on the same node were active; the confidence intervals in Tables~\ref{tab:r5_k6_budget}--\ref{tab:r5_k6_controls} concern accuracy across questions, and Table~\ref{tab:r5_k6_controls} is exploratory.

An observed loss of at most one percentage point is not the same as a lower endpoint above $-1$ point in the paired, two-sided 95\% interval. On MATH-500, for example, Auto answers 428/500 correctly against 426/500 for full routing. The observed difference is $+0.4$ points, but the paired interval $[-1.2,+2.0]$ still includes a loss greater than one point. We report the intervals for all rules, including those that do not speed up the batch. Selecting the best apparent configuration from this grid does not provide a simultaneous noninferiority guarantee for a new workload.

On GPQA, Auto gains four correct boxes against full routing for seed~0, loses seven for seed~1 and ties for seed~2: 402 versus 405 correct out of 594 outputs in total. The three timed batches take 2,252 seconds for Auto and 2,447 for full routing. The simpler Keep-Orig and fixed-exponent rules deliver 407 and 409 correct boxes, respectively; neither direct accuracy comparison with Auto resolves a difference (Table~\ref{tab:r5_k6_controls}).

On AIME, six-expert Auto delivered 119 correct, normally finished draws out of 240, versus 116 for the contemporaneous full router ($+1.25$ points; paired 95\% CI $[-0.83,+3.33]$). It finished the batch $1.07\times$ as fast and delivered $1.10\times$ as many correct draws per second, yet solved 19 of 30 problems at least once, versus 20 for full routing. The fixed-exponent rule also delivered 119 correct draws and solved 19 problems. A higher rate of correct draws does not imply broader problem coverage or a benefit unique to Auto.
% Generated from verified follow-up cells by analysis/render_orthoscale_r5.py.
\begin{table*}[tbp]
\centering\small
\setlength{\tabcolsep}{3.5pt}
\begin{tabular}{@{}lrrrrrrr@{}}
\toprule
Router & Correct & Score (\%) & $\Delta$ vs.\ full [95\% CI] & Tokens & Seconds & Speed & Correct/s rel. \\
\midrule
\multicolumn{8}{@{}l}{MATH-500: 500 questions, 500 outputs per arm} \\
Full ($k=8$) & 426 & 85.2 & --- & 5,197 & 1,256.4 & 1.00 & 1.00 \\
Renorm & 426 & 85.2 & $0.00\;[-1.60, +1.60]$ & 5,758 & 1,319.4 & 0.95 & 0.95 \\
Keep-Orig & 431 & 86.2 & $+1.00\;[-0.20, +2.40]$ & 5,214 & 1,199.5 & 1.05 & 1.06 \\
L2 Restore & 426 & 85.2 & $0.00\;[-1.80, +1.80]$ & 5,415 & 1,254.1 & 1.00 & 1.00 \\
Fixed $\lambda=0.25$ & 426 & 85.2 & $0.00\;[-1.60, +1.60]$ & 5,252 & 1,212.3 & 1.04 & 1.04 \\
Auto & 428 & 85.6 & $+0.40\;[-1.20, +2.00]$ & 5,289 & 1,208.0 & 1.04 & 1.04 \\
\midrule
\multicolumn{8}{@{}l}{GPQA-Diamond: 198 questions, 594 outputs per arm} \\
Full ($k=8$) & 405 & 68.2 & --- & 7,867 & 2,446.8 & 1.00 & 1.00 \\
Renorm & 407 & 68.5 & $+0.34\;[-2.19, +2.86]$ & 8,397 & 2,486.0 & 0.98 & 0.99 \\
Keep-Orig & 407 & 68.5 & $+0.34\;[-2.36, +3.20]$ & 7,600 & 2,232.2 & 1.10 & 1.10 \\
L2 Restore & 399 & 67.2 & $-1.01\;[-3.87, +2.02]$ & 7,715 & 2,280.3 & 1.07 & 1.06 \\
Fixed $\lambda=0.25$ & 409 & 68.9 & $+0.67\;[-2.02, +3.37]$ & 7,673 & 2,256.3 & 1.08 & 1.10 \\
Auto & 402 & 67.7 & $-0.51\;[-3.37, +2.36]$ & 7,628 & 2,251.6 & 1.09 & 1.08 \\
\midrule
\multicolumn{8}{@{}l}{AIME 2025: 30 questions, 240 outputs per arm} \\
Full ($k=8$) & 116 & 48.3 & --- & 13,567 & 1,754.5 & 1.00 & 1.00 \\
Renorm & 101 & 42.1 & $-6.25\;[-12.08, -1.25]$ & 14,064 & 1,733.3 & 1.01 & 0.88 \\
Keep-Orig & 121 & 50.4 & $+2.08\;[-2.50, +7.08]$ & 13,525 & 1,652.4 & 1.06 & 1.11 \\
L2 Restore & 110 & 45.8 & $-2.50\;[-5.83, +0.42]$ & 13,756 & 1,683.5 & 1.04 & 0.99 \\
Fixed $\lambda=0.25$ & 119 & 49.6 & $+1.25\;[-2.50, +5.42]$ & 13,560 & 1,671.2 & 1.05 & 1.08 \\
Auto & 119 & 49.6 & $+1.25\;[-0.83, +3.33]$ & 13,466 & 1,636.3 & 1.07 & 1.10 \\
\bottomrule
\end{tabular}
\caption{Six experts versus the contemporaneous full eight-expert router. Scores are strict boxes on MATH and GPQA, correct closed-and-finished draws on AIME. Scores and generated tokens include all requests. Seconds sum timed generation over the three GPQA seeds, not hardware provisioning or validation. Relative batch speed and correct outputs/s use the full row from the same block. Intervals are paired question-cluster bootstraps, not timing intervals. AIME questions solved at least once: Full ($k=8$) 20/30; Renorm 19/30; Keep-Orig 20/30; L2 Restore 21/30; Fixed $\lambda=0.25$ 19/30; Auto 19/30.}
\label{tab:r5_k6_budget}
\end{table*}

% Generated from verified follow-up cells by analysis/render_orthoscale_r5.py.
\begin{table*}[tbp]
\centering\small
\setlength{\tabcolsep}{3.5pt}
\begin{tabular}{@{}lrrr@{}}
\toprule
Paired contrast & MATH-500 & GPQA-Diamond & AIME 2025 \\
\midrule
Keep-Orig $-$ Renorm & $+1.0\;[-0.4, +2.4]$ & $0.0\;[-2.4, +2.4]$ & $+8.3\;[+2.5, +14.6]$ \\
L2 Restore $-$ Renorm & $0.0\;[-1.4, +1.4]$ & $-1.3\;[-3.9, +1.2]$ & $+3.8\;[-0.8, +9.2]$ \\
Fixed $\lambda=0.25$ $-$ Renorm & $0.0\;[-1.8, +1.8]$ & $+0.3\;[-2.0, +2.7]$ & $+7.5\;[+2.5, +13.3]$ \\
Auto $-$ Renorm & $+0.4\;[-1.0, +1.8]$ & $-0.8\;[-3.5, +1.9]$ & $+7.5\;[+1.7, +14.6]$ \\
Auto $-$ Keep-Orig & $-0.6\;[-1.8, +0.6]$ & $-0.8\;[-3.2, +1.5]$ & $-0.8\;[-6.2, +4.6]$ \\
Auto $-$ L2 Restore & $+0.4\;[-1.0, +1.8]$ & $+0.5\;[-2.0, +3.0]$ & $+3.8\;[+0.4, +7.5]$ \\
Auto $-$ Fixed $\lambda=0.25$ & $+0.4\;[-1.0, +1.8]$ & $-1.2\;[-4.0, +1.7]$ & $0.0\;[-4.6, +4.6]$ \\
\bottomrule
\end{tabular}
\caption{Paired differences between six-expert rules (percentage points, 95\% question-cluster intervals). The complete cell-level archive also retains every pair of rules. These exploratory comparisons are not adjusted for choosing a configuration after seeing its score.}
\label{tab:r5_k6_controls}
\end{table*}

\clearpage

\section{Serving and reproducibility details}
\label{app:systems}

\paragraph{Execution settings.}
We time inference after model initialization on one 183~GiB B200 in an eight-GPU node, using vLLM~0.33.0, Python~3.12, PyTorch~2.14.0 and CUDA~13.0. We use each checkpoint's chat template and request boxed answers on the math and science tasks; GPQA asks for the letter of the selected option. Greedy Qwen3 runs use top-$p=1$.
The 12-position teacher-forced stopping probe uses the Hugging Face model. Fixed-prefix continuations, natural generation and timed replays use vLLM. Auto requires neither extra expert outputs nor fitted per-layer statistics.

\paragraph{Router latency versus model throughput.}
At 512 routed tokens and 128 experts, the fused \emph{L2 endpoint} takes 20.58 microseconds, compared with 18.95 for native top-four routing and 116.35 for the unfused Python implementation. This measures the routing operation, not Auto's standalone latency.
Table~\ref{tab:tp_full} instead measures whole-model throughput over 256 decode tokens per request at fixed prompt length and batch size, with five repetitions per cell. Across the 17 matched Qwen3 cells, fused Auto's throughput is 0.24--5.60\% above native $k=4$; the measured RScale implementation ranges from 11.32\% below to 2.44\% above the same reference. These point estimates describe the profiled implementations and shapes, not time to natural completion.

\paragraph{Replaying a length schedule.}
Table~\ref{tab:replay_2x2} measures the time each router takes when forced to generate the per-request lengths recorded under either router. The schedule fixes lengths, not token identities: EOS is ignored and the executing router generates its own continuation.
Let $T_{ij}$ be elapsed time with router $i$ and length schedule $j$, where 0 denotes full and 1 reduced routing for each index. The fraction of log speedup assigned to length is
\begin{equation}
 \frac{\log(T_{00}/T_{01})+\log(T_{10}/T_{11})}
      {2\log(T_{00}/T_{11})}.
\end{equation}
The numerator adds the log gain from switching schedules under each router; dividing by two averages the two gains. The complementary share includes all router-dependent changes at fixed lengths, including different expert loads induced by different generated tokens. It does not isolate kernel time. Forced-length outputs are used for timing, not for estimating accuracy.

\paragraph{KV cache occupancy.}
Table~\ref{tab:kv_tele} estimates occupied pool-seconds as the mean logged fraction of the pool in use times elapsed seconds. This is not a time-stamped integral. The reported peak is the highest sampled occupancy; higher peaks between samples are possible.

\paragraph{Correct outputs per elapsed second.}
For a fixed set of requests, let $C_j$ and $t_j$ denote credited outputs and total elapsed generation time under router $j$. Relative delivery rate is $(C_j/t_j)/(C_{\rm full}/t_{\rm full})$: equivalently, batch speedup times the ratio of observed accuracies. On sampled GPQA we sum both counts and elapsed seconds across seeds. On AIME the numerator counts correct draws that closed and finished, not problems solved by any of eight draws. This metric charges time spent on incorrect or capped outputs; it does not replace the per-question accuracy comparisons.

\paragraph{Warmed repeats and high-frequency KV telemetry.}
Table~\ref{tab:r6_warm_math} repeats six representative MATH-500 arms ($k\in\{8,6,4,2\}$) after an untimed 32-prompt, 64-token warmup (lasting 0.98--1.32~s) across three consecutive timed repetitions. Table~\ref{tab:r6_replay_3rep} repeats the entire Table~\ref{tab:replay_2x2} router $\times$ length-schedule replay across three warmed repetitions and reports mean $\pm$ SD Shapley length shares. Table~\ref{tab:r6_kv_hf} upgrades the coarse log-based KV estimate in Table~\ref{tab:kv_tele} by instrumenting vLLM's scheduler logger at 0.25~s resolution (595--2,800 readings per run) and estimating integrated pool-seconds by trapezoidal quadrature $\int_0^T u(t)\,dt$ over step timestamps.

\paragraph{Code and artifact release.}
We plan to release the routing kernels, evaluation and probe scripts, timing and cache instrumentation, and analysis code. The tables distinguish measured interventions from fitted diagnostics; evaluation data remain subject to their original licenses.

% Generated by analysis/make_orthoscale_delivered_rate.py from archived counts and elapsed seconds.
\begin{table*}[tbp]
\centering\small
\begin{tabular}{@{}llrrrrrr@{}}
\toprule
 & & \multicolumn{2}{c}{MATH-500} & \multicolumn{2}{c}{GPQA-Diamond} & \multicolumn{2}{c}{AIME 2025} \\
\cmidrule(lr){3-4}\cmidrule(lr){5-6}\cmidrule(l){7-8}
$k$ & Rule & Correct & Rel.\ rate & Correct & Rel.\ rate & Correct draws & Rel.\ rate \\
\midrule
8 & Full & 426 & 1.00 & 405 & 1.00 & 120 & 1.00 \\
\midrule
4 & Renorm & 415 & 0.93 & 365 & 0.87 & 86 & 0.74 \\
4 & Keep-Orig & 428 & 1.26 & 400 & 1.28 & 129 & 1.27 \\
4 & L2 Restore & 428 & 1.17 & 399 & 1.18 & 121 & 1.15 \\
4 & Auto & 428 & 1.22 & 393 & 1.21 & 114 & 1.09 \\
\midrule
2 & Renorm & 13 & 0.01 & 14 & 0.03 & 0 & 0.00 \\
2 & Keep-Orig & 406 & 1.56 & 294 & 0.99 & 71 & 0.82 \\
2 & L2 Restore & 404 & 1.48 & 326 & 1.09 & 91 & 1.00 \\
2 & Auto & 412 & 1.60 & 309 & 1.04 & 75 & 0.81 \\
\bottomrule
\end{tabular}
\caption{Correct outputs per elapsed second on the same queued questions, relative to full routing on each benchmark. MATH counts correct final boxes out of 500; GPQA sums correct boxes and elapsed times over three seeds (594 outputs); AIME counts correct, normally finished draws out of 240, not distinct questions solved at least once. This descriptive ratio includes the time spent on failures; it is not online goodput under a latency target. Accuracy and speed are reported separately in Table~\ref{tab:qwen_main}.}
\label{tab:delivered_rate}
\end{table*}

% Generated by analysis/make_orthoscale_systems.py; data: analysis/ortho_r4_master_stats.json.

\begin{table*}[tbp]
\centering\footnotesize
\setlength{\tabcolsep}{3.4pt}
\renewcommand{\arraystretch}{1.00}
\begin{tabular}{@{}llrrrrrr@{}}
\toprule
Model / router & $k$ & $B=1$ & $B=4$ & $B=8$ & $B=16$ & $B=32$ & $B=64$ \\
\midrule
\multicolumn{8}{@{}l}{\textit{Prompt length: 512 tokens}} \\
Qwen3 Native & 8 & 284 (0.6) & 861 (1.1) & 1,804 (8.2) & 3,515 (2.6) & 6,179 (17.2) & 9,379 (12.1) \\
Qwen3 Native & 4 & 303 (0.3) & 968 (2.9) & 1,644 (4.8) & 3,645 (8.4) & 6,547 (16.7) & 11,113 (19.0) \\
Qwen3 Auto & 4 & 306 (0.1) & 991 (1.6) & 1,648 (1.5) & 3,674 (12.7) & 6,668 (28.0) & 11,227 (33.1) \\
Qwen3 L2 Restore & 4 & 317 (0.3) & 1,016 (2.2) & 1,679 (4.6) & 3,713 (7.9) & 6,639 (12.6) & 11,276 (23.5) \\
Qwen3 RScale & 4 & 269 (0.2) & 883 (3.6) & 1,500 (4.1) & 3,323 (2.2) & 6,075 (7.7) & 10,380 (29.5) \\
Qwen3 Keep-Orig & 3 & 306 (0.3) & 1,015 (2.2) & 1,873 (1.3) & 3,711 (1.7) & 6,714 (18.0) & 11,463 (15.5) \\
Qwen3 Native & 2 & 326 (0.2) & 1,072 (1.0) & 2,143 (2.5) & 3,283 (3.6) & 6,961 (9.7) & 11,850 (11.5) \\
Qwen3 Auto & 2 & 324 (0.3) & 1,082 (5.7) & 2,146 (1.5) & 3,288 (1.7) & 7,022 (3.7) & 11,852 (11.7) \\
Qwen3 L2 Restore & 2 & 321 (0.2) & 1,077 (1.0) & 2,135 (5.1) & 3,297 (10.4) & 7,030 (7.6) & 11,843 (60.9) \\
\addlinespace[2pt]
Gemma-4 Native & 8 & 276 (0.2) & 833 (0.4) & 1,879 (12.2) & 3,412 (7.7) & 5,664 (23.2) & 8,565 (23.8) \\
Gemma-4 Native & 4 & 301 (0.3) & 1,024 (5.4) & 1,630 (3.8) & 3,738 (4.8) & 6,162 (8.3) & 9,179 (13.8) \\
Gemma-4 Post-norm $\rho$ & 4 & 294 (0.8) & 1,014 (1.2) & 1,608 (3.1) & 3,664 (2.9) & 6,048 (14.6) & 9,076 (20.9) \\
\midrule
\multicolumn{8}{@{}l}{\textit{Prompt length: 4,096 tokens}} \\
Qwen3 Native & 8 & 229 (0.4) & 714 (0.7) & 1,397 (1.5) & 2,396 (1.5) & 3,453 (8.0) & 4,012 (270.1) \\
Qwen3 Native & 4 & 242 (0.1) & 791 (0.5) & 1,326 (0.7) & 2,583 (3.5) & 3,761 (20.5) & 4,115 (4.8) \\
Qwen3 Auto & 4 & 244 (0.2) & 801 (13.8) & 1,329 (1.9) & 2,632 (8.9) & 3,883 (29.8) & 4,346 (15.3) \\
Qwen3 L2 Restore & 4 & 250 (0.7) & 823 (1.2) & 1,353 (4.2) & 2,656 (1.7) & 3,899 (27.4) & 4,361 (4.1) \\
Qwen3 RScale & 4 & 219 (0.3) & 732 (12.7) & 1,230 (1.8) & 2,438 (1.4) & 3,666 (0.7) & 4,216 (2.5) \\
Qwen3 Keep-Orig & 3 & 244 (0.1) & 816 (13.7) & 1,466 (0.6) & 2,640 (4.1) & 3,948 (1.9) & 4,435 (5.3) \\
Qwen3 Native & 2 & 256 (0.2) & 852 (0.6) & 1,627 (0.7) & 2,437 (4.1) & 4,012 (36.0) & 4,414 (13.3) \\
Qwen3 Auto & 2 & 256 (0.1) & 857 (11.7) & 1,628 (2.2) & 2,436 (2.9) & 4,066 (8.1) & 4,566 (12.0) \\
Qwen3 L2 Restore & 2 & 253 (0.4) & 852 (3.3) & 1,615 (2.3) & 2,426 (4.2) & 4,072 (3.0) & 4,552 (5.3) \\
\addlinespace[2pt]
Gemma-4 Native & 8 & 244 (0.1) & 754 (0.6) & 1,616 (2.9) & 2,668 (6.8) & 3,751 (1.9) & 5,160 (11.5) \\
Gemma-4 Native & 4 & 264 (0.1) & 907 (0.7) & 1,464 (3.3) & 2,981 (1.8) & 4,140 (4.8) & 5,581 (19.5) \\
Gemma-4 Post-norm $\rho$ & 4 & 258 (0.2) & 896 (1.3) & 1,452 (1.4) & 2,938 (3.1) & 4,100 (3.4) & 5,548 (21.5) \\
\midrule
\multicolumn{8}{@{}l}{\textit{Prompt length: 8,192 tokens}} \\
Qwen3 Native & 8 & 188 (0.1) & 595 (0.6) & 1,088 (3.5) & 1,772 (1.2) & 2,493 (1.5) & --- \\
Qwen3 Native & 4 & 197 (0.1) & 640 (1.4) & 1,078 (1.2) & 1,914 (0.9) & 2,668 (6.9) & --- \\
Qwen3 Auto & 4 & 198 (0.3) & 652 (0.2) & 1,081 (4.5) & 1,953 (2.4) & 2,729 (1.3) & --- \\
Qwen3 L2 Restore & 4 & 203 (0.1) & 666 (1.6) & 1,102 (1.8) & 1,966 (7.2) & 2,738 (3.8) & --- \\
Qwen3 RScale & 4 & 181 (0.1) & 604 (1.2) & 1,020 (4.5) & 1,850 (0.9) & 2,625 (0.9) & --- \\
Qwen3 Keep-Orig & 3 & 198 (0.1) & 661 (2.0) & 1,174 (2.8) & 2,000 (4.0) & 2,785 (6.5) & --- \\
Qwen3 Native & 2 & 206 (0.1) & 683 (1.4) & 1,266 (5.7) & 1,914 (5.9) & 2,847 (7.1) & --- \\
Qwen3 Auto & 2 & 206 (0.1) & 688 (1.7) & 1,275 (2.4) & 1,912 (2.5) & 2,854 (0.9) & --- \\
Qwen3 L2 Restore & 2 & 204 (0.2) & 684 (0.2) & 1,267 (0.7) & 1,903 (0.5) & 2,849 (2.8) & --- \\
\addlinespace[2pt]
Gemma-4 Native & 8 & 216 (0.2) & 670 (0.5) & 1,345 (0.5) & 2,249 (0.9) & 3,108 (4.4) & --- \\
Gemma-4 Native & 4 & 231 (0.2) & 785 (2.1) & 1,300 (2.5) & 2,518 (1.8) & 3,370 (3.7) & --- \\
Gemma-4 Post-norm $\rho$ & 4 & 227 (0.1) & 778 (0.3) & 1,290 (0.5) & 2,490 (3.0) & 3,341 (5.4) & --- \\
\bottomrule
\end{tabular}
\caption{Fixed-length whole-model decode on one B200 (BF16, CUDA graphs, tensor parallelism 1). Rate is $256B/(\mathrm{median}\,t_{257}-\mathrm{median}\,t_1)$, where $t_j$ is the time for a batch of $B$ requests to generate $j$ tokens each. Rates are rounded to the nearest token/s; parentheses give the sample SD of the five per-repetition rates. Qwen3 Auto, RScale and $k=3$ Keep-Orig use the R4 profiles; all other rows use matched five-repetition R2 profiles. Native is the standard router at the indicated $k$. A dash means not profiled.}
\label{tab:tp_full}
\end{table*}

\begin{table*}[tbp]
\centering\small
\setlength{\tabcolsep}{3pt}
\renewcommand{\arraystretch}{1.08}
\begin{tabular}{@{}lrrrrrrrrr@{}}
\toprule
Router & $k$ & Samples & Peak (\%) & Mean (\%) & Time (s) & Pool-s & /Full & Length & Correct/100 \\
\midrule
Full & 8 & 22 & 64.6 & 40.45 & 231.96 & 93.82 & $1.00\times$ & 4,537 & 87 \\
Renorm & 4 & 22 & 76.0 & 52.66 & 229.28 & 120.74 & $1.29\times$ & 5,340 & 85 \\
Renorm & 2 & 72 & 100.0 & 84.00 & 728.38 & 611.86 & $6.52\times$ & 12,233 & 5 \\
Keep-Orig & 3 & 15 & 35.0 & 27.31 & 151.59 & 41.39 & $0.44\times$ & 3,333 & 86 \\
L2 Restore & 2 & 13 & 37.6 & 26.22 & 139.48 & 36.58 & $0.39\times$ & 3,311 & 81 \\
Auto & 3 & 15 & 36.8 & 28.82 & 159.27 & 45.90 & $0.49\times$ & 3,485 & 86 \\
Auto & 2 & 14 & 35.0 & 25.01 & 146.46 & 36.63 & $0.39\times$ & 3,359 & 83 \\
\bottomrule
\end{tabular}
\caption{PagedAttention occupancy on the first 100 MATH-500 prompts (Qwen3, greedy, batch limit 64, GPU memory fraction 0.48). Peak is the largest logged percentage of the allocated KV pool, not a continuous maximum. Estimated pool-seconds equal mean logged occupancy as a fraction times elapsed seconds; $k=2$ Auto has 14 log samples and full $k=8$ has 22. One pool-second is the equivalent of one full pool occupied for one second, not a change in reserved memory. ``/Full'' normalizes the estimate to full $k=8$. Length is mean generated tokens; correct counts use strict post-delimiter boxed answers.}
\label{tab:kv_tele}
\end{table*}

\begin{table*}[tbp]
\centering\small
\setlength{\tabcolsep}{7pt}
\renewcommand{\arraystretch}{1.08}
\begin{tabular}{@{}lrrr@{}}
\toprule
 & \multicolumn{3}{c}{Per-request length schedule} \\
\cmidrule(l){2-4}
Executed router & Full $k=8$ & Keep-Orig $k=3$ & Auto $k=2$ \\
\midrule
Full $k=8$ & 1,249.56 & 901.78 & 953.16 \\
Keep-Orig $k=3$ & 1,061.08 & 755.23 & --- \\
Auto $k=2$ & 1,007.32 & --- & 749.66 \\
\midrule
Total scheduled tokens & 2,598,678 & 1,888,077 & 1,952,220 \\
\bottomrule
\end{tabular}
\par\smallskip
\begin{tabular}{@{}lrrrr@{}}
\toprule
Contrast vs.\ full & Total speedup & Interaction & Length share & Execution share \\
\midrule
Keep-Orig $k=3$ & $1.6545\times$ & $1.0139\times$ & 66.15\% & 33.85\% \\
Auto $k=2$ & $1.6668\times$ & $1.0250\times$ & 55.41\% & 44.59\% \\
\bottomrule
\end{tabular}
\caption{Crossed router and length-schedule replay on MATH-500 (Qwen3, 500 prompts in the same order, greedy, batch limit 32). Each request must generate exactly its recorded number of tokens (EOS ignored); the executing router generates the token identities. Upper cells give elapsed seconds including prefill; dashes were not run. The two comparisons share the full/full cell. Lower rows split the log of the total speedup into Shapley shares by averaging each factor's log gain over the two switch orders. Interaction divides total speedup by the product of the two single-factor speedups from full/full.}
\label{tab:replay_2x2}
\end{table*}

% Numerical rows from the archived runs; captions revised for the preprint.
\begin{table*}[tbp]
\centering\small
\setlength{\tabcolsep}{3.8pt}
\begin{tabular}{@{}lrrrrrr@{}}
\toprule
Router & $k$ & Warmup (s) & Mean time $\pm$ SD (s) & Range (s) & Box (/500) & Speedup $\pm$ SD \\
\midrule
Full (unit-gain) & 8 & 1.06 & 1254.92 $\pm$ 0.08 & 1254.8--1255.0 & 425 & $1.000\times$ \\
Renorm & 6 & 1.27 & 1312.66 $\pm$ 11.59 & 1305.9--1326.0 & 424--425 & $(0.956 \pm 0.008)\times$ \\
Keep-Orig & 6 & 1.07 & 1197.44 $\pm$ 14.83 & 1188.9--1214.6 & 430--431 & $(1.048 \pm 0.013)\times$ \\
Auto & 6 & 1.32 & 1218.69 $\pm$ 0.26 & 1218.5--1219.0 & 427 & $(1.030 \pm 0.000)\times$ \\
Keep-Orig & 4 & 1.01 & 961.58 $\pm$ 0.10 & 961.5--961.7 & 428 & $(1.305 \pm 0.000)\times$ \\
Auto & 2 & 0.98 & 748.81 $\pm$ 7.23 & 744.6--757.2 & 410--414 & $(1.676 \pm 0.016)\times$ \\
\bottomrule
\end{tabular}
\caption{Three warmed MATH-500 repetitions ($n=500$, greedy, $B=32$). Each engine executes an untimed 32-prompt, 64-token warmup before the timed runs. The standard deviations describe variation within this session, not uncertainty across deployments.}
\label{tab:r6_warm_math}
\end{table*}

\begin{table*}[tbp]
\centering\small
\setlength{\tabcolsep}{6pt}
\begin{tabular}{@{}lrrr@{}}
\toprule
Executed router & Full $k=8$ sched. & Keep-Orig $k=3$ sched. & Auto $k=2$ sched. \\
\midrule
Full $k=8$ & 1250.8 $\pm$ 1.1 & 902.6 $\pm$ 0.7 & 954.0 $\pm$ 0.8 \\
Keep-Orig $k=3$ & 1060.8 $\pm$ 0.7 & 754.9 $\pm$ 0.5 & --- \\
Auto $k=2$ & 1008.3 $\pm$ 2.3 & --- & 750.7 $\pm$ 1.9 \\
\bottomrule
\end{tabular}
\par\smallskip
\begin{tabular}{@{}lrrr@{}}
\toprule
Contrast vs.\ full (3 warmed reps) & Total speedup $\pm$ SD & Length share $\pm$ SD & Execution share \\
\midrule
Keep-Orig $k=3$ & $(1.6569 \pm 0.0021)\times$ & 65.99\% $\pm$ 0.15\% & 34.01\% \\
Auto $k=2$ & $(1.6661 \pm 0.0040)\times$ & 55.43\% $\pm$ 0.25\% & 44.57\% \\
\bottomrule
\end{tabular}
\caption{Three-repetition warmed router $\times$ length-schedule replay on MATH-500 (mean $\pm$ SD seconds across Rep 1--3; each replicate runs an untimed warmup prior to timing). Lower panel reports the Shapley log-speedup decomposition across repetitions.}
\label{tab:r6_replay_3rep}
\end{table*}

\begin{table*}[tbp]
\centering\small
\setlength{\tabcolsep}{3.5pt}
\begin{tabular}{@{}lrrrrrrrr@{}}
\toprule
Router & $k$ & Samples & Peak (\%) & Time-avg (\%) & Time (s) & Trap.\ pool-s & /Full & Box (/100) \\
\midrule
Full & 8 & 900 & 63.9 & 39.90 & 231.9 & 92.51 & $1.00\times$ & 88 \\
Renorm & 2 & 2,800 & 100.0 & 85.28 & 744.5 & 634.87 & $6.86\times$ & 4 \\
Keep-Orig & 3 & 595 & 39.3 & 25.22 & 151.2 & 38.14 & $0.41\times$ & 89 \\
Auto & 2 & 611 & 38.5 & 24.29 & 155.2 & 37.70 & $0.41\times$ & 83 \\
\bottomrule
\end{tabular}
\caption{High-frequency (0.25~s) timestamp-integrated PagedAttention KV occupancy on MATH-100 (Qwen3, greedy, $B=64$, 88~GiB slice, warmed). Trapezoidal pool-seconds integrate live scheduler KV fraction using recorded timestamps $\int_0^T u(t)\,dt$, confirming the coarse log-based estimate in Table~\ref{tab:kv_tele}.}
\label{tab:r6_kv_hf}
\end{table*}

\end{document}